\pdfoutput=1
\documentclass[10pt,twocolumn,letterpaper]{article}

\PassOptionsToPackage{table,HTML}{xcolor}

\usepackage[pagenumbers]{author-kit-3DV2027/cvpr}      %

\usepackage{tabularx}
\usepackage{adjustbox}
\usepackage{fontawesome5}
\usepackage{tikz}  
\usepackage{multirow}
\usepackage{styles}
\input{figure/nathab_data}

\newif\ifnhbold  \newif\ifnhcallouts  \newif\ifnhautoink
\pgfkeys{
  /nathab/.cd,
  weight/.is choice, weight/regular/.code={\nhboldfalse},
                     weight/bold/.code={\nhboldtrue},
  ink/.is choice,    ink/auto/.code={\nhautoinktrue},
                     ink/dark/.code={\nhautoinkfalse},
  callouts/.is choice, callouts/true/.code={\nhcalloutstrue},
                       callouts/false/.code={\nhcalloutsfalse},
}
\newcommand{\nhsetdefaults}{\pgfkeys{/nathab/.cd, weight=regular, ink=auto,
                                     callouts=true}}

\newcommand{\nhRowGap}{0.20}  %
\newcommand{\nhGapNum}{5}       %
\newcommand{\nhlabel}[3]{\nhtxt{#1}{#3}~\nhpct{#1}{#2}{#3}\%}

\newcommand{\nhFontS}[1]{\fontsize{#1}{#1}\selectfont}
\newcommand{\nhFontT}[1]{\fontsize{\nhfsT{#1}}{\nhfsT{#1}}\selectfont\bfseries}
\newcommand{\nhFontO}[1]{\fontsize{\nhfsO{#1}}{\nhfsO{#1}}\selectfont}

\definecolor{nhtext}{HTML}{000000}

\newdimen\nhdimA      %

\newcommand{\nhDrop}{\faTint}

\newcommand{\nhortho}[7]{%
  \pgfmathsetmacro{\nhlenA}{abs(#4-#3)}%
  \pgfmathsetmacro{\nhlenB}{abs(#5-#2)}%
  \pgfmathsetmacro{\nhlenC}{abs(#6-#4)}%
  \pgfmathsetmacro{\nhrA}{min(#7,\nhlenA/2,\nhlenB/2)}%
  \pgfmathsetmacro{\nhrB}{min(#7,\nhlenB/2,\nhlenC/2)}%
  \pgfmathsetmacro{\nhsA}{(#4>#3) ? 1 : -1}%
  \pgfmathsetmacro{\nhsB}{(#5>#2) ? 1 : -1}%
  \pgfmathsetmacro{\nhsC}{(#6>#4) ? 1 : -1}%
  \pgfmathsetmacro{\nhpAx}{#2}\pgfmathsetmacro{\nhpAy}{#4-\nhsA*\nhrA}%
  \pgfmathsetmacro{\nhqAx}{#2+\nhsB*\nhrA}\pgfmathsetmacro{\nhqAy}{#4}%
  \pgfmathsetmacro{\nhpBx}{#5-\nhsB*\nhrB}\pgfmathsetmacro{\nhpBy}{#4}%
  \pgfmathsetmacro{\nhqBx}{#5}\pgfmathsetmacro{\nhqBy}{#4+\nhsC*\nhrB}%
  \draw[#1, line width=0.55pt, line cap=round, line join=round]
    (#2,#3) -- (\nhpAx,\nhpAy)
      .. controls ({\nhpAx+2/3*(#2-\nhpAx)},{\nhpAy+2/3*(#4-\nhpAy)})
                and ({\nhqAx+2/3*(#2-\nhqAx)},{\nhqAy+2/3*(#4-\nhqAy)})
      .. (\nhqAx,\nhqAy)
    -- (\nhpBx,\nhpBy)
      .. controls ({\nhpBx+2/3*(#5-\nhpBx)},{\nhpBy+2/3*(#4-\nhpBy)})
                and ({\nhqBx+2/3*(#5-\nhqBx)},{\nhqBy+2/3*(#4-\nhqBy)})
      .. (\nhqBx,\nhqBy)
    -- (#5,#6);
}

\newcommand{\nhrow}[4]{%
  \edef\nhOrd{\nhord{#1}{#2}}%
  \edef\nhOrdRev{\nhordrev{#1}{#2}}%
  \pgfmathsetmacro{\rowtop}{\nhH-#4*\nhPitch}%
  \pgfmathsetmacro{\barb}{\rowtop-\nhTitleH-\nhBarH}%
  \pgfmathsetmacro{\bart}{\barb+\nhBarH}%
  \pgfmathsetmacro{\titley}{\rowtop-0.5*\nhTitleH}%
  \node[anchor=west, inner sep=0pt, text=nhtext, font=\nhFontT{#1}]
    at (0,\titley) {#3\,\nhttl{#1}{#2}};
  \begin{scope}
    \clip[rounded corners=\nhR] (0,\barb) rectangle (\nhW,\bart);
    \foreach \cls in \nhOrd {%
      \pgfmathsetmacro{\xa}{\nhxa{#1}{#2}{\cls}*\nhW}%
      \pgfmathsetmacro{\xb}{\nhxb{#1}{#2}{\cls}*\nhW}%
      \fill[\nhcol{\cls}] (\xa,\barb) rectangle (\xb,\bart);
      \nhif{#1}{#2}{\cls}{skip}{}%
      \draw[white, line width=0.5pt] (\xb,\barb) -- (\xb,\bart);
    }%
  \end{scope}
  \foreach \cls in \nhOrd {%
    \nhif{#1}{#2}{\cls}{in}{%
      \pgfmathsetmacro{\xm}{0.5*(\nhxa{#1}{#2}{\cls}+\nhxb{#1}{#2}{\cls})*\nhW}%
      \node[font=\nhFontS{\nhsz{#1}{#2}{\cls}}\ifnhbold\bfseries\fi, inner sep=0pt,
            text=\ifnhautoink\nhink{\cls}\else nhtext\fi]
        at (\xm,{\barb+0.5*\nhBarH}) {\nhlabel{#1}{#2}{\cls}};
    }%
  }%
  \ifnhcallouts
  \xdef\nhprevx{\nhW}%
  \foreach \cls in \nhOrdRev {%
    \nhif{#1}{#2}{\cls}{out}{%
      \node[anchor=east, font=\nhFontO{#1}\ifnhbold\bfseries\fi,
            text=nhtext, inner sep=0pt]
        (nhc-\cls) at (\nhprevx,\titley) {\nhlabel{#1}{#2}{\cls}};
      \pgfextractx{\nhdimA}{\pgfpointanchor{nhc-\cls}{west}}%
      \pgfmathsetmacro{\tl}{\the\nhdimA}%
      \pgfmathsetmacro{\dx}{\tl-2.9}%
      \pgfmathsetmacro{\xm}{0.5*(\nhxa{#1}{#2}{\cls}+\nhxb{#1}{#2}{\cls})*\nhW}%
      \pgfmathsetmacro{\ylab}{\titley-2.7}%
      \pgfmathsetmacro{\yr}{\bart+(\ylab-\bart)*\nhrail{#1}{#2}{\cls}}%
      \nhortho{\nhcol{\cls}}{\xm}{\bart}{\yr}{\dx}{\ylab}{1.1}%
      \fill[\nhcol{\cls}] (\dx,\titley) circle (1.5pt);
      \pgfmathsetmacro{\nhnext}{\dx-1.5-\nhGapNum}%
      \xdef\nhprevx{\nhnext}%
    }%
  }%
  \fi
}

\newcommand{\nathabpanel}[4][]{%
  \begingroup\nhsetdefaults\pgfkeys{/nathab/.cd,#1}%
  \begin{tikzpicture}[x=1pt, y=1pt, line cap=round, line join=round,
                      trim left=0pt, trim right={#3}]
    \edef\nhWtmp{\the\dimexpr#3\relax}%
    \edef\nhHtmp{\the\dimexpr#4\relax}%
    \pgfmathsetmacro{\nhW}{\nhWtmp}%
    \pgfmathsetmacro{\nhH}{\nhHtmp}%
    \pgfmathsetmacro{\nhPitch}{\nhH/4}%
    \pgfmathsetmacro{\nhTitleH}{1.18*\nhfsT{#2}}%
    \pgfmathsetmacro{\nhBarH}{min(9.6,(1-\nhRowGap)*(\nhPitch-\nhTitleH))}%
    \def\nhR{2.4pt}%
    \useasboundingbox (0,0) rectangle (\nhW,\nhH);
    \clip (-0.5,-0.5) rectangle ({\nhW+0.5},{\nhH+0.5});
    \nhrow{#2}{habitat}{\faTree}{0}
    \nhrow{#2}{moisture}{\nhDrop}{1}
    \nhrow{#2}{soil}{\faFlask}{2}
    \nhrow{#2}{bioclim}{\faMountain}{3}
  \end{tikzpicture}%
  \endgroup
}

\usepackage{styles_tables}   %
\usepackage{pifont}
\usepackage{contour}
\usepackage{microtype}
\usepackage{array}
\usepackage{balance}
\usepackage{pgf-pie}
\usepackage{pgfplots}
\pgfplotsset{compat=1.18}
\usepgfplotslibrary{groupplots}
\usepgfplotslibrary{polar}

\definecolor{cvprblue}{rgb}{0.21,0.49,0.74}
\usepackage[pagebackref,breaklinks,colorlinks,allcolors=cvprblue]{hyperref}

\newcommand{\oppacity}{70}

\definecolor{LouisColor}{RGB}{120, 40, 180}  %

\definecolor{checkedcolor}{rgb}{0.00,0.50,0.60}

\def\paperID{71} %
\def\confName{3DV\xspace}
\def\confYear{2027\xspace}

\title{ \malibu{6}\!\!\textcolor{COLORMALIBU}{\DATASETNAME}: A \textcolor{COLORMALIBU}{M}ultitask \textcolor{COLORMALIBU}{A}erial \textcolor{COLORMALIBU}{Li}DAR \textcolor{COLORMALIBU}{B}enchmark \\
for Large-Scale 3D Scene \textcolor{COLORMALIBU}{U}nderstanding}

\author{%
Louis Geist\textsuperscript{1} \quad
Elliot Vincent\textsuperscript{3} \quad
Mohamed Ali Chebbi\textsuperscript{3,4} \quad
Anatol Garioud\textsuperscript{4} \quad
Nicolas Gonthier\textsuperscript{3,4}\\
Sébastien Giordano\textsuperscript{4} \quad
Nicolas David\textsuperscript{4} \quad
Jan Dirk Wegner\textsuperscript{2} \quad
Loic Landrieu\textsuperscript{1} \quad
Damien Robert\textsuperscript{2}\\[8pt]
\textsuperscript{1}LIGM, CNRS, Univ Gustave Eiffel, ENPC, IP Paris, France
\quad
\textsuperscript{2}EcoVision Lab, Univ. of Zurich\\ 
\textsuperscript{3}LASTIG, Géodata Paris, Univ Gustave Eiffel, IGN, France
\quad
\textsuperscript{4}IGN, France
}

\usepackage[skip=5pt]{caption}
\renewcommand{\arraystretch}{0.9}
\begin{document}
\makeatletter
 \twocolumn[{%
 \renewcommand\twocolumn[1][]{#1}
 \patchcmd{\@maketitle}{\vspace*{24pt}}{\vspace*{14pt}}{}{\errmessage{maketitle patch failed}}
 \maketitle
\vspace{-15pt}
 
\definecolor{SplitGapColor}{HTML}{FFFFFF}

\newlength{\spW}
\newlength{\spH}
\newlength{\spHW}
\newlength{\spHH}
\newlength{\spG}
\newlength{\spSX}
\newlength{\spOX}
\newlength{\spBig}

\newif\ifsplitflip
\def\splitshiftx{0pt}

\pgfkeys{
  /splitpanel/.cd,
  flip/.is if=splitflip,
  shift/.store in=\splitshiftx,
}

\newcommand{\spimg}[1]{%
  \ifsplitflip
    \reflectbox{\includegraphics[width=\spW,height=\spH]{#1}}%
  \else
    \includegraphics[width=\spW,height=\spH]{#1}%
  \fi
}

\newcommand{\splitpanel}[7][]{%
  \splitflipfalse
  \def\splitshiftx{0pt}%
  \edef\spOptList{/splitpanel/.cd,#1}%
  \expandafter\pgfkeys\expandafter{\spOptList}%
  \setlength{\spW}{#2}%
  \setlength{\spH}{#3}%
  \setlength{\spHW}{0.5\spW}%
  \setlength{\spHH}{0.5\spH}%
  \setlength{\spG}{#5}%
  \setlength{\spSX}{\splitshiftx}%
  \setlength{\spOX}{\spHW}%
  \addtolength{\spOX}{\spSX}%
  \setlength{\spBig}{\spW}%
  \addtolength{\spBig}{\spH}%
  \setlength{\spBig}{2\spBig}%
  \begin{tikzpicture}[inner sep=0pt, outer sep=0pt, baseline=0pt]
    \useasboundingbox (0,0) rectangle ({\spW},{\spH});
    \begin{scope}
      \clip (0,0) rectangle ({\spW},{\spH});
      \begin{scope}
        \clip[overlay, shift={({\spOX},{\spHH})}, rotate=#4]
          ({-\spBig},0) rectangle ({\spBig},{\spBig});
        \node at ({\spHW},{\spHH}) {\spimg{#6}};
      \end{scope}
      \begin{scope}
        \clip[overlay, shift={({\spOX},{\spHH})}, rotate=#4]
          ({-\spBig},{-\spBig}) rectangle ({\spBig},0);
        \node at ({\spHW},{\spHH}) {\spimg{#7}};
      \end{scope}
      \fill[SplitGapColor, shift={({\spOX},{\spHH})}, rotate=#4]
        ({-\spBig},{-0.5\spG}) rectangle ({\spBig},{0.5\spG});
    \end{scope}
  \end{tikzpicture}%
}

\newcommand{\TeaserPanelW}{\TCellW}
\newcommand{\TeaserPanelH}{\TCellH}
\newcommand{\TeaserSplitAngle}{72}
\newcommand{\TeaserSplitGap}{0.3mm}
\newcommand{\TeaserScaleW}{2.30in}
\newcommand{\TeaserScaleH}{0.42in}
\newcommand{\datasetscalecell}{%
  \includegraphics[width=\TeaserScaleW, height=\TeaserScaleH]%
    {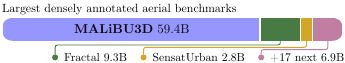}%
}
\newcommand{\transfercell}{%
  \pgfmathsetmacro{\TBw}{\TLeftW}%
  \pgfmathsetmacro{\TBaxo}{41.2}%
  \pgfmathsetmacro{\TBaxw}{\TBw-\TBaxo-7}%
  \begin{tikzpicture}[x=1pt,y=1pt,line cap=round,line join=round,inner sep=0pt]%
    \def\TBx##1{\TBaxo+(##1-60)/40*\TBaxw}%
    \foreach \ty/\tn/\tu/\tf/\tm/\ts in {%
        122.68/DALES/mIoU/83.7/75.7/77.0,%
        96.68/H3D/mF1/81.5/75.2/72.2,%
        70.68/ECLAIR/mIoU/78.7/76.1/77.4,%
        44.68/PureForest/mIoU/78.3/71.6/67.4,%
        18.68/OpenGF/IoU/95.2/88.2/90.2}{%
      \node[anchor=east,text=TeaserInkColor,font=\fontsize{6.84}{7.3}\selectfont]
        at (\TBaxo-5,\ty+5.2) {\tn};%
      \node[anchor=east,text=TeaserAxisColor,font=\fontsize{5.69}{6.1}\selectfont]
        at (\TBaxo-5,\ty-6) {\tu};%
      \fill[TeaserTrackColor,rounded corners=4.18pt]
        (\TBaxo,\ty+1.42) rectangle (\TBaxo+\TBaxw,\ty+9.78);%
      \fill[TeaserTrackColor,rounded corners=4.18pt]
        (\TBaxo,\ty-9.78) rectangle (\TBaxo+\TBaxw,\ty-1.42);%
      \fill[TeaserMultitaskColor,rounded corners=4.18pt]
        (\TBaxo,\ty+1.42) rectangle ({\TBx{\tm}},\ty+9.78);%
      \fill[TeaserSSLColor,rounded corners=4.18pt]
        (\TBaxo,\ty-9.78) rectangle ({\TBx{\ts}},\ty-1.42);%
      \draw[TeaserFullSupColor,line width=1.5pt]
        ({\TBx{\tf}},\ty-10.48) -- ({\TBx{\tf}},\ty+10.48);%
    }%
    \draw[TeaserAxisColor,line width=0.4pt] (\TBaxo,5) -- (\TBaxo+\TBaxw,5);%
    \foreach \tv in {60,70,80,90,100}{%
      \draw[TeaserAxisColor,line width=0.4pt] ({\TBx{\tv}},5) -- ({\TBx{\tv}},2.6);%
      \node[anchor=north,text=TeaserAxisColor,font=\fontsize{5.69}{6.1}\selectfont]
        at ({\TBx{\tv}},2.6) {\tv};%
    }%
    \fill[TeaserMultitaskColor,rounded corners=0.6pt]
      (\TBaxo,141.12) rectangle (\TBaxo+4.95,146.07);%
    \node[anchor=west,text=TeaserInkColor,font=\fontsize{6.84}{7.3}\selectfont]
      at (\TBaxo+7.31,143.59) {Multitask};%
    \fill[TeaserSSLColor,rounded corners=0.6pt]
      (\TBaxo+47.17,141.12) rectangle (\TBaxo+52.13,146.07);%
    \node[anchor=west,text=TeaserInkColor,font=\fontsize{6.84}{7.3}\selectfont]
      at (\TBaxo+54.48,143.59) {SSL};%
    \draw[TeaserFullSupColor,line width=1.5pt]
      (\TBaxo+77.83,140.53) -- (\TBaxo+77.83,146.66);%
    \node[anchor=west,text=TeaserInkColor,font=\fontsize{6.84}{7.3}\selectfont]
      at (\TBaxo+81.37,143.59) {Fully sup.};%
    \pgfresetboundingbox
    \useasboundingbox (0,-1.86) rectangle (\TLeftW,147.71);%
  \end{tikzpicture}%
}

\newcommand{\nathabcell}{%
  \includegraphics[width=\TeaserPanelW, height=\TeaserPanelH]%
    {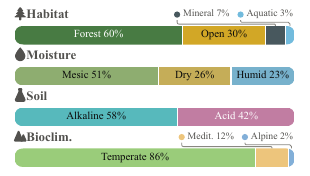}%
}
\newcommand{\TeaserSplitOpts}{shift=+5mm}

\newlength{\TGap}      \setlength{\TGap}{8pt}
\newlength{\TCellW}    \setlength{\TCellW}{0.30727\linewidth}
\newlength{\TCellH}    \setlength{\TCellH}{0.17\linewidth}
\newlength{\TLeftW}
\setlength{\TLeftW}{\dimexpr\linewidth-2\TCellW-2\TGap\relax}
\newlength{\SpiderDesignW}
\setlength{\SpiderDesignW}{300pt}
\newcommand{\TeaserCapSkip}{5pt}    %
\newcommand{\TeaserPanelSkip}{12pt} %
{\setlength{\tabcolsep}{0pt}%
\begin{tabular}{@{}l@{\hspace{\TGap}}l@{}}
\parbox[t]{\TLeftW}{%
  \vspace{0pt}%
  \centerline{\resizebox{0.95\linewidth}{!}{
\begin{tikzpicture}[
    x=1cm,
    y=1cm,
    font=\small,
    line cap=round,
    line join=round
]

\definecolor{malibu}{RGB}{145,143,245}
\definecolor{fractal}{RGB}{77,128,70}
\definecolor{sensat}{RGB}{218,168,34}
\definecolor{others}{RGB}{190,119,158}

\def\barW{10.6}
\def\barH{0.70}
\def\barY{0}

\def\xMalibu{8.05}
\def\xFractal{9.30}
\def\xSensat{9.70}
\def\xEnd{10.60}

\node[anchor=west, font=\large] at (0,1.05)
    {Largest densely annotated aerial benchmarks};

\begin{scope}
    \clip[rounded corners=0.28cm]
        (0,\barY) rectangle (\barW,\barY+\barH);

    \fill[malibu]  (0,\barY) rectangle (\xMalibu,\barY+\barH);
    \fill[fractal] (\xMalibu,\barY) rectangle (\xFractal,\barY+\barH);
    \fill[sensat]  (\xFractal,\barY) rectangle (\xSensat,\barY+\barH);
    \fill[others]  (\xSensat,\barY) rectangle (\xEnd,\barY+\barH);

    \draw[white, line width=1.2pt]
        (\xMalibu,\barY) -- (\xMalibu,\barY+\barH);
    \draw[white, line width=1.2pt]
        (\xFractal,\barY) -- (\xFractal,\barY+\barH);
    \draw[white, line width=1.2pt]
        (\xSensat,\barY) -- (\xSensat,\barY+\barH);
\end{scope}

\node[font=\large] at (4.25,\barY+0.35) {
    \textbf{MALiBU3D} 59.5B
};

\draw[fractal, line width=0.8pt, rounded corners=2pt]
    (8.68,\barY)
    -- (8.68,-0.12)
    -- (1.35,-0.12)
    -- (1.35,-0.48);

\fill[fractal] (1.35,-0.48) circle (0.09);

\node[anchor=west, font=\normalsize] at (1.62,-0.48)
    {Fractal 9.3B};

\draw[sensat, line width=0.8pt, rounded corners=2pt]
    (9.50,\barY)
    -- (9.50,-0.20)
    -- (4.25,-0.20)
    -- (4.25,-0.48);

\fill[sensat] (4.25,-0.48) circle (0.09);

\node[anchor=west, font=\normalsize] at (4.52,-0.48)
    {SensatUrban 2.8B};

\draw[others, line width=0.8pt, rounded corners=2pt]
    (10.15,\barY)
    -- (10.15,-0.28)
    -- (7.90,-0.28)
    -- (7.90,-0.48);

\fill[others] (7.90,-0.48) circle (0.09);

\node[anchor=west, font=\normalsize] at (8.17,-0.48)
    {+17 next 6.9B};
\end{tikzpicture}
}}\par
  \vspace{\TeaserCapSkip}%
  {\small\textbf{a)} \DATASETNAME{} contains \POINTRATIO{} times more points
   than all densely annotated aerial datasets combined.\par}
  \vspace{\TeaserPanelSkip}%
  \transfercell\par
  \vspace{\TeaserCapSkip}%
{\small\textbf{b)}
Probing representations learned on \DATASETNAME{} through multitask supervision or self-supervised learning (SSL) approaches fully supervised performance on external datasets.
\par}%
}%
&%
\parbox[t]{\dimexpr2\TCellW+\TGap\relax}{%
  \vspace{0pt}%
  \begin{tabular}{@{}c@{\hspace{\TGap}}c@{}}
\splitpanel[\TeaserSplitOpts]{\TeaserPanelW}{\TeaserPanelH}{\TeaserSplitAngle}{\TeaserSplitGap}%
  {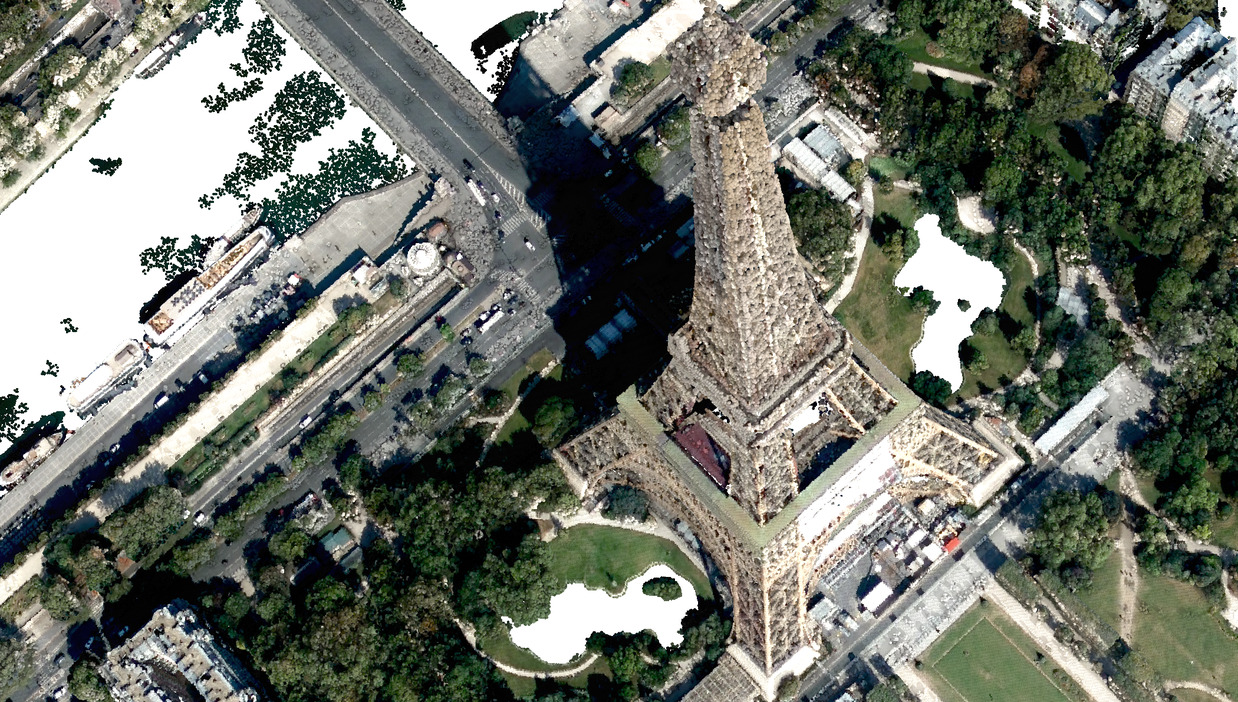}%
  {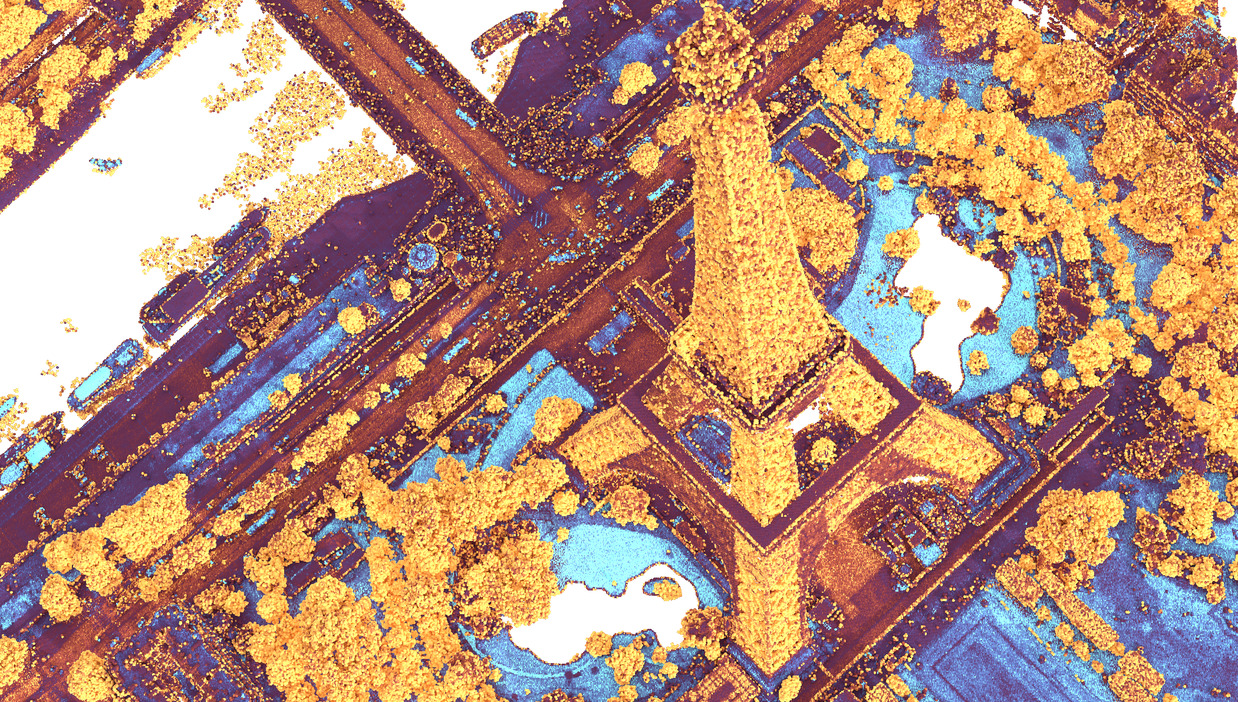}%
& \includegraphics[width=\TeaserPanelW, height=\TeaserPanelH]{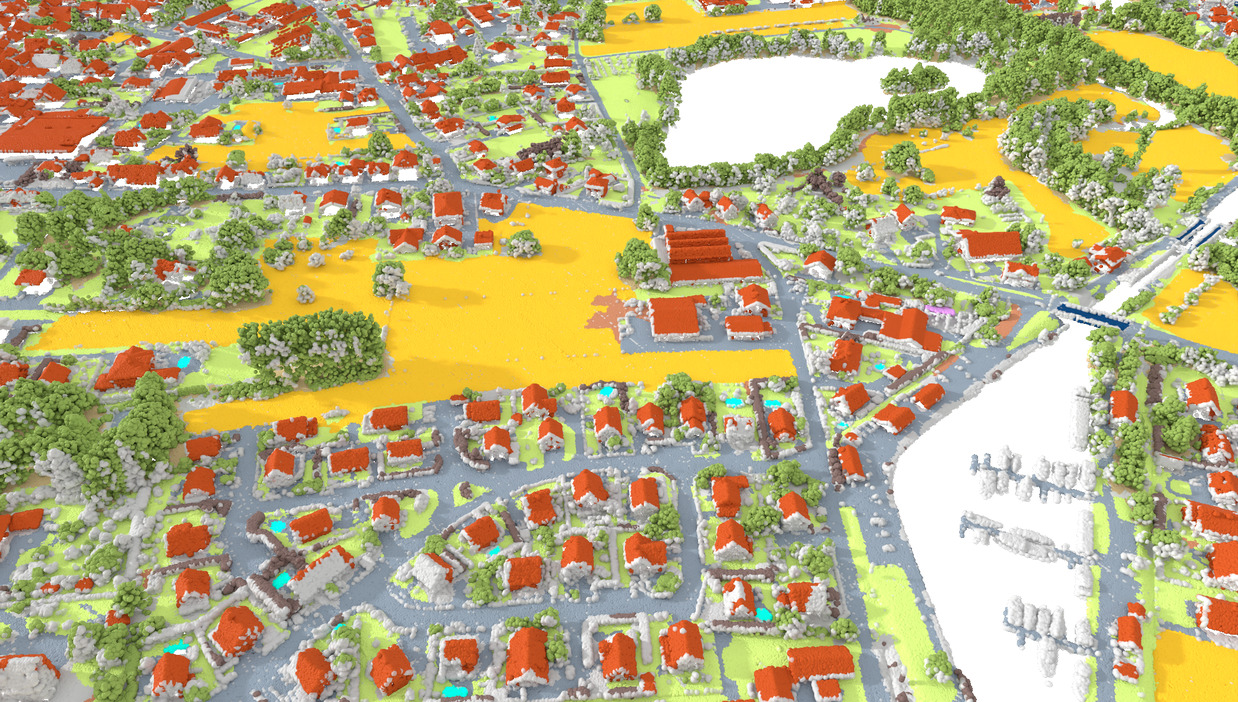}
\\
RGB / Intensity & Land cover
\\
\includegraphics[width=\TeaserPanelW, height=\TeaserPanelH]{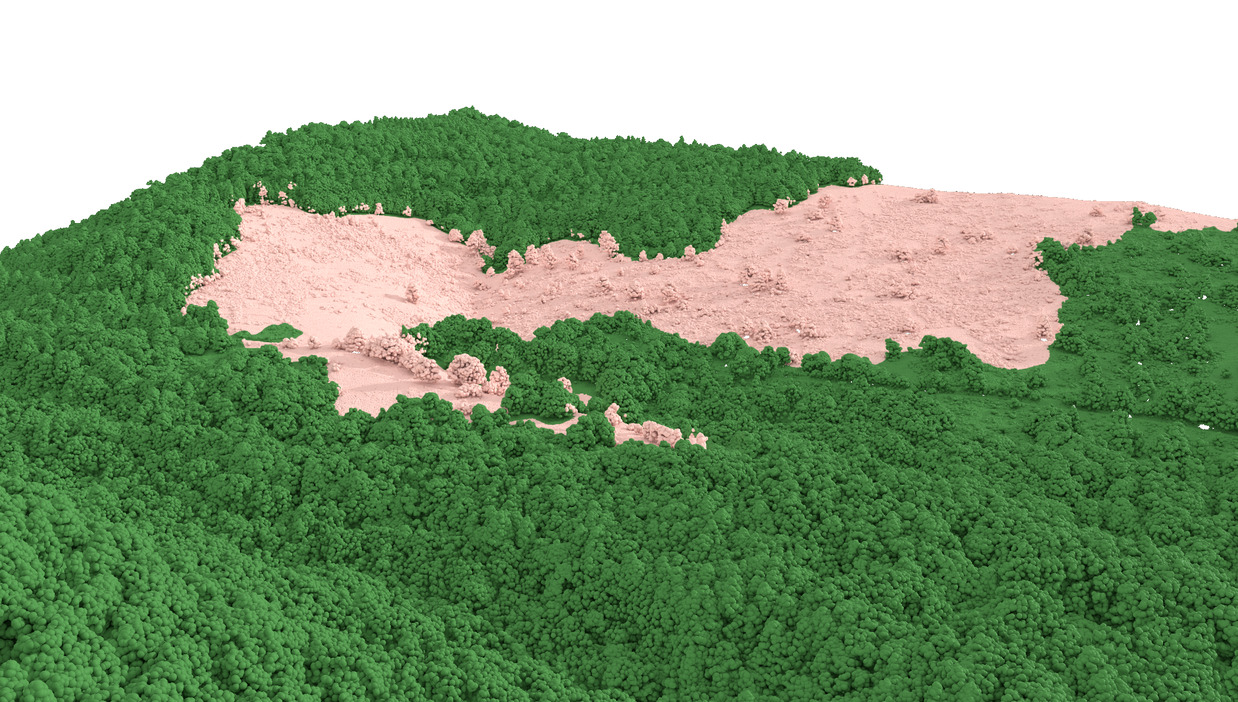}
& %
\nathabpanel{teaser}{\TeaserPanelW}{\TeaserPanelH}

\\
Forest cover & Natural habitat $^\star$ 
\\
\includegraphics[width=\TeaserPanelW, height=\TeaserPanelH]{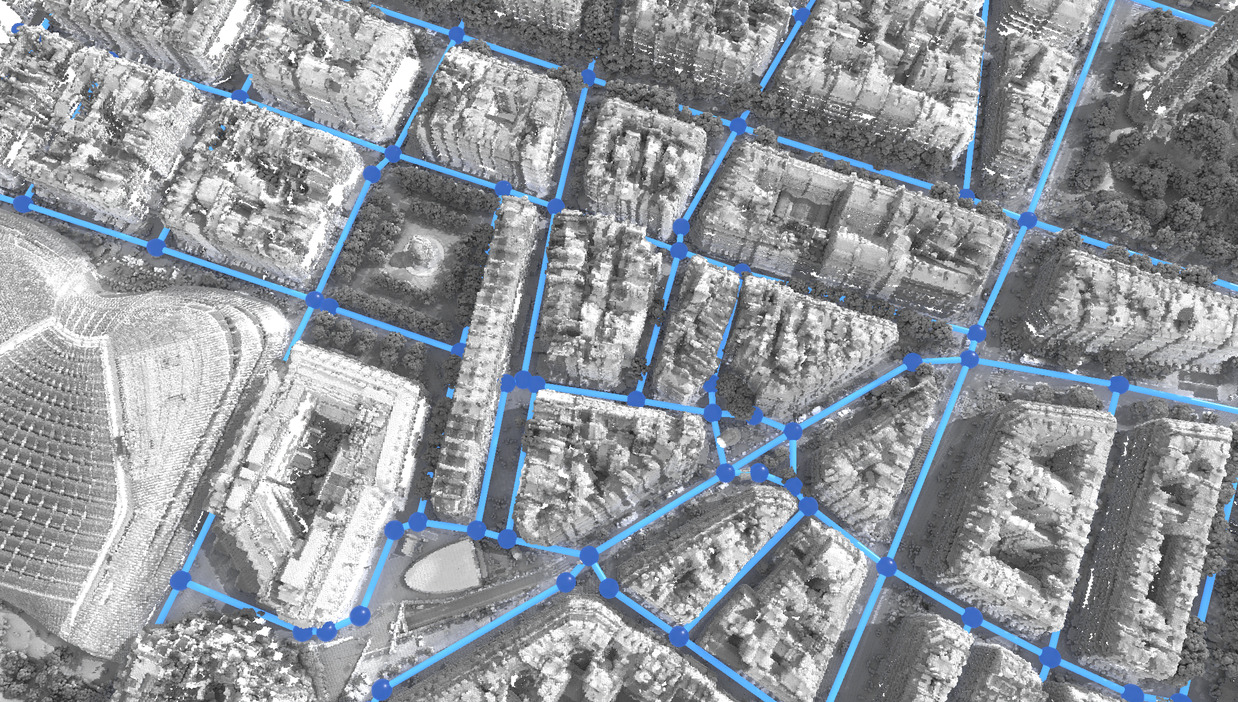}
& 
\includegraphics[width=\TeaserPanelW, height=\TeaserPanelH]{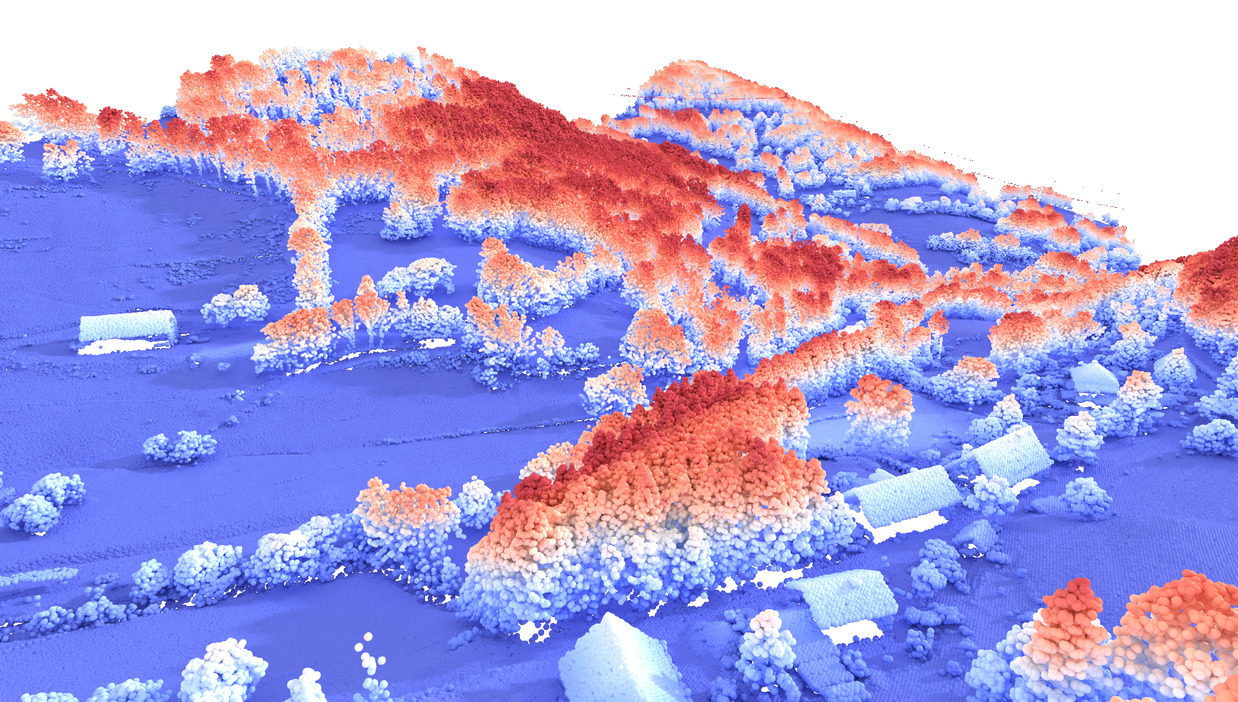}%

\\
Road network & Elevation
  \end{tabular}%
}%
\end{tabular}}

\captionof{figure}{
\textbf{\textcolor{black}{\DATASETNAME}}
is a large-scale aerial LiDAR dataset with dense multitask annotations spanning semantic, ecological, geometric, and network-level properties of 3D scenes.
The dataset supports both comprehensive architeture benchmarking and large-scale representation learning for airborne LiDAR. $^\star$~Natural habitat is provided per $100 \times 100\,\mathrm{m}$ tile, the distribution displayed here is for the entire dataset.
}
\label{fig:teaser}
\vspace{2mm}
}]
\makeatother

\begin{abstract}
We introduce \DATASETNAME, a large-scale multitask benchmark spanning \AREA{} across metropolitan France and comprising \NPOINTSTXT{} LiDAR points, each annotated for five tasks: land-cover segmentation, forest-cover segmentation, natural-habitat distribution estimation, road-network prediction, and elevation regression.
We benchmark \NARCH{} established 3D architectures across these tasks, and investigate the potential of \DATASETNAME{} for training ALS foundation models through supervised multitask and self-supervised pretraining.
We find that simple linear probes on frozen backbones approach fully supervised state-of-the-art performance across \NEXTERNAL{} external datasets.
Despite the abundance and diversity of available annotations, self-supervised pretraining often yields more transferable representations than multitask supervision.
These results establish \DATASETNAME{} as both a comprehensive benchmark for
3D architectures and a large-scale training ground for trans-
ferable ALS representations.
The dataset, codebase, and trained models are available at \href{https://louisgeist.github.io/malibu}{louisgeist.github.io/malibu}.
\end{abstract}

\section{Introduction}

Airborne Laser Scanning (ALS) enables the acquisition of dense 3D point clouds over large areas, with modern national-scale campaigns reaching densities of approximately $20$ points per square meter. Unlike optical imagery, ALS directly measures geometry and provides accurate information about terrain, buildings, roads, and vegetation. LiDAR additionally records reflectance and partially penetrates vegetation canopies, revealing vertical structure otherwise difficult to recover from imagery alone. These properties make ALS a key modality for applications as diverse as land cover mapping~\cite{yan2015urbanlandcoverclassification}, road network extraction~\cite{zhao2012roadnetwork,caltagirone2019lidarcamerafusion},  forestry~\cite{fogel2024opencanopy}, habitat monitoring~\cite{kissling2024towardsmonitoringhabitatcondition}, and ecosystem assessment~\cite{nascetti2023biomassters}.

Yet, existing densely annotated aerial 3D datasets remain limited in scale and scope. They typically cover small areas~\cite{kolle2021hessigheim,hu2020towards}, focus on a specific environment such as cities~\cite{zolanvari2019dublincity,Li2023hrhdhk} or forests~\cite{kalinicheva2022wildforest,gaydon2024pureforest}, and usually provide supervision for a single task. As a result, current 3D benchmarks capture only a fraction of the geographic diversity and potential applications of ALS, limiting both the evaluation of 3D models and the learning of transferable ALS representations.

To address these limitations, we introduce \DATASETNAME, a \textbf{M}ultitask \textbf{A}erial \textbf{Li}DAR \textbf{B}enchmark for large-scale 3D scene \textbf{U}nderstanding.
We construct our benchmark by combining and harmonizing existing open-access geospatial resources, including point clouds from the French national LiDAR HD program~\cite{lidarhd}, data from FLAIR-Hub~\cite{ign2025flairhub}, and complementary thematic vector and raster products released by the French national mapping agency (IGN).
The dataset comprises \NPOINTSTXT{} LiDAR points over \AREA{} across metropolitan France, approximately \POINTRATIO{} times as many points as all publicly available densely annotated aerial datasets combined. 
It spans a range of urban, agricultural, forested, mountainous, and coastal scenes, offering a diversity of landscapes unprecedented in existing 3D benchmarks.
Each point is associated with LiDAR intensity and aligned aerial RGB, together with labels derived from authoritative national geospatial products for five complementary tasks: land-cover segmentation, natural-habitat distribution estimation, road-network prediction, forest-cover segmentation, and elevation regression. By bringing these heterogeneous annotations onto the same 3D acquisitions, \DATASETNAME provides a common training ground for models that must jointly capture semantic, ecological, geometric, and infrastructural network properties of large-scale scenes.

We first establish a comprehensive benchmark by training \NARCH{} established 3D architectures under a common multitask protocol. Beyond benchmarking, the scale and diversity of \DATASETNAME{} make it an ideal pretraining resource for general-purpose ALS representations. We consider both supervised multitask and self-supervised pretraining, freeze the resulting backbones, and evaluate them with lightweight probes on \NEXTERNAL{} external datasets spanning different geographic regions, acquisition settings, and downstream tasks. Both pretraining strategies yield highly transferable representations, reaching performance competitive with state-of-the-art fully supervised approaches despite keeping the backbone frozen. These results highlight \DATASETNAME{} as a large-scale training ground for transferable ALS models.

Our contributions are threefold:
\begin{itemize}
    \item \textbf{A new scale for densely annotated ALS.}
    We introduce \DATASETNAME, comprising \NPOINTSTXT{} aerial LiDAR points over \AREA{} with RGB, intensity, and supervision for five complementary tasks.%

    \item \textbf{A unified multitask benchmark.}
    We benchmark \NARCH{} representative 3D architectures under a common protocol across semantic, ecological, geometric, and network-level prediction tasks.

    \item \textbf{Transferable representations for ALS.}
    We show that both supervised multitask and self-supervised pretraining on \DATASETNAME{} yield transferable representations, reaching performance competitive with state-of-the-art fully supervised approaches on external datasets using only lightweight probing.
\end{itemize}

\section{Related Work}

\begin{table*}[t]
\centering
\small

\caption{
\textbf{Large-scale aerial 3D datasets with dense annotations.}
We compare acquisition modality, number of annotated points, point density, covered area, per-point \emph{attributes}, supported \emph{tasks}, and dataset \emph{focus}.
Numbers next to task icons indicate the number of classes; $15{+}2$ denotes two distinct tasks of the same family.
With $\NPOINTSB$B annotated points, \protect\DATASETNAME{} is more than \POINTRATIO{} times larger than all \NPRIORDATASETS{} other \PRIORSCOPE{} combined, and is the only dataset supervising more than two task families.
The final row aggregates statistics over the next \NPRIOROTHERS{} largest aerial 3D datasets identified in the literature.
See \cref{tab:downstream_datasets} for the complete comparison. 
}
\label{tab:datasets_rw}
\providecommand{\OURSBG}{white}
\providecommand{\ZEBRAROW}{\rowcolor{gray!10}}
\small
\setlength{\tabcolsep}{4.5pt}
\renewcommand{\arraystretch}{1.2}
\begin{tabular}{@{} l c c r r r c c c @{}}
\toprule
\hdr{Dataset} & \hdr{Year} & \hdr{Sensor} & \chdr{Points} &
  \chdr{Density} & \chdr{Surface} &
  \hdr{Attributes} & \hdr{Tasks} & \hdr{Focus} \\[-1.1mm]\cmidrule(lr){2-2}\cmidrule(lr){3-3}\cmidrule(lr){4-4}\cmidrule(lr){5-5}\cmidrule(lr){6-6}\cmidrule(lr){7-7}\cmidrule(lr){8-8} \cmidrule(lr){9-9} \noalign{\vskip-1.3mm}
 & & & \cuhdr{$\times 10^9$} & \cuhdr{pts/m$^2$} &
  \cuhdr{km$^2$} & \attrHdr & \tasksHdr & \focusHdr \\
\midrule
\rowcolor{\OURSBG} \textbf{\DATASETNAME \!\malibu{3.5}} & 2026 & \sensLi & \bfseries \NPOINTSB\hphantom{\cmp} & \bfseries \DENSITY\hphantom{\cmp}\hphantom{.0} & \bfseries \AREARAW\hphantom{\cmp}\hphantom{.0} &  \attr{1}{1} & \tasks{12}{15+2}{}{v}{r} & \focus{1}{1}{1}{1} \\
\ZEBRAROW Fractal \cite{gaydon2024fractalultralargescaleaeriallidar} & 2024 & \sensLi & 9.3\hphantom{\cmp} & 37\hphantom{\cmp}\hphantom{.0} & 250\hphantom{\cmp}\hphantom{.0} &  \attr{1}{1} & \tasks{}{7}{}{}{} & \focus{1}{1}{0}{0} \\
SensatUrban \cite{hu2020towards} & 2021 & \sensPh & 2.8\hphantom{\cmp} & 647\hphantom{\cmp}\hphantom{.0} & 4.4\hphantom{\cmp} &  \attr{1}{0} & \tasks{}{13}{}{}{} & \focus{0}{1}{0}{0} \\
\ZEBRAROW UrbanBis \cite{Yang_2023urbanbis} & 2023 & \sensPh & 2.5\hphantom{\cmp} & 234\hphantom{\cmp}\hphantom{.0} & 10.8\hphantom{\cmp} &  \attr{1}{0} & \tasks{}{7}{1}{}{} & \focus{0}{1}{0}{0} \\
Campus3D \cite{Li_2020campus3d} & 2020 & \sensPh & 0.9\hphantom{\cmp} & 593\hphantom{\cmp}\hphantom{.0} & 1.6\hphantom{\cmp} &  \attr{1}{0} & \tasks{}{14}{4}{}{} & \focus{0}{1}{0}{0} \\
\ZEBRAROW ECLAIR \cite{eclair2024} & 2024 & \sensLi & 0.6\hphantom{\cmp} & 57\hphantom{\cmp}\hphantom{.0} & 10.3\hphantom{\cmp} &  \attr{1}{1} & \tasks{}{11}{}{}{} & \focus{0}{1}{1}{0} \\
\addlinespace[1.5pt]
\hairrule
\addlinespace[1.5pt]
\aggr{\itshape Next \NPRIOROTHERS{} together} & \aggr{2014--24} & \icLidarSens[CSens!35!white]\,\icPhoto[CSens!35!white] &  \aggr{\PRIOROTHERSB}\hphantom{\cmp} & \aggr{3--800}\hphantom{\cmp}\hphantom{.0} &  \aggr{\PRIOROTHERSAREA\hphantom{\cmp}\hphantom{.0}} &  \attr{3}{3} & \tasksfade &  \focus{2}{2}{2}{0} \\
\bottomrule
\end{tabular}

\footnotesize
\begin{tabular}{
l@{\;:\;} r@{\;}l r@{\;}l 
l@{\;:\;} r@{\;}l r@{\;}l r@{\;}l r@{\;}l r@{\;}l}
\bf Sensor & \icLidarSens & LiDAR &
\icPhoto & photogrammetry &
\bf Tasks & \icCls & classification &
\icSs & segmentation &
\icIs & instance &
\icVec & network &
\icReg & regression 
\\
\multicolumn{16}{c}{
\begin{tabular}{
l@{\;:\;} 
r@{\;}l r@{\;}l
l@{\;:\;} 
r@{\;}l r@{\;}l r@{\;}l r@{\;}l}
\bf Attributes & \icRGB & RGB & 
\icLid & LiDAR intensity &
\bf Focus &
\icEnv & environment &
\icUrb & urban &
\icElec & electrical infrastructure &
\icRoad & roads
\end{tabular}
}
\end{tabular}
\end{table*}

\paragraph{Aerial 3D datasets.}
Aerial 3D data support a wide range of applications, including urban
mapping~\cite{hu2020towards,Yang_2023urbanbis}, natural-environment
monitoring~\cite{puliti2023forinstance,gaydon2024pureforest}, and
electrical-infrastructure mapping~\cite{eclair2024}.
They are acquired either directly in 3D through Airborne Laser
Scanning~\cite{wehr1999airborne} or reconstructed from aerial imagery
using photogrammetry~\cite{remondino2012uav}.

Existing densely annotated aerial 3D datasets remain limited in scale,
totaling roughly $20$B points across the \NPRIORDATASETS{} datasets we identified in the
literature since 2019; see \cref{tab:datasets_rw}.
To alleviate this scarcity, several datasets include synthetic annotated
point clouds~\cite{chen2022stpls3d,Griffiths2019SynthCityAL}, at the cost
of a synthetic-to-real domain gap~\cite{chen2022stpls3d,zhao2021epointda}.
Recent work \cite{salvatierra2026benchmarking} proposes a large-scale study comparable to ours in scope, but no dataset has been released, yet.
In contrast, \DATASETNAME{} provides $59$B open-access points acquired from real ALS
data and annotated from manual and authoritative sources.

\paragraph{3D analysis methods.}
3D architectures have evolved from point-based MLPs~\cite{qi2017pointnet,qi2017pointnetpp,hu2020randla}
to point convolutions~\cite{li2018pointcnn,thomas2019kpconv}, sparse voxel
networks~\cite{graham20183d,choy20194d}, and more recently
transformers~\cite{zhao2021point,wu2024point,yue2025litept,yilmaz2026voltransformer}.
Superpoint-based approaches~\cite{landrieu2018spg,robert2023efficient} provide an alternative representation designed for scalability.
Several architectures have also been specifically tailored to
ALS~\cite{mao2025twin,li2020dance,lin2020lgenet}, while
Myria3D~\cite{gaydon2022myria3d} provides a mature open-source pipeline for
large-scale ALS processing.

\paragraph{Multitask 3D learning.}
Multitask learning has been explored for LiDAR perception, particularly in autonomous driving, where shared backbones jointly tackle segmentation, detection, and occupancy estimation~\cite{ye2022lidarmultinet,zhou2024lidarformer,chen2025m3net}.
Auxiliary geometric or semantic objectives have also been used for domain adaptation~\cite{michele2024saluda}.
\DATASETNAME{} instead provides joint supervision across five heterogeneous
geospatial tasks spanning semantics, geometry, ecology, and network extraction.

\paragraph{3D representation learning.}
The limited availability of 3D data has motivated approaches that transfer
knowledge from pretrained 2D models to point clouds~\cite{zhou2023uni3d,puy24scalr,knaebel2026ditr}.
Recent methods such as Sonata~\cite{wu2025sonata} and
Utonia~\cite{zhang2026utonia} learn transferable representations using self-supervision
on large collections of unlabelled indoor or automotive 3D scenes, but not aerial.
For ALS specifically, Xiu et al.~\cite{xiu2025advancing} use BEV-MAE~\cite{lin2024bev}
to pretrain on large-scale USGS 3DEP acquisitions.
Our work investigates the complementary setting in which large-scale dense multitask supervision is available, and compares supervised and self-supervised pretraining on the same ALS data.
\section{The \DATASETNAME Benchmark}
We describe the construction and characteristics of the dataset in \cref{sec:lidar}, its annotations in \cref{sec:labels}, and the evaluated methods in \cref{sec:evaluated}.

\subsection{LiDAR Acquisition}
\label{sec:lidar}

\DATASETNAME{} combines large-scale ALS acquisitions across metropolitan France with several authoritative sources of geospatial annotations.

\paragraph{Extent.}
The spatial extent of \DATASETNAME{} corresponds to the overlap between the French national LiDAR HD program~\cite{lidarhd} and FLAIR-HUB~\cite{ign2025flairhub}, which provides reference land-cover annotations.
This yields \NZONES{} zones, for a total area of \AREA and \DISKSIZE{} on disk. Each zone is further subdivided into $100 \times 100\,\mathrm{m}$ \emph{tiles}.
We follow the train/validation/test split of FLAIR-HUB, defined at the level of French administrative departments and separated by spatial buffers to limit geographic leakage.

\begin{figure*}[t]
    \centering
    \centering
\setlength{\tabcolsep}{2pt}
\renewcommand{\arraystretch}{0.9}
\begin{tabular}{@{}ccccc@{}}
\includegraphics[width=0.19\textwidth]{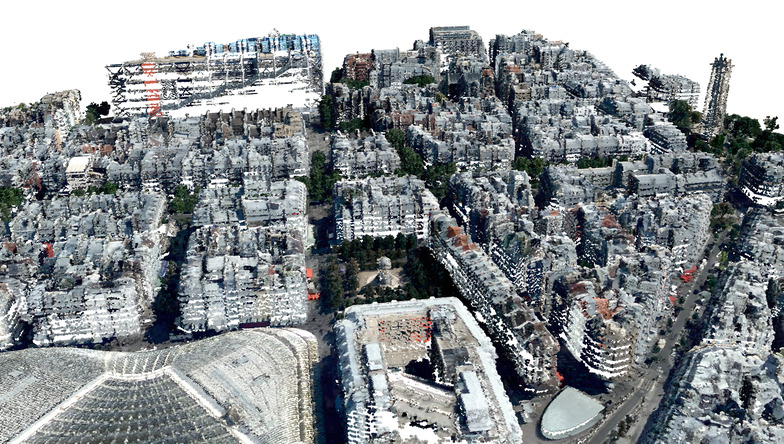} &
\includegraphics[width=0.19\textwidth]{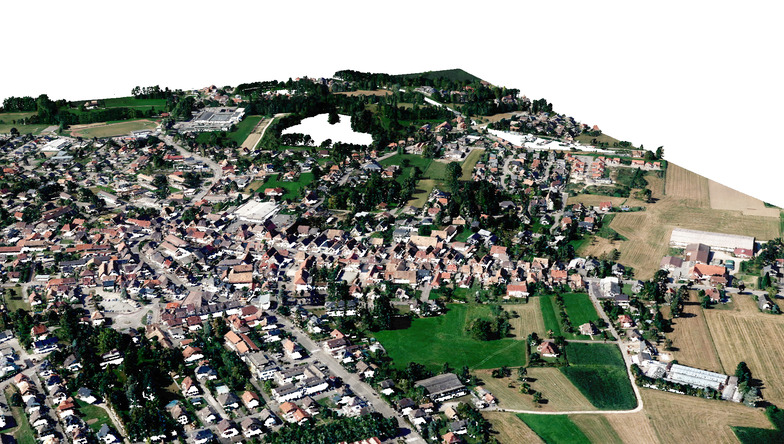} &
\includegraphics[width=0.19\textwidth]{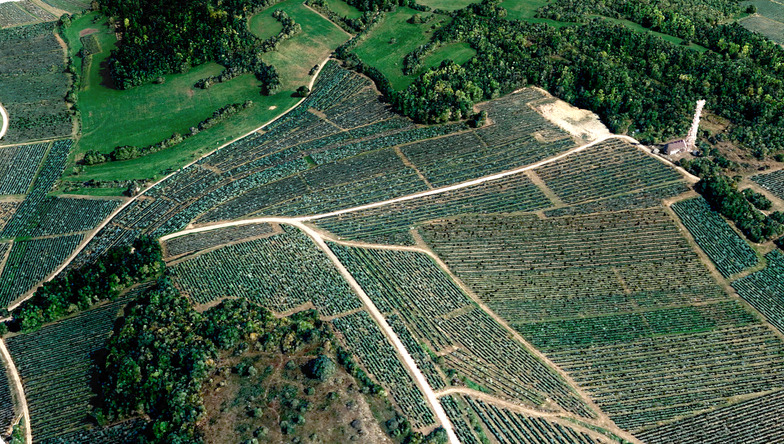} &
\includegraphics[width=0.19\textwidth]{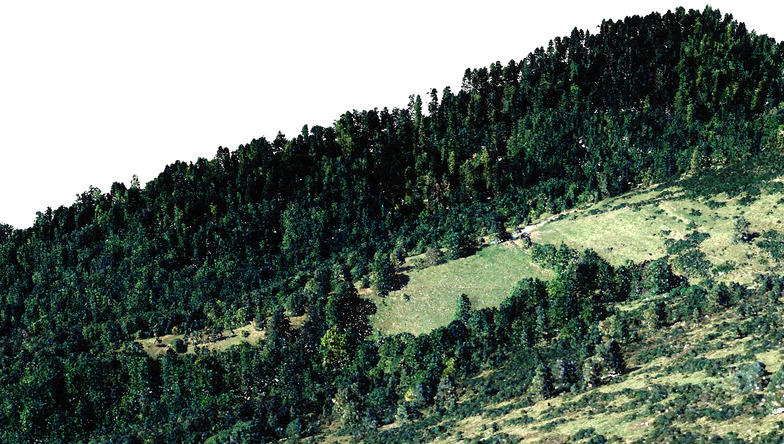} &
\includegraphics[width=0.19\textwidth]{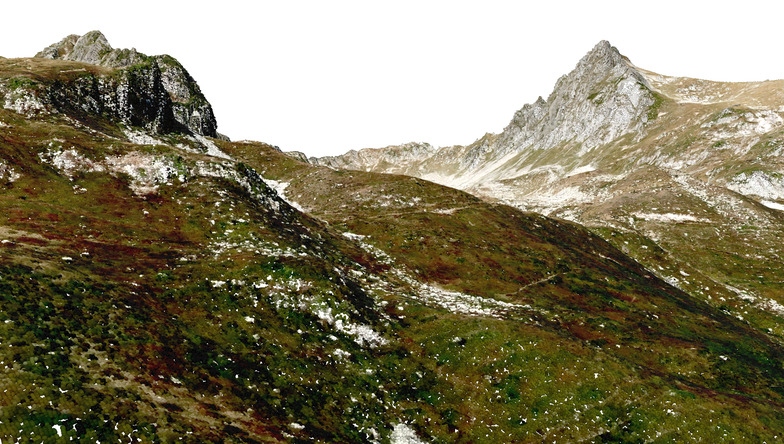} \\[2pt]
\small Urban &
\small Peri-urban &
\small Agriculture &
\small Forest &
\small Mountain

\end{tabular}

    \caption{\textbf{Landscape diversity of \DATASETNAME.} Representative RGB-colored ALS scenes covering various environments.}
    \label{fig:diversity}
\end{figure*}

\begin{figure}[h]
    \centering
    \input{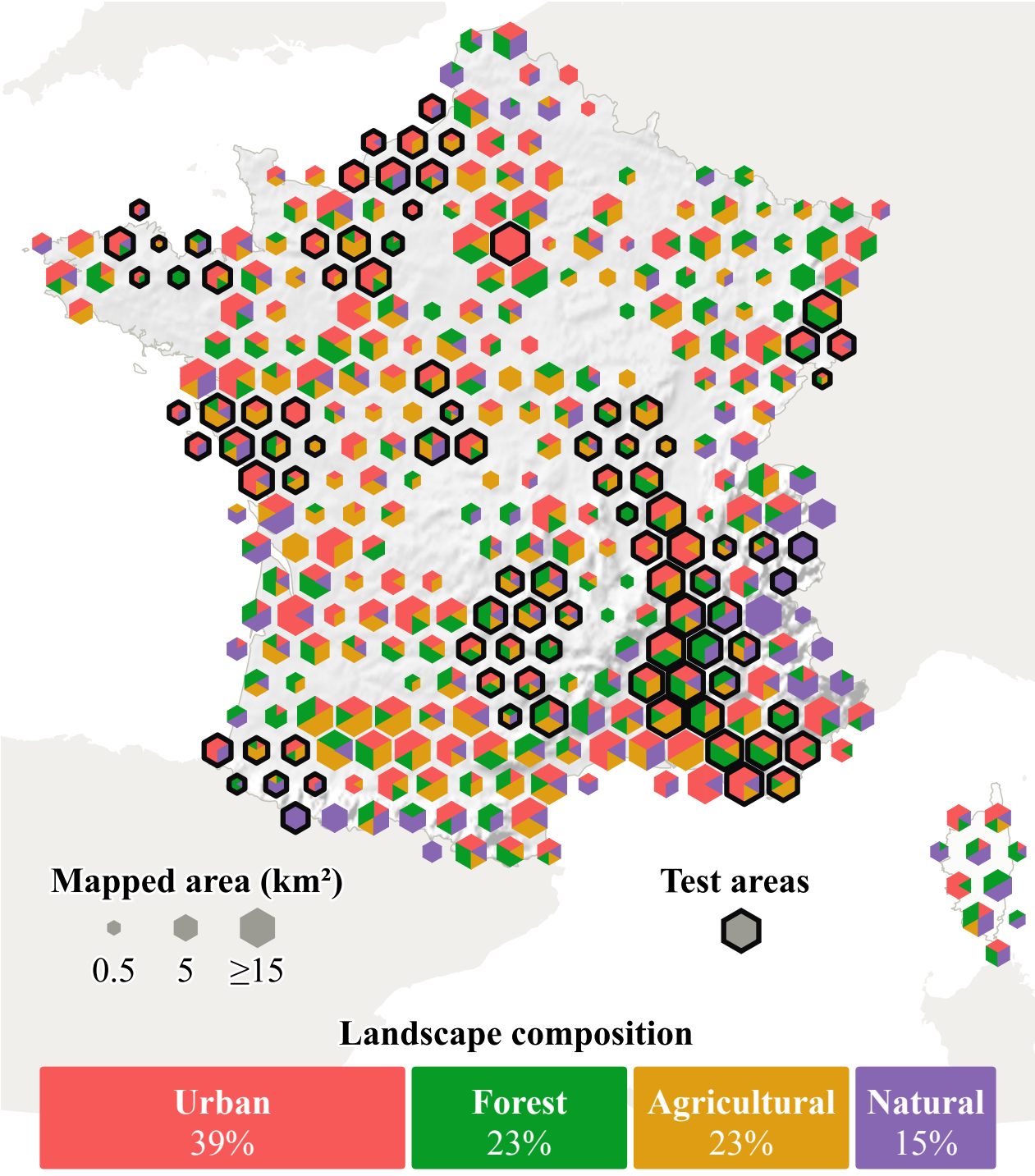}
    \vspace{-2mm}
    \caption{\textbf{Spatial distribution and composition of \DATASETNAME.} Each $45\,\mathrm{km}^2$ hexagonal cell carries the local area covered, the composition of landscapes, and test areas.}
    \label{fig:map_france}
\end{figure}

\DATASETNAME{} is restricted to metropolitan France, where nationwide open-access LiDAR acquisitions coincide with multiple nationwide sources of high-quality geospatial annotations.
Nonetheless, the dataset spans a broad diversity of landscapes, from dense urban areas and agricultural plains to extensive forests and high-altitude mountain environments (\cref{fig:diversity,fig:map_france}).
This diversity is also reflected climatically, with metropolitan France spanning oceanic, Mediterranean, continental, and alpine conditions~\cite{joly2010types}.

\paragraph{LiDAR acquisition.}
The point clouds originate from the French LiDAR HD program~\cite{lidarhd}.
Acquisitions were carried out by several surveying companies~\cite{lidarhdDC} under common quality requirements, including a minimum density of $10$ pulses per square meter, reduced to $5$ pulses per square meter above $3{,}200$\,m elevation.
Actual densities are generally substantially higher: \DATASETNAME{} contains approximately \NPOINTSTXT{} points, with an average density of $\DENSITY$ points per square meter.
The specified positional accuracy is at most $50$\,cm horizontally and $10$\,cm vertically in RMSE.

Each point is provided with 3D coordinates,  LiDAR intensity and RGB values sampled from IGN aerial orthophotography at $20$\,cm resolution~\cite{bdortho}.
The RGB and LiDAR acquisitions are not simultaneous, with a median delay of \MEDIANGAP{} days between them. 
Further details on the delay distribution are provided in \cref{fig:acquisition_gap_hist}.

\subsection{Annotations}
\label{sec:labels}

We define five complementary tasks relating to the geometric, semantic, and ecological properties of ALS scenes. For each task, we describe the annotation source and evaluation metric. Label visualizations are shown in \cref{fig:teaser}.

\paragraph{Land-cover segmentation.}
This task consists in assigning each 3D point one of $15$ land-cover classes: $\{$\emph{building}, \emph{greenhouse}, \emph{infrastructure}, \emph{bridge}, \emph{swimming pool}, \emph{water}, \emph{impervious surface}, \emph{agricultural soil}, \emph{soil under vegetation}, \emph{other soil}, \emph{vineyard}, \emph{brushwood}, \emph{herbaceous vegetation}, \emph{deciduous vegetation}, and \emph{coniferous vegetation}$\}$.

The annotations combine the very-high-resolution 2D land-cover labels from FLAIR-HUB~\cite{ign2025flairhub} with the native 3D labels provided by LiDAR HD.
FLAIR-HUB provides high-quality, manually produced surface annotations, but cannot directly distinguish vertically overlapping structures.
Conversely, the LiDAR HD labels provide direct 3D information, but are produced semi-automatically and follow a coarser semantic taxonomy.
We combine both sources to obtain accurate point-level labels while resolving ambiguities inherent to the 2D annotations.
The complete merging procedure is described in \cref{sec:supp:landcover}.
We evaluate predictions using mean intersection-over-union (mIoU) across classes.

\paragraph{Natural habitat distribution estimation.}
This task consists in characterizing the ecological properties of each $100 \times 100\,\mathrm{m}$ tile.
We use vector ecological labels from CarHab~\cite{CarHab}, organized along four complementary axes:
\begin{itemize}
    \item \emph{Habitat type}: \{open, forest, mineral, aquatic\};
    \item \emph{Moisture regime}: \{humid, mesic, dry\};
    \item \emph{Soil chemistry}: \{acidic, alkaline\};
    \item \emph{Bioclimatic zone}: \{alpine, temperate, Mediterranean\}.
\end{itemize}
Some locations are not annotated along one or several axes, in which case the corresponding labels are treated as void.

CarHab polygons are not delineated at the centimeter-scale precision of the LiDAR point clouds.
Rather than assigning hard habitat labels to individual points, we therefore aggregate the non-void annotations within each tile into an empirical class distribution for each ecological axis.
Each tile is thus associated with four probability distributions over $4$, $3$, $2$, and $3$ classes, respectively, for a total of $12$ values.
We evaluate predictions using the total variation distance between the predicted and reference distributions~\cite[Eq.~1]{gibbs2002choosing}, averaged over valid ecological axes (\cref{eq:nathab_metric}).

\paragraph{Road network prediction.}
This task consists in recovering the road network from the ALS point cloud. Ground-truth networks are derived from the BDTOPO database~\cite{bdtopo} and converted into graphs following a procedure inspired by DeepRoadMapper \cite{mattyus2017deeproadmapper} and described in \cref{sec:suppmat_networks}. Predictions take the form of binary road maps at $1$\,m spatial resolution and are converted into graphs through morphological cleaning, skeletonization, graph extraction and simplification, and local topological repair.

We evaluate the resulting graphs using Average Path Length Similarity (APLS)~\cite{vanetten2019spacenet}, which compares shortest paths in the predicted and reference networks, capturing both geometric and topological accuracy (\cref{eq:apls,tab:param_apls}).

\paragraph{Forest coverage segmentation.}
This task consists in predicting a binary forest/non-forest raster. The annotations are derived from the IGN Masque Forêt product~\cite{masqueforet}, which delineates forest areas following the FAO (Food and Agriculture Organisation) definition of forests \cite{fao2000forestdefinitions}. This definition accounts for the extent, canopy cover, and potential height of tree stands while excluding predominantly agricultural and urban land uses. We evaluate forest-cover predictions using intersection-over-union (IoU).

\paragraph{Elevation regression.}
This task consists in estimating the elevation to the ground of each 3D point. Reference elevations are obtained by subtracting the FLAIR-HUB Digital Terrain Model (DTM)~\cite{ign2025flairhub} from the absolute LiDAR elevation $z$. The resulting target therefore captures the vertical structure of the scene independently of terrain elevation. We evaluate predictions using mean absolute error (MAE).

\subsection{Evaluated Methods}
\label{sec:evaluated}

We evaluate a diverse set of state-of-the-art, general-purpose 3D backbones on \DATASETNAME, spanning point-based, convolutional, attention-based, and superpoint-based architectures.

\paragraph{Backbones.}
We consider the following architectures:

\begin{itemize}
    \item \textbf{Myria3D}~\cite{gaydon2022myria3d}:
    a reference toolkit for large-scale ALS processing based on RandLA-Net~\cite{hu2020randla}.

    \item \textbf{SparseUNet}~\cite{pointcept2023}:
    a U-Net architecture based on sparse 3D convolutions~\cite{graham20183d,choy20194d}.

    \item \textbf{KPConvX}~\cite{thomas2024kpconvx}:
    a modernized variant of KPConv~\cite{thomas2019kpconv}, which performs continuous space convolutions.

    \item \textbf{PTv3}~\cite{wu2024point}:
    an architecture combining sparse convolutions with serialized point attention.

    \item \textbf{LitePT}~\cite{yue2025litept}:
    an architecture that leverages convolutions for low-level geometry, attention for high-level relation.

    \item {\textbf{Volt}~\cite{yilmaz2026voltransformer}:
    a non-hierarchical transformer operating on 3D voxel patches with global self-attention.
    }

    \item \textbf{EZ-SP}~\cite{geist2026ezsp}:
    a superpoint-based architecture building on SPT~\cite{robert2023efficient}, designed for  inference on large point clouds.
\end{itemize}

For SparseUNet, PTv3, LitePT, and KPConvX,
we use the implementations from the Pointcept repository~\cite{pointcept2023}.
We standardize inference across methods by removing test-time augmentation, precomputed surface normals, and overlapping test-time partitioning.
Unless stated otherwise, we follow the hyperparameters recommended by the official implementations for outdoor datasets.
For LitePT, we reduce the learning rate to $5 \times 10^{-4}$, as the default value leads to training instabilities on \DATASETNAME{}.
For SparseUNet, we use the same optimization strategy as the other methods: AdamW~\cite{loshchilov2017decoupled} with a weight decay of $5 \times 10^{-3}$ and a OneCycleLR schedule~\cite{smith2018superconvergence_onecyclelr}.
{Small architectural adaptations to aerial point clouds are described in \cref{sec:supp:aerial_adapt}.}

\paragraph{Task-specific heads and losses.}

All evaluated backbones produce point-wise 3D features.
To support the five tasks of \DATASETNAME, we equip every backbone with the same lightweight task-specific heads and losses.

\begin{itemize}
    \item \textbf{Land-cover segmentation.}
    A linear layer maps each point feature to class logits.
    We optimize the sum of cross-entropy and Lov\'asz--Softmax losses~\cite{berman2018lovaszsoftmax}.

    \item \textbf{Habitat distribution estimation.}
    A linear layer maps each point feature to $12$ logits, which are converted by group-wise softmax operations into four ecological distributions.
    These point-level distributions are then mean-pooled over the annotated points of the tile.
    We optimize the average KL divergence over the four ecological axes.

    \item \textbf{Road network prediction.}
    Point features are max-pooled onto a $1 \times 1$\,m raster grid.
    A linear layer predicts a binary road/non-road logit for each cell, supervised with weighted cross-entropy.

    \item \textbf{Forest-cover segmentation.}
    Point features are average-pooled onto a $1 \times 1$\,m raster grid.
    A linear layer predicts a binary forest/non-forest logit for each cell, supervised with cross-entropy and Lov\'asz.

    \item \textbf{Elevation regression.}
    A linear layer maps each point feature to a scalar elevation prediction.
    Because elevation errors can vary substantially, particularly around tall structures and complex terrain, we use a Huber loss~\cite{girshickICCV15fastrcnn}.
\end{itemize}

\begin{table*}[t]
\centering
\caption{\textbf{Benchmarking 3D architectures on \DATASETNAME.}
Models are trained on the training split, with checkpoints selected based on validation land-cover mIoU. All results are reported on the held-out test split. Training times are measured on NVIDIA A100 GPUs, and inference throughput on a single A100 with a batch size of one tile and eight data-loading workers.
For Sonata, ``$920+105$'' denotes pretraining and fine-tuning times, respectively; for EZ-SP, ``$20+49$'' denotes preprocessing and training times. Nat.\ Hab.\ denotes natural habitat distribution estimation. mIoU, APLS, TV, and IoU are expressed in percent, and MAE in meters.}
\label{tab:flair3d}
\resizebox{\linewidth}{!}{

\begin{tabular}{lrr<{\hspace{0.6em}}ccccccc}
    
    \toprule
        \multirow{2}{*}{Models}  & 
        \multicolumn{1}{c}{\# param.} & 
        \multicolumn{1}{c}{Train time} & 
        Inference & 
        
    \multicolumn{1}{c}{Land cover} &
        \multicolumn{1}{c}{Road graph} & 
        \multicolumn{1}{c}{Nat. hab.} &
        \multicolumn{1}{c}{Forest} &
        Elevation
        &
        \multirow{2}{*}{\shortstack{Avg \\ rank}}\\
        
        & \multicolumn{1}{c}{$\times 10^6$} & \multicolumn{1}{c}{GPU-h $\downarrow$}& $\times 10^6$ pts/s $\uparrow$
        & mIoU $\uparrow$
        & APLS $\uparrow$
        & TV $\downarrow$
        & IoU $\uparrow$
        & MAE $\downarrow$
        \\
        
    \cmidrule(r){1-1} 
    \cmidrule(lr){2-4} 
    \cmidrule(lr){5-5} 
    \cmidrule(lr){6-6} 
    \cmidrule(lr){7-7} 
    \cmidrule(lr){8-8}   
    \cmidrule(lr){9-9} 
    \cmidrule(lr){10-10 }
     Sonata \cite{wu2025sonata} & 124.8 & 920\,{+}\,105 & 1.5 & 71.6 \first & 45.6\first & 25.7\second & 87.3\first & 0.97\second & 1.4 \\  %
     \ZEBRAROW LitePT \cite{yue2025litept} & 45.1  & 51  & 2.7 & 71.5 \second & 41.6\hphantom{\first} & 25.5\first & 86.8\second & 1.07\hphantom{\first} & 3.3 \\  %
     SpUNet \cite{pointcept2023} & 42.3 & 41 & 4.1 & 68.4\hphantom{~\first} & 40.3\hphantom{\first} & 27.6\hphantom{\first} & 86.6\hphantom{\first} & 0.97\first & 3.9 \\  %
     \ZEBRAROW Volt \cite{yilmaz2026voltransformer} & 23.7 & 62 & 3.9 & 68.2\hphantom{~\first} & 43.0\second & 26.5\hphantom{\first} & 85.9\hphantom{\first} & 1.03\hphantom{\first} & 4.2 \\  %
     PTv3 \cite{wu2024point} & 46.2  & 79 & 1.6 & 67.5\hphantom{~\first} & 42.6\third & 27.7\hphantom{\first} & 86.6\hphantom{\first} & 0.99\third & 4.3\\  %
     \ZEBRAROW EZ-SP \cite{geist2026ezsp} & 1.0 & 20\,{+}\,49 & 0.8 & 70.8\third & 41.8\hphantom{\first} & 26.4\third & 86.2\hphantom{\first} & 1.07\hphantom{\first} & 4.3 \\  %
     KPConvX \cite{thomas2024kpconvx} & 13.5  & 329 & 0.4 & 66.7\hphantom{~\first} & 38.5\hphantom{\first} & 29.4\hphantom{\first} & 84.4\hphantom{\first} & 1.04\hphantom{\first} & 6.6 \\  %
     \ZEBRAROW Myria3D \cite{gaydon2022myria3d} & 1.1  & 89 & 0.3  & 56.0\hphantom{~\first} & 31.2\hphantom{\first} & 32.0\hphantom{\first} & 79.4\hphantom{\first} & 1.46\hphantom{\first} & 8.0 \\  %
     \bottomrule
\end{tabular}

}
\end{table*}

\paragraph{Multitask learning.}

Jointly optimizing five heterogeneous tasks is challenging because their losses operate at different scales and induce gradients of different magnitudes.
We therefore introduce a lightweight dynamic loss-balancing strategy inspired by GradNorm~\cite{chen2017gradnorm}, with the objective of maintaining comparable gradient magnitudes across tasks.

Instead of computing task-specific backward passes at every iteration, we periodically measure the gradient norm induced by each task on the shared backbone for a single batch.
We maintain an exponential moving average (EMA) of these norms and use it to rescale the corresponding loss terms.
This procedure incurs little computational overhead while improving multitask performance, see \cref{tab:ablation_intern_supp} for a quantitative analysis of its impact.

\paragraph{Self-supervised pretraining.}
To assess the potential of self-supervised learning at the scale of \DATASETNAME, we additionally pretrain PTv3 using the Sonata objective~\cite{wu2025sonata} on the same point clouds, without annotations.
We report in \cref{tab:flair3d} the performance of this model after joint fine-tuning on all five tasks.

\paragraph{Modality masking.}
All models use seven point features: 3D coordinates, RGB, and LiDAR intensity.
Following Utonia~\cite{zhang2026utonia}, we randomly drop RGB and intensity at both point and scene levels during pretraining, enabling inference without these modalities.

\section{Experiments}

We first benchmark the selected architectures on the five tasks of \DATASETNAME{} (\cref{sec:internal}). We then assess the value of \DATASETNAME{} as a pretraining dataset for general-purpose ALS representations by transferring the learned features to \NEXTERNAL{} external datasets through lightweight linear probing (\cref{sec:external}). Finally, we ablate the main design choices of our training pipeline in \cref{sec:ablation}.

\subsection{Benchmarking on \DATASETNAME}
\label{sec:internal}

\paragraph{Protocol.}
We train each architecture on the five supervised tasks of \DATASETNAME{} jointly for $200{,}000$ iterations.
All model selection and dataset-specific hyperparameter tuning are performed exclusively on the validation split.
We report the performance on the held-out test split.

\begin{figure*}[t]
\centering
\centering
\setlength{\tabcolsep}{2pt}
\newlength{\nhcellW}\setlength{\nhcellW}{0.19\textwidth}
\newlength{\nhcellH}\setlength{\nhcellH}{0.128\textwidth}
\newlength{\qcellH}\setlength{\qcellH}{0.12675\textwidth}
\newcommand{\rowlab}[1]{\raisebox{\dimexpr 0.5\qcellH-6pt\relax}[0pt][0pt]{\rotatebox[origin=c]{90}{#1}}}
\newcommand{\qcell}[1]{\includegraphics[width=0.19\textwidth]{figure/data/qualitative/#1.jpg}}
\begin{tabular}{@{}c ccccc@{}}
 & Land cover
 & Road graph
 & Natural\ habitat
 & Forest
 & Elevation \\

 \rowlab{Input}
 & \qcell{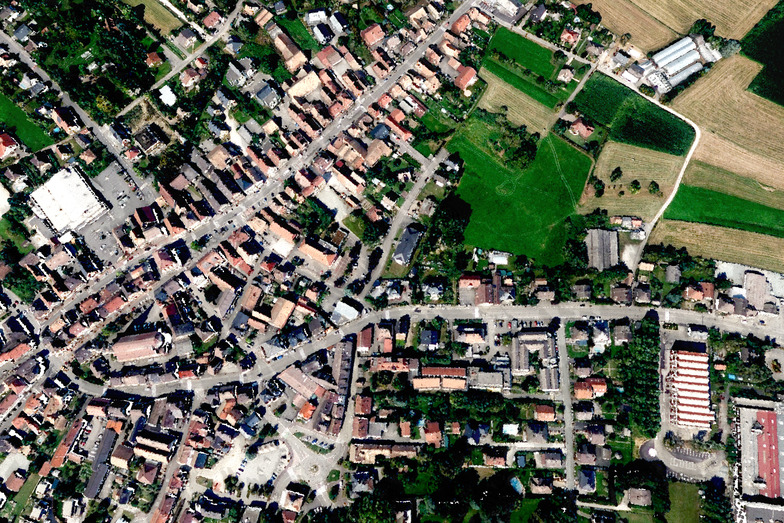}
 & \qcell{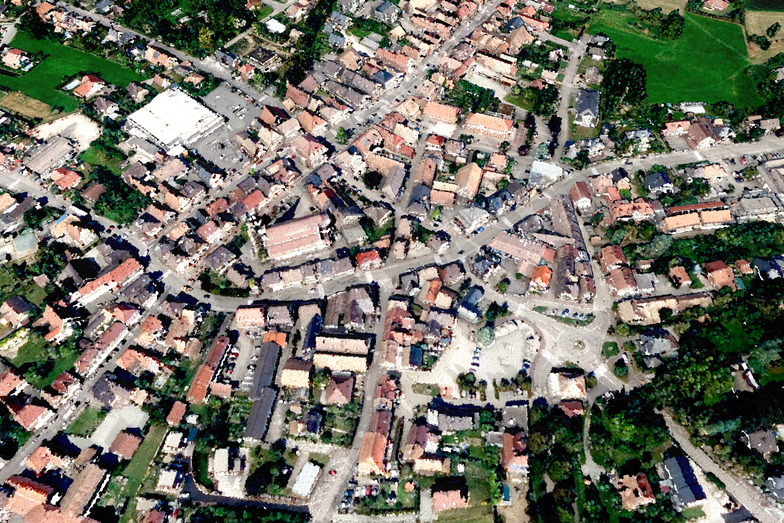}
 & \qcell{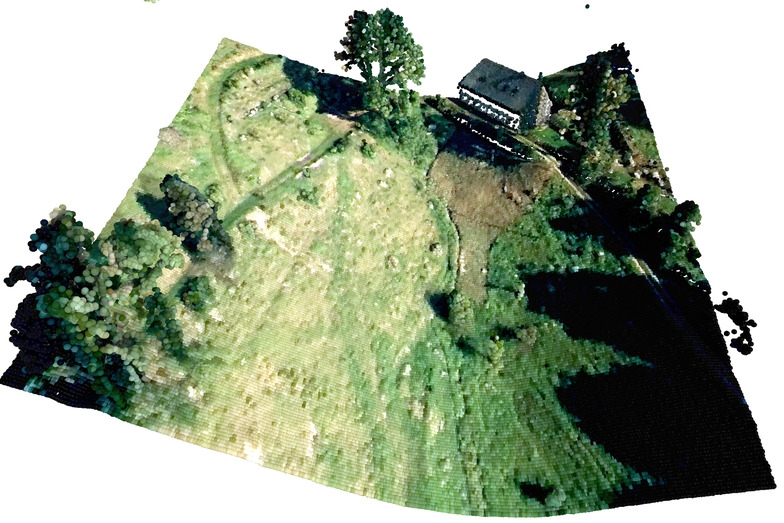}
 & \qcell{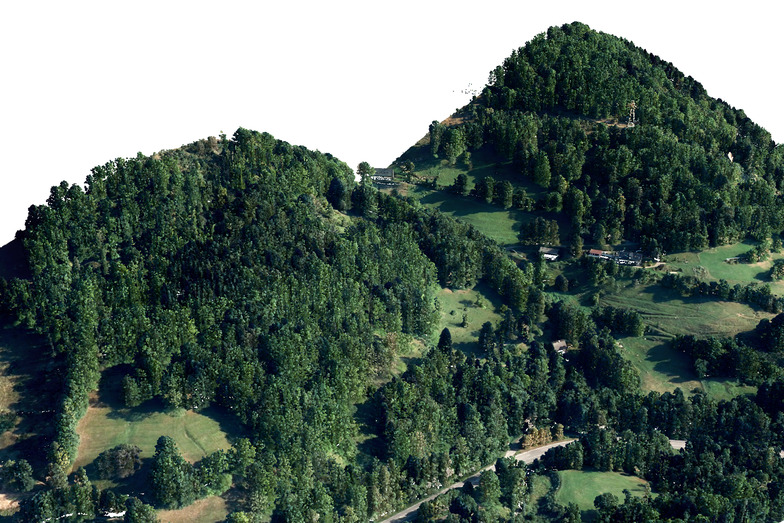}
 & \qcell{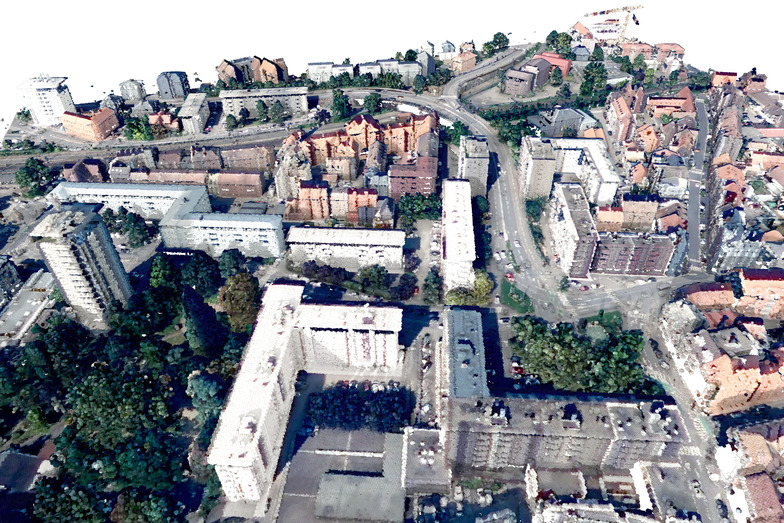} \\

 \rowlab{Ground truth}
 & \qcell{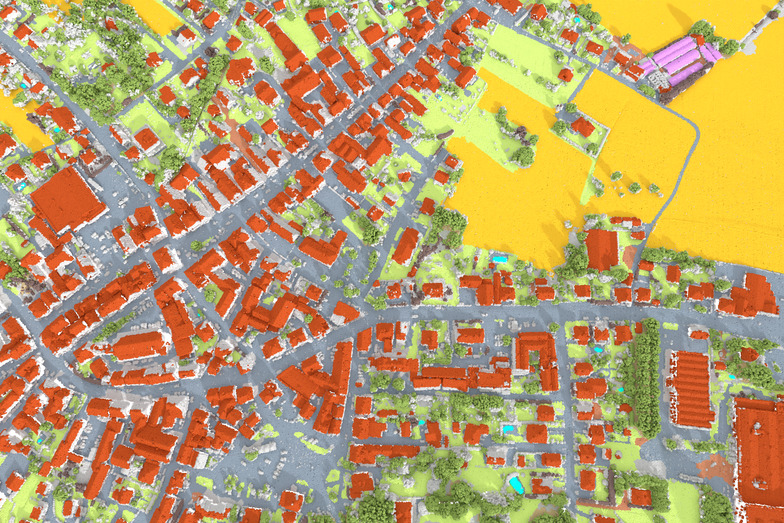}
 & \qcell{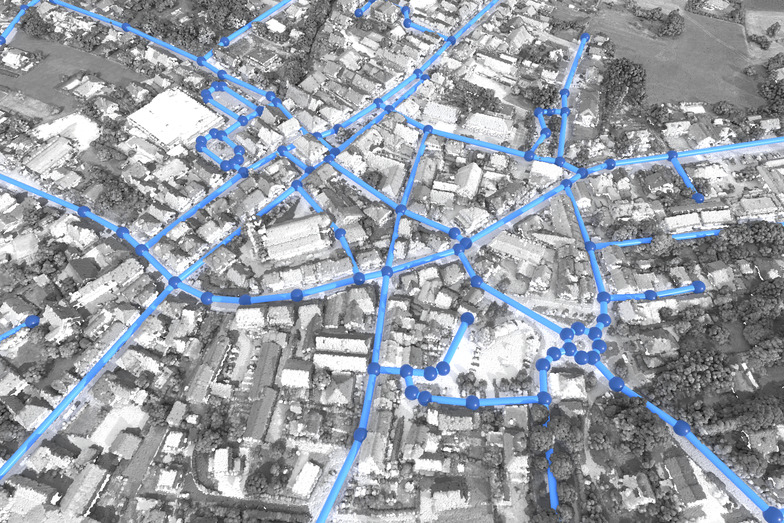}
 & \nathabpanel{gt}{\nhcellW}{\nhcellH}
 & \qcell{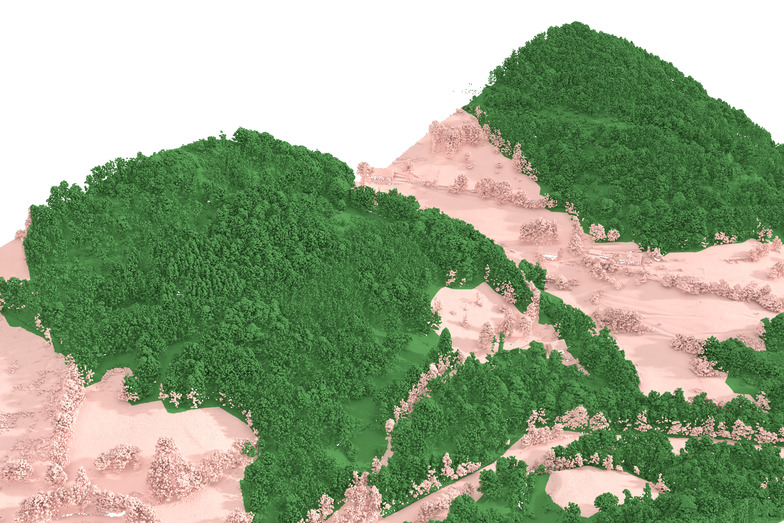}
 & \qcell{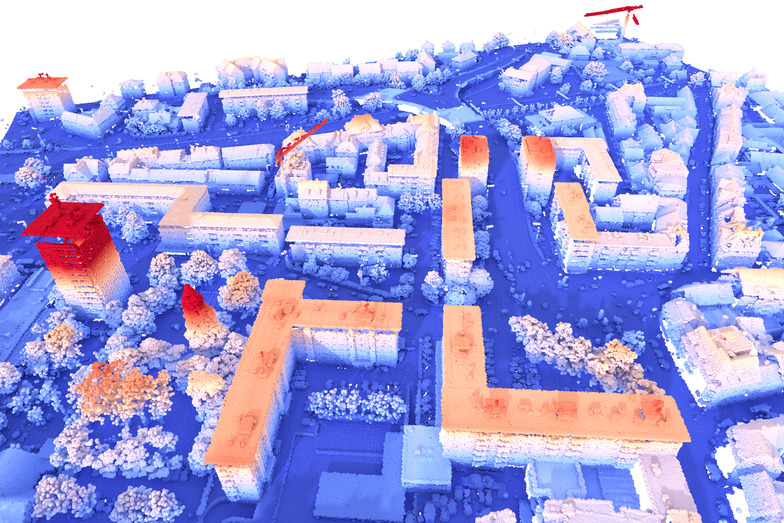} \\

 \rowlab{Predictions}
 & \qcell{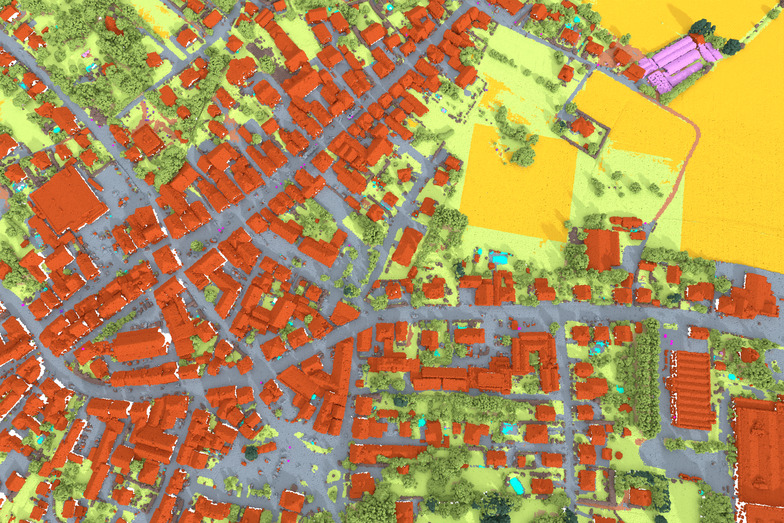}
 & \qcell{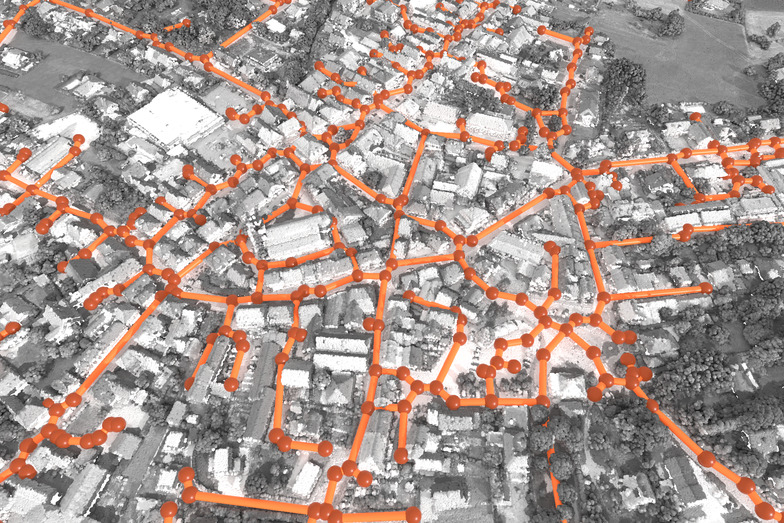}
 & \nathabpanel{pred}{\nhcellW}{\nhcellH}
 & \qcell{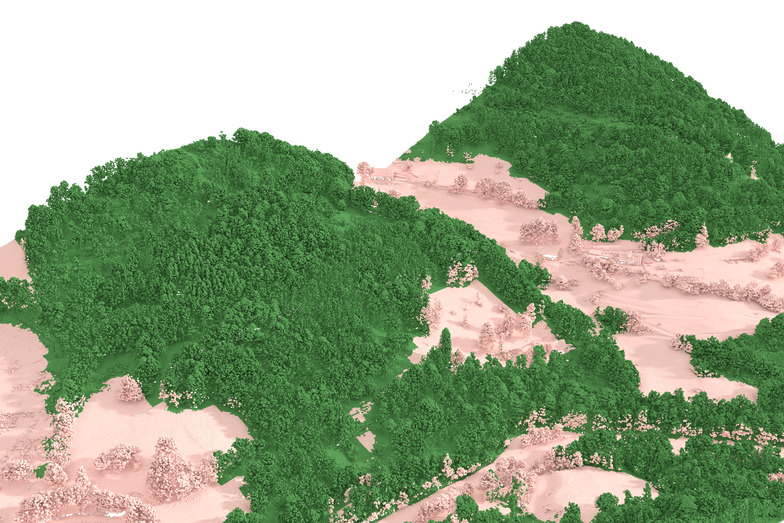}
 & \qcell{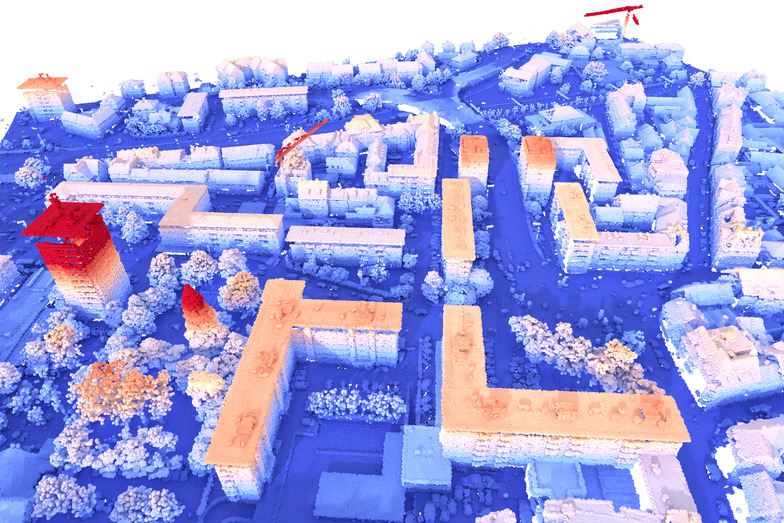} \\
\end{tabular}

\caption{\textbf{Qualitative results on \DATASETNAME.} Predictions from LitePT on the five benchmark tasks: land-cover segmentation, road-network prediction, natural habitat distribution estimation, forest-cover segmentation, and elevation regression.}
\label{fig:quali}
\end{figure*}

\paragraph{Analysis.}
\cref{tab:flair3d} reports the performance of all evaluated architectures on the five tasks.
Overall, model rankings are remarkably consistent across tasks: architectures that perform well on one task tend to perform well on the others, suggesting a shared requirement for expressive representations of large-scale ALS scenes. Height regression is the main exception, suggesting that the architectural requirements of dense geometric regression differ somewhat from those of the other tasks.
Sonata attains the best average rank after self-supervised pretraining and multitask fine-tuning, leading on three of the five tasks.
LitePT remains the strongest fully-supervised model trained from scratch, and the second most efficient training.
\cref{fig:quali} shows qualitative predictions from LitePT across all five \DATASETNAME{} tasks.
{\cref{sec:supp:detailed_results} reports per-class metrics.}

\begin{table*}[t]
\centering
\caption{\textbf{Performance on external datasets.}
SOTA and fully supervised LitePT models are trained from scratch on each target dataset.
All other models are pretrained on \DATASETNAME{} and evaluated via linear probing of frozen backbones.
Probe hyperparameters are tuned per model--dataset pair.
Results are mean~$\pm$~std.\ over $10$ random initializations ($0.0$ denotes std.\ below $0.05$).
Probe sizes are given for DALES.
$^\star$~Without multi-echo features.
$^{\star\star}$~Upper bound on our reduced test set (\cref{sec:supp:pureforest_protocol}).}
\label{tab:perf_ext_data}

\begin{tabular}{lccccccc}
    \toprule
    
    \multirow{2}{*}{Models}
        & \multicolumn{1}{c}{\# param.} 
        & \multicolumn{1}{c}{DALES} %
        & \multicolumn{1}{c}{H3D} %
        & \multicolumn{1}{c}{ECLAIR} %
        & \multicolumn{1}{c}{PureForest} %
        & \multicolumn{1}{c}{OpenGF} %
        & \multicolumn{1}{c}{Avg} \\

         & Probe \fire &
          mIoU $\uparrow$ &  
          mF1 $\uparrow$ &    
          mIoU  $\uparrow$ & 
          mIoU  $\uparrow$ & 
          IoU  $\uparrow$ & 
          rank \\

    \cmidrule(r){1-1}
    \cmidrule(lr){2-2}
    \cmidrule(lr){3-3}
    \cmidrule(lr){4-4}
    \cmidrule(lr){5-5}
    \cmidrule(lr){6-6}
    \cmidrule(lr){7-7}
    \cmidrule(lr){8-8}
    
    \multicolumn{2}{l}{SOTA fully-superv.} &
    81.1 \cite{varney2020dales} &
    76.7 \cite{kolle2021hessigheim} &
    74.8$^\star$ \cite{eclair2024} &
    $<$58.5$^{\star\star}$ \cite{gaydon2024pureforest} &
    95.2 \cite{qin2021opengf} &  -  %
    \\
    \ZEBRAROW 
    \multicolumn{2}{l}{LitePT fully-superv.} &
    83.7\hphantom{ \cite{varney2020dales}} &
    81.5\hphantom{ \cite{varney2020dales}} &
    78.7\hphantom{$^\star$ \cite{varney2020dales}} &
    \hphantom{$<$}78.3\hphantom{$^{\star\star}$\cite{varney2020dales}} &
    89.7\hphantom{ \cite{varney2020dales}} & -  %
    \\
    \addlinespace[0pt] \hairrule \addlinespace[-0.8pt]
    Sonata &
    \hphantom{1}9.9 k &
    77.0$\pm$\footnotesize{0.0}\normalsize\first &
    72.2$\pm$\footnotesize{0.0}\normalsize\third &
    77.4$\pm$\footnotesize{0.2}\normalsize\first &
    67.4$\pm$\footnotesize{0.0}\normalsize\third &
    90.2$\pm$\footnotesize{0.0}\normalsize\second &  %
    2.0
    \\
    \ZEBRAROW
    LitePT &
    11.1 k &
    75.7$\pm$\footnotesize{0.0}\normalsize\second &  %
    75.2$\pm$\footnotesize{0.2}\normalsize\second &
    76.1$\pm$\footnotesize{0.6}\normalsize\second &
    71.6$\pm$\footnotesize{0.0}\normalsize\first &
    88.2$\pm$\footnotesize{0.0}\normalsize\hphantom{\first} &  %
    2.2
    \\               %
    KPConvX &
    \hphantom{1}7.4 k &
    73.9$\pm$\footnotesize{0.0}\normalsize\hphantom{\first} &  %
    75.9$\pm$\footnotesize{0.0}\normalsize\first &
    75.9$\pm$\footnotesize{0.0}\normalsize\third &
    71.3$\pm$\footnotesize{0.0}\normalsize\second &
    90.7$\pm$\footnotesize{0.0}\normalsize\first &  %
    2.2
    \\
    \ZEBRAROW
    PTv3 &
    \hphantom{1}7.9 k &
    70.6$\pm$\footnotesize{0.0}\normalsize\hphantom{\first} &
    69.4$\pm$\footnotesize{0.2}\normalsize\hphantom{\first} &
    68.3$\pm$\footnotesize{0.1}\normalsize\hphantom{\first} &
    67.3$\pm$\footnotesize{0.0}\normalsize\hphantom{\first} &
    88.1$\pm$\footnotesize{1.4}\normalsize\hphantom{\first} &  %
    5.0  %
    \\    %
    EZ-SP &
    \hphantom{1}7.2 k &  %
    75.7$\pm$\footnotesize{0.0}\normalsize\third &  %
    69.6$\pm$\footnotesize{0.9}\normalsize\hphantom{\first} &  %
    70.7$\pm$\footnotesize{0.2}\normalsize\hphantom{\first} &  %
    65.9$\pm$\footnotesize{0.0}\normalsize\hphantom{\first} &
    76.0$\pm$\footnotesize{0.0}\normalsize\hphantom{\first} &  %
    5.0
    \\
    \ZEBRAROW
    Volt &
    \hphantom{1}4.1 k &  %
    71.6$\pm$\footnotesize{0.2}\normalsize\hphantom{\first} &  %
    65.9$\pm$\footnotesize{1.6}\normalsize\hphantom{\first} &  %
    60.4$\pm$\footnotesize{2.0}\normalsize\hphantom{\first} &  %
    64.1$\pm$\footnotesize{0.0}\normalsize\hphantom{\first} &  %
    89.0$\pm$\footnotesize{0.8}\normalsize\third &  %
    5.7  %
    \\
    SpUNet &
    \hphantom{1}4.1 k &
    67.6$\pm$\footnotesize{0.0}\normalsize\hphantom{\first} &
    63.3$\pm$\footnotesize{0.0}\normalsize\hphantom{\first} &
    65.1$\pm$\footnotesize{0.3}\normalsize\hphantom{\first} &
    66.8$\pm$\footnotesize{0.0}\normalsize\hphantom{\first} &
    84.7$\pm$\footnotesize{0.0}\normalsize\hphantom{\first} &  %
    6.4  %
    \\     %
    \ZEBRAROW
    Myria3D &
    \hphantom{1}7.4 k &  %
    61.6$\pm$\footnotesize{0.1}\normalsize\hphantom{\first} &  %
    50.7$\pm$\footnotesize{1.3}\normalsize\hphantom{\first} &  %
    53.3$\pm$\footnotesize{0.2}\normalsize\hphantom{\first} &  %
    64.1$\pm$\footnotesize{0.0}\normalsize\hphantom{\first} &  %
    87.3$\pm$\footnotesize{0.0}\normalsize\hphantom{\first} &  %
    7.5  %
     \\
    \bottomrule
\end{tabular}

\end{table*}

\subsection{Transfer to External 3D Datasets}
\label{sec:external}

We next assess whether pretraining on \DATASETNAME{} produces representations that transfer beyond its training setting.
We consider models pretrained either with our supervised multitask objective, or PTv3 self-supervised following the Sonata recipe~\cite{wu2025sonata}, which takes $920$ GPU-h of training.
We freeze the resulting backbones and train lightweight probes on \NEXTERNAL{} external datasets spanning different acquisition platforms, point densities, geographic regions, and class taxonomies.

\paragraph{External datasets.}
We consider:
\begin{itemize}
    \item \textbf{H3D}~\cite{kolle2021hessigheim}: Located in Hessigheim, Germany, this $74$ million points dataset over $\sim0.1\,\mathrm{km}^2$ and an ultra-high-density of $800$ points per square meter and 11 semantic classes with a focus on building parts and urban objects.

    \item \textbf{DALES}~\cite{varney2020dales}: a large-scale ALS dataset of $10\,\mathrm{km}^2$ urban and suburban scenes around the city of Surrey in Canada, comprising approximately $492$ million points annotated into $8$ semantic classes including small objects such as cars, trucks, and electric poles.

    \item \textbf{ECLAIR}~\cite{eclair2024}: an ALS semantic segmentation dataset with $11$ classes and a particular emphasis on electrical infrastructure, including wires, poles, and towers. ECLAIR covers $\sim10\,\mathrm{km}^2$ of urban scenes around Espoo in Finland at $\sim57\,\mathrm{pt/m}^2$ resolution.

    \item \textbf{PureForest}~\cite{gaydon2024pureforest}: a forest-type classification dataset composed of $50 \times 50$\,m LiDAR tiles.
    Although PureForest shares the LiDAR HD acquisition program with \DATASETNAME{}, its taxonomy differs substantially: PureForest distinguishes $13$ tree species, whereas \DATASETNAME{} only distinguishes deciduous and coniferous vegetation.
    {We avoid geographic overlap with the \DATASETNAME{} train/val split by evaluating on a slightly reduced PureForest test split, see appendix, \cref{sec:supp:pureforest_split}.}

    {\item \textbf{OpenGF}~\cite{qin2021opengf}: an ALS dataset with binary ground / non-ground labels, comprising $542$ million points over $48\,\mathrm{km}^2$.
    }
\end{itemize}

\begin{table*}[t]
\centering
\begin{minipage}[t]{0.2\linewidth}
    \vspace{0pt}
    \caption{\textbf{Ablation study.}
    We evaluate our main design choices.
    Pretraining performance is reported on \DATASETNAME{} with a litePT model for land-cover segmentation and road-network prediction, while transfer performance is evaluated on DALES, H3D, ECLAIR, PureForest, and OpenGF using linear probing.
    Each block compares variants with its {\setlength{\fboxsep}{1.5pt}\protect\colorbox{gray!10}{\strut reference}} row.
    }
    \label{tab:ablation}
\end{minipage}%
\begin{minipage}[t]{0.8\linewidth}
    \vspace{0pt}
    \centering
    \resizebox{\linewidth}{!}{%
        \usetikzlibrary{matrix,calc,backgrounds}%
\newlength{\ablGapW}\setlength{\ablGapW}{2.2em}%
\newlength{\ablPadW}\setlength{\ablPadW}{1.8pt}%
\newcommand{\ablGapBox}[1]{\makebox[\ablGapW][r]{#1}}%
\newcommand{\ablSign}[1]{\makebox[0.55em][r]{#1}}%
\newcommand{\ablPad}[1]{\hspace*{\ablPadW}\strut#1\hspace*{\ablPadW}}%
\newcommand{\ablAbs}[1]%
{\ablPad{\ablGapBox{\ablSign{\phantom{\textminus}}#1}}}
\newcommand{\ablNA}{\ablPad{\ablGapBox{\textcolor{TSame}{\textendash}\hspace{0.45em}}}}%
\newcommand{\ablZero}{\ablPad{\textcolor{TMuted}{\ablGapBox{\ablSign{\phantom{\textminus}}0.0}}}}%
\newcommand{\ablSame}[1]{\textcolor{TSame}{#1}}%
\makeatletter%
\newcommand{\ablGap}[3]{%
  \pgfmathsetmacro{\abl@lvl}{((#3)<0.5) ? 0 : (((#3)<=2) ? 1 : 2)}%
  \ifdim\abl@lvl pt<0.5pt%
    \ablPad{\textcolor{TMuted}%
    {\ablGapBox{\ablSign{#2}#3}}}%
  \else%
    \ifdim\abl@lvl pt<1.5pt \def\abl@mix{20}\else%
    \def\abl@mix{55}\fi%
    \edef\abl@set{\noexpand\colorlet{ablfill}%
    {#1!\abl@mix!white}}\abl@set%
    \tikz[baseline=(p.base)]{%
    \node[%
        anchor=base,%
        outer sep=0pt,%
        inner xsep=1.2pt,%
        inner ysep=-0.5pt,%
        text=TInk,%
        font=\normalsize,%
        rounded corners=2pt,%
        fill=ablfill%
    ] (p) {\strut\ablGapBox{\ablSign{#2}#3}};%
}%
  \fi}%
\makeatother%
\newcommand{\ablNeg}[1]{\ablGap{TGapDown}{\textminus}{#1}}%
\newcommand{\ablPos}[1]{\ablGap{TGapUp}{+}{#1}}%
\newdimen\ablW \newdimen\ablE \newdimen\ablT%
\newcommand{\ablCmid}[3]{%
  \global\ablW=16000pt \global\ablE=-16000pt%
  \foreach \r in {1,...,10}{%
    \pgfextractx{\ablT}{\pgfpointanchor{M-\r-#1}%
    {west}}\ifdim\ablT<\ablW \global\ablW=\ablT\fi%
    \pgfextractx{\ablT}{\pgfpointanchor{M-\r-#2}%
    {east}}\ifdim\ablT>\ablE \global\ablE=\ablT\fi}%
  \draw[TInk, line width=\cmidrulewidth]%
    ($(\ablW+3pt,0)!(#3)!(\ablW+3pt,1)$) -- ($(\ablE-3pt,0)!(#3)!(\ablE-3pt,1)$);%
}
\newsavebox{\ablIconRGB}%
\sbox{\ablIconRGB}{\noRGB}%
\begin{tabular}{c}
\begin{tikzpicture}[%
  every node/.style={inner xsep=2.3pt, inner ysep=1.9pt, outer sep=0pt, text=TInk},
  head/.style={font=\normalsize, text=TInk, align=center},
  lab/.style={font=\normalsize, anchor=west, align=left},
  num/.style={font=\normalsize, anchor=center, align=center},
]
\matrix (M) [
  matrix of nodes,
  nodes in empty cells,
  column sep=0pt,
  row sep=0.6pt,
  column 1/.style={nodes={minimum width=1.9em, inner xsep=0pt, inner ysep=0pt, text height=0pt, text depth=0pt}},
  column 2/.style={nodes={lab, inner xsep=3.4pt}},
  column 3/.style={nodes={lab, inner xsep=3.4pt}},
  column 4/.style={nodes={num}},
  column 5/.style={nodes={num}},
  column 6/.style={nodes={num}},
  column 7/.style={nodes={num}},
  column 8/.style={nodes={num}},
  column 9/.style={nodes={num}},
  column 10/.style={nodes={num}},
  column 11/.style={nodes={num}},
  column 12/.style={nodes={num}},
  row 1/.style={nodes={head, inner xsep=0.8pt, text depth=0.25ex, text height=1.6ex}},
  row 2/.style={nodes={head, inner xsep=0.8pt, text depth=0.25ex, text height=1.6ex}},
] {
  & Dataset & Tasks & w/o & Land cover & Road Graph & DALES & H3D & ECLAIR & PureForest & OpenGF & Mean \\
  & & & & mIoU $\uparrow$ & APLS $\uparrow$ & mIoU $\uparrow$ & mF1 $\uparrow$ & mIoU $\uparrow$ & mIoU $\uparrow$ & IoU $\uparrow$ & probing \\
  & MALiBU3D & Multitask & & \ablAbs{71.5} & \ablAbs{41.6} & \ablAbs{75.7} & \ablAbs{75.2} & \ablAbs{76.1} & \ablAbs{71.6} & \ablAbs{88.2} & \ablAbs{77.4} \\
  & \ablSame{MALiBU3D} & \ablSame{Multitask} & \noGradNormLite{}
    & \ablNeg{1.2} & \ablNeg{11.1} & \ablPos{0.2} & \ablPos{0.4} & \ablZero & \ablNeg{1.5} & \ablNeg{1.1} & \ablNeg{0.4} \\
  & \ablSame{MALiBU3D} & \ablSame{Multitask} & \usebox{\ablIconRGB}
    & \ablNeg{5.6} & \ablPos{0.6} & \ablNA & \ablNeg{3.8} & \ablPos{1.3} & \ablNeg{1.7} & \ablNA & \ablNeg{1.4} \\
  & \ablSame{MALiBU3D} & Land cover &
    & \ablPos{0.1} & \ablNA & \ablPos{0.7} & \ablZero & \ablNeg{2.6} & \ablNeg{4.1} & \ablNeg{2.8} & \ablNeg{1.8} \\[4pt]
  & MALiBU3D & Land cover & & \ablAbs{71.6} & \ablNA & \ablAbs{76.4} & \ablAbs{75.2} & \ablAbs{73.5} & \ablAbs{67.5} & \ablAbs{85.4} & \ablAbs{75.6} \\
  & ECLAIR & \ablSame{Land cover} &
    & \ablNA & \ablNA & \ablNeg{0.6} & \ablNeg{1.8} & \ablNA & \ablNeg{1.9} & \ablNeg{3.5} & \ablNeg{2.0} \\[4pt]
  & MALiBU3D & Sonata & & \ablNA & \ablNA & \ablAbs{77.0} & \ablAbs{72.2} & \ablAbs{77.4} & \ablAbs{67.4} & \ablAbs{90.2} & \ablAbs{76.8} \\
  & ECLAIR & \ablSame{Sonata} &
    & \ablNA & \ablNA & \ablNeg{9.5} & \ablNeg{6.6} & \ablNA & \ablPos{0.1} & \ablNeg{9.0} & \ablNeg{6.3} \\
};

\coordinate (L) at ($(M-3-1.west)+(-1pt,0)$);
\coordinate (L2) at ($(M-3-2.west)+(-1.5pt,0)$);
\coordinate (R) at ($(M-3-12.east)+(1.5pt,0)$);
\begin{scope}[on background layer]
  \foreach \r in {3,7,9} {
    \fill[gray!10]
      ($(L2 |- M-\r-5.north)+(0,0.6pt)$) rectangle ($(R |- M-\r-5.south)+(0,-0.6pt)$);
  }
\end{scope}

\coordinate (h1) at ($(M-1-5.north)+(0,2.5pt)$);
\coordinate (c1) at ($(M-1-2.west)!0.5!(M-1-4.east)$);
\coordinate (c2) at ($(M-1-5.west)!0.5!(M-1-6.east)$);
\coordinate (c3) at ($(M-1-7.west)!0.5!(M-1-11.east)$);
\node[font=\normalsize, anchor=south] (setup) at ($(c1 |- h1)+(0,3pt)$) {Pretraining setup};
\node[font=\normalsize, anchor=south] (pre) at ($(c2 |- h1)+(0,3pt)$) {Pretraining perf.$^\dagger$};
\node[font=\normalsize, anchor=south] (pro) at ($(c3 |- h1)+(0,3pt)$) {Probing perf.};
\ablCmid{2}{4}{h1}
\ablCmid{5}{6}{h1}
\ablCmid{7}{11}{h1}

\coordinate (top) at ($(pro.north)+(0,3pt)$);
\draw[TInk, line width=\heavyrulewidth] (L |- top) -- (R |- top);
\coordinate (hb) at ($(M-2-5.south)+(0,0pt)$);
\ablCmid{2}{2}{hb}
\ablCmid{3}{3}{hb}
\ablCmid{4}{4}{hb}
\ablCmid{5}{6}{hb}
\ablCmid{7}{11}{hb}
\ablCmid{12}{12}{hb}
\foreach \a/\b in {6/7,8/9} {
  \coordinate (s) at ($(M-\a-5.south)!0.5!(M-\b-5.north)$);
  \draw[THair, line width=0.45pt] (L |- s) -- (R |- s);
}
\coordinate (xl) at (M-3-1.center);
\foreach \a/\b/\t in {3/6/{Training recipe}, 7/8/{Data\\(sup.)}, 9/10/{Data\\(SSL)}} {
  \coordinate (bt) at ($(M-\a-5.north)+(0,-0.5pt)$);
  \coordinate (bb) at ($(M-\b-5.south)+(0,0.5pt)$);
  \node[rotate=90, font=\footnotesize\itshape, text=TInkTwo, align=center, inner sep=0pt]
    at ($(xl |- bt)!0.5!(xl |- bb)$) {\t};
}
\coordinate (vm) at ($(M-8-11.east)!0.5!(M-8-12.west)$);
\coordinate (bot) at ($(M-10-5.south)+(0,-1.5pt)$);
\draw[THair, line width=0.4pt] (vm |- hb) -- (vm |- bot);
\draw[TInk, line width=\heavyrulewidth] (L |- bot) -- (R |- bot);

\end{tikzpicture}%
\\
    \noGradNormLite{}: pretrained without GradNormLite;\quad
    \noRGB{}:~probe trained and evaluated without RGB.\quad
    $^\dagger$Single run.
\\
    {\setlength{\fboxsep}{1pt}\protect\colorbox{TGapUp!55!white}{Blue}} above and {\setlength{\fboxsep}{1pt}\protect\colorbox{TGapDown!55!white}{orange}} below the reference: \textcolor{TMuted}{gray} below $0.5$ points, {\setlength{\fboxsep}{1pt}\protect\colorbox{TGapUp!20!white}{light}} from $0.5$ to $2$, {\setlength{\fboxsep}{1pt}\protect\colorbox{TGapUp!55!white}{dark}} beyond.
    
\end{tabular}
    }
\end{minipage}
\end{table*}

\paragraph{Probing protocol.}
How best to probe representations from computer vision backbones is an open research question~\cite{gwilliam2022beyond,marks2025closer,psomas2026attention,mordacq2026idest} that we do not claim to address in this work. 
To ensure a consistent comparison across backbones, we follow Sonata~\cite{wu2025sonata} and use an encoder-only, multi-scale probing protocol. 
For each downstream dataset, we freeze the pretrained backbone and apply a point-wise linear head to the concatenation of features from all encoder stages, without using decoder features.
For further discussion on representation probing, see \cref{sec:supp:probing}.

The probes are trained with AdamW~\cite{loshchilov2017decoupled} and a OneCycleLR schedule~\cite{smith2018superconvergence_onecyclelr} with a $5\%$ warmup and no weight decay.
For each model--dataset pair, we sweep $12$ learning rates from $10^{-4}$ to $0.5$ and select  on the validation split.
This restricted adaptation ensures that downstream performance primarily reflects the quality and transferability of the pretrained representations.
{For PureForest, the smaller number of training samples allows us to use full-batch L-BFGS \cite{liu1989limited} instead of stochastic AdamW to optimize the linear probe.}

\paragraph{Analysis.}
The external evaluation in \cref{tab:perf_ext_data} reveals a different ranking from the internal benchmark, showing that strong performance on \DATASETNAME{} is not fully predictive of generalization under our probing protocol.
{Interestingly, Sonata's self-supervised pretraining is remarkably competitive and attains the best average rank ($2.0$).
LitePT and KPConvX, pretrained with multitask supervision, reach $2.2$, while every other methods rank worse ($\geq5$).}
Although all resulting probes remain below fully-supervised learning, the gap is small considering that the backbones are entirely frozen and only a lightweight linear head is trained.
These results demonstrate transfer from \DATASETNAME{} representations to unseen semantic concepts (car, truck, pole, roof, facade), geographies (Finland, Germany, Canada), and resolutions. 
In the supplementary material (\cref{sec:supp:umap}), we further investigate the feature spaces learned by the two pretraining strategies through UMAP projections.
Our analysis suggests that they encode complementary information: multitask supervision structures representations around the \DATASETNAME{} taxonomy, whereas self-supervised learning yields more generic and robust features.
Overall, both approaches yield strong and transferable representations.

\subsection{Ablation Study}
\label{sec:ablation}

We ablate our main design choices in \cref{tab:ablation} using LitePT as backbone on \DATASETNAME{} (\cf \cref{tab:flair3d}).

\paragraph{Impact of GradNormLite.}
We first remove our EMA-based loss balancing strategy and optimize the unweighted sum of the five task losses.
GradNormLite improves both reported \DATASETNAME{} tasks (remaining tasks in \cref{tab:ablation_intern_supp}), with a particularly large gain on road-network prediction, from $30.5$ to $41.6$ APLS.
Its effect on transfer is comparatively modest and mixed across other downstream tasks and datasets.
Overall, despite marginal effects on transferability, GradNormLite improves joint optimization of the heterogeneous source tasks at a cost of only approximately $1\%$ additional training time and no inference overhead.

\paragraph{Impact of multitask training.}
We next train LitePT using land-cover supervision alone.
{Despite the diversity of the joint objectives, negative task interference is negligible on land-cover segmentation: the single-task model outperforms its multitask counterpart by only $0.1$ mIoU points.}

\paragraph{Contribution of RGB features.}
Removing RGB features at inference time causes a substantial drop in performance  particularly for classes whose geometry alone is ambiguous: impervious surfaces decrease by $7$ IoU points, herbaceous vegetation by $8$, water by $13$, other soil by $15$, and swimming pools by $29$.
Despite the temporal mismatch between the orthophotography and LiDAR acquisitions, RGB therefore provides a strong complementary signal that is actively exploited by the model. 
Road-network prediction is only weakly affected, suggesting that roads can largely be identified from geometric structure and spatial context alone.

\paragraph{Impact of pretraining data.}
Finally, we compare pretraining on \DATASETNAME{} with supervised training on ECLAIR.
On DALES and H3D, whose urban land-cover focus is close to that of ECLAIR, the two pretraining sources transfer similarly.
On PureForest and OpenGF, however, ECLAIR-pretrained features lag by several IoU points.
We attribute this gap to PureForest's fine-grained ecological labels and OpenGF's high-relief terrain, which are largely absent from ECLAIR's urban setting but well represented in \DATASETNAME{}.
{The choice of pretraining dataset has an even greater impact on self-supervised learning with Sonata: pretraining on ECLAIR rather than \DATASETNAME{} substantially degrades performance on DALES, H3D, and OpenGF.
These results highlight the importance of dataset scale and diversity for self-supervised ALS representation learning.}
\section{Conclusion}
We introduced \DATASETNAME, by far the largest aerial 3D benchmark, with dense multitask supervision spanning land cover, geometry, ecological characterization, forest extent, and road-network prediction.
We benchmarked a broad range of state-of-the-art 3D architectures across these heterogeneous tasks.
We showed that both large-scale supervised multitask and self-supervised training learns rich and transferable representations.
With frozen backbones and lightweight $\sim$10k-parameter linear probes, these representations came within a few points of fully-supervised state-of-the-art on \NEXTERNAL{} external datasets.
These results position \DATASETNAME{} as both a comprehensive ALS benchmark and a scalable training ground for foundation models of airborne 3D data.

\section*{Acknowledgements}
This work was supported by Hi! PARIS (ANR-23-IACL-0005) and ANR project SHARP (ANR-23-PEIA-0008) in the context of the PEPR IA.
This project is also funded by the EU Horizon Europe program under Grant Agreement No 101213369 (DVPS) and Grant Agreement No 101131841 (Embed2Scale). Additional funding for Embed2Scale has been provided by the Swiss State Secretariat for Education, Research and Innovation (SERI) and UK Research and Innovation (UKRI).
This work was granted access to the HPC resources of IDRIS under the allocations AD011015519R2 and A0200116178 made by GENCI.
We thank Tom Ravaud, Victor Hoffmann, and Nicolas Sereyjol-Garros for useful discussions.
{
    \small
    \bibliographystyle{author-kit-3DV2027/ieeenat_fullname}
    \bibliography{main}
}

\setcounter{section}{0}
\renewcommand*{\theHsection}{App.\the\value{section}}
\renewcommand*{\thesection}{A.\arabic{section}}
\setcounter{figure}{0}
\renewcommand*{\theHfigure}{App.\thefigure}
\renewcommand\thefigure{A.\arabic{figure}}
\setcounter{table}{0}
\renewcommand*{\theHtable}{App.\thetable}
\renewcommand\thetable{A.\arabic{table}}
\clearpage

\maketitlesupplementary

In this supplementary material, 
we provide additional experiments on our dataset (\cref{sec:supp:additional_experiments}),  %
we extend the list of related Aerial 3D datasets (\cref{sec:supp:list}),  %
we further describe the dataset and its construction (\cref{sec:supp:dataset_details}),  %
we detail the implementation of our metrics (\cref{sec:supp:metrics})  %
and models (\cref{sec:supp:implementation}),  %
we document the downstream datasets (\cref{sec:supp:external_datasets}),  %
visualize the learned representations (\cref{sec:supp:umap}),  %
expand the discussion on representation learning and probing (\cref{sec:supp:probing}),  %
and report exhaustive results for our main experiments (\cref{sec:supp:detailed_results}).  %

\begingroup
\makeatletter
\def\tocclean#1{\tocclean@i#1\hskip -1em.~\@nil}
\def\tocclean@i#1\hskip -1em.~#2\@nil{%
  #1%
  \ifx\relax#2\relax\else\tocclean@ii#2\@nil\fi
}
\def\tocclean@ii#1\hskip -1em.~#2\@nil{#1}
\newif\ifsupptoc
\NewCommandCopy{\contentsline@orig}{\contentsline}
\renewcommand{\contentsline}[4]{%
  \in@{.App.}{#4}%
  \ifin@\supptoctrue\fi
  \ifsupptoc
    \contentsline@orig{#1}{\tocclean{#2}}{#3}{#4}%
  \fi
}
\renewcommand*\l@section[2]{%
  \ifnum \c@tocdepth >\z@
    \addpenalty\@secpenalty
    \addvspace{1.0em \@plus\p@}%
    \setlength\@tempdima{2.4em}%
    \begingroup
      \parindent \z@ \rightskip \@pnumwidth
      \parfillskip -\@pnumwidth
      \leavevmode \bfseries
      \advance\leftskip\@tempdima
      \hskip -\leftskip
      #1\nobreak\hfil \nobreak\hb@xt@\@pnumwidth{\hss #2}\par
    \endgroup
  \fi}
\renewcommand*\l@subsection{\@dottedtocline{2}{1.5em}{3.2em}}
\renewcommand*\l@subsubsection{\@dottedtocline{3}{4.7em}{4.2em}}
\makeatother
\setcounter{tocdepth}{2}
\tableofcontents
\endgroup

\section{Additional Experiments}
\label{sec:supp:additional_experiments}

We present three additional experiments investigating the effect of the pretraining domain, the multitask loss-balancing strategy, and the choice of natural-habitat supervision.

\subsection{Impact of the Pretraining Domain}
\label{sec:suppmat_downstream}

We compare two PTv3 models pretrained with the Sonata recipe~\cite{wu2025sonata}: one pretrained on \DATASETNAME{} and one pretrained on 7 mixed indoor 3D dataset using the publicly released Sonata checkpoint.\footnote{\url{https://huggingface.co/facebook/sonata/blob/main/pretrain-sonata-v1m1-0-base.pth}}
Although these two pretraining domains certainly vary, one may wonder whether indoor pretraining still yields 3D representations sufficiently expressive for aerial scene understanding.
Since indoor and aerial scenes widely differ in absolute metric scale, we downscale input coordinates by a factor of $10$ when probing the indoor checkpoint. This factor was selected by grid search over $\{5, 10, 25, 50\}$.
Results are reported in \cref{tab:downstream_sonata}. 
Despite sharing the same architecture and probing protocol, the indoor-pretrained model transfers significantly worse to aerial downstream datasets, highlighting the domain gap between indoor and aerial point clouds, and the value of \DATASETNAME{} as a large-scale pretraining dataset for aerial representation learning.

\begin{table*}[t]
\centering
\caption{\textbf{Impact of the pretraining domain.}
We compare Sonata PTv3 checkpoints pretrained on \DATASETNAME{} and on indoor 3D data.
Both backbones are frozen and evaluated on external datasets using the same encoder-only, multi-scale linear-probing protocol.
Probe hyperparameters are grid-searched independently for each checkpoint--dataset pair.
We report mean~$\pm$~standard deviation over $10$ random initializations.
A reported standard deviation of $0.0$ indicates a value below $0.05$.
Probe sizes are reported for DALES.}
\label{tab:downstream_sonata}
\begin{tabular}{lcccccc}
    \toprule

    \multirow{2}{*}{Pretraining}
        & \multicolumn{1}{c}{\# param.}
        & \multicolumn{1}{c}{DALES}
        & \multicolumn{1}{c}{H3D}
        & \multicolumn{1}{c}{ECLAIR}
        & \multicolumn{1}{c}{PureForest}
        & \multicolumn{1}{c}{OpenGF} \\

         & Probe \fire &
          mIoU $\uparrow$ &
          mF1 $\uparrow$ &
          mIoU  $\uparrow$ &
          mIoU  $\uparrow$ &
          IoU  $\uparrow$ \\

    \cmidrule(r){1-1}
    \cmidrule(lr){2-2}
    \cmidrule(lr){3-3}
    \cmidrule(lr){4-4}
    \cmidrule(lr){5-5}
    \cmidrule(lr){6-6}
    \cmidrule(lr){7-7}

    Sonata on \DATASETNAME{}  &
    \hphantom{1}9.9 k &
    77.0$\pm$\footnotesize{0.0} &
    72.2$\pm$\footnotesize{0.0} &
    77.4$\pm$\footnotesize{0.2} &
    67.4$\pm$\footnotesize{0.0} &
    90.2$\pm$\footnotesize{0.0} \\  %
    \ZEBRAROW
    Sonata indoor \cite{wu2025sonata} &
    \hphantom{1}9.9 k &
    65.6$\pm$\footnotesize{0.0} &  %
    65.3$\pm$\footnotesize{0.3} &  %
    66.3$\pm$\footnotesize{0.2} &  %
    58.9$\pm$\footnotesize{0.0} &  %
    83.9\hphantom{$\pm$\footnotesize{0.0}} \\  %

    \bottomrule
\end{tabular}

\end{table*}

\subsection{Task-Aware Loss Balancing}

We compare different strategies for balancing the five task losses in \cref{tab:ablation_intern_supp}.
GradNormLite significantly improves road-network prediction and slightly improves land-cover segmentation, while forest-cover and natural-habitat performance remain essentially unchanged and height regression deteriorates slightly.
GradNorm~\cite{chen2017gradnorm} performs similarly on most tasks but does not recover the same gain on road-network prediction.
Overall, neither strategy improves every task, illustrating the difficulty of jointly optimizing such heterogeneous objectives and leaving room for more advanced multitask optimization strategies.

GradNormLite introduces less than $1\%$ training overhead, whereas standard GradNorm can increase training time by up to $25\%$, depending on the configuration.

\begin{table*}[t]
\centering
\caption{\textbf{Task-aware loss balancing.}
We compare LitePT trained jointly on all five \DATASETNAME{} tasks using different loss-balancing strategies.
Metrics follow
Table 2:
mIoU, APLS, TV, and IoU are reported in percent and MAE in meters.}
\label{tab:ablation_intern_supp}
\begin{tabular}{lcccccc}
    \toprule
    & Land cover & Road Graph & Nat. hab. & Forest & Elevation\\
    Specificity
    & mIoU $\uparrow$ & APLS $\uparrow$ & TV $\downarrow$ & IoU $\uparrow$ & MAE $\downarrow$\\
    \midrule
    \ZEBRAROW GradNormLite & \textbf{71.5} & \textbf{41.6} & \textbf{25.5} & \textbf{86.8} & 1.07\\
    no GradNormLite & 70.3 & 30.5 & 25.9 & 86.6 & \textbf{1.02}\\  %
    \ZEBRAROW GradNorm \cite{chen2017gradnorm} & 69.7 & 28.2 & 25.8 & 86.1 & 1.08 \\
    \bottomrule
\end{tabular}

\end{table*}

\subsection{Impact of Point-wise Supervision for Natural Habitat}

Since point-wise natural-habitat labels are available, it is natural to try supervising the task with them directly.
We compare our default tile-wise distribution supervision with KL divergence to point-wise supervision on the same LitePT GradNormLite setup. For point-wise supervision, we reuse the same objective as land-cover segmentation, namely the sum of cross-entropy and Lov\'asz losses.
\cref{tab:ablation_nathab_pointwise} shows that point-wise supervision slightly improves the natural-habitat metric and road-network APLS, leaves forest-cover segmentation essentially unchanged, but degrades land-cover segmentation.
We keep tile-wise KL supervision for simplicity and consistency with the intended distributional formulation of the task.

\begin{table*}[t]
\centering
\caption{\textbf{Impact of point-wise natural-habitat supervision.}
We compare LitePT with GradNormLite under tile-wise KL versus point-wise cross-entropy~+~Lov\'asz on the natural-habitat task.
Metrics follow Table~2:
mIoU, APLS, TV, and IoU are reported in percent and MAE in meters.}
\label{tab:ablation_nathab_pointwise}
\begin{tabular}{lcccccc}
    \toprule
    & Land cover & Road Graph & Nat. hab. & Forest & Elevation\\
    Nat. hab. supervision
    & mIoU $\uparrow$ & APLS $\uparrow$ & TV $\downarrow$ & IoU $\uparrow$ & MAE $\downarrow$\\
    \midrule
    \ZEBRAROW \textbf{Tile-wise (default)} & \textbf{71.5} & 41.6 & 25.5 & \textbf{86.8} & \textbf{1.07}\\
    Point-wise & 71.0 & \textbf{43.5} & \textbf{24.9} & 86.7 & \textbf{1.07}\\
    \bottomrule
\end{tabular}

\end{table*}

\section{Complete List of Aerial 3D Datasets}
\label{sec:supp:list}

We extend Tab.~1 of the main paper with 14 additional aerial 3D datasets, ranked by number of points, in Tab.~\ref{tab:downstream_datasets}.
We restrict our comparison to aerial, densely annotated 3D datasets, excluding indoor and vehicle-mounted scans as well as datasets with only coarse or 2D supervision, such as PureForest~\cite{gaydon2024pureforest}, which provides tile-level labels, and $P^3$~\cite{sulzer2025p3datasetpixelspoints}, which provides only 2D annotations.
\DATASETNAME{} is by far the largest dataset in both number of points and covered area, while providing the broadest annotation scope.
Its supervision spans environmental and urban semantics, electrical infrastructure, road networks, and geometry, covering four task families: classification, segmentation, network mapping, and regression.

\begin{table*}[t]
\centering

\caption{
\textbf{Aerial 3D datasets with dense annotations.}
We compare acquisition modality, number of \emph{annotated} points, point density, covered area, per-point \emph{attributes}, supported \emph{tasks}, and dataset \emph{focus}.
Numbers next to task icons indicate the number of classes; $15{+}2$ denotes two distinct tasks of the same family.
$\dagger$ marks values we had to infer from the source publication.
With $\NPOINTSB$B annotated points, \protect\DATASETNAME{} is more than \POINTRATIO{} times larger than all \NPRIORDATASETS{} other \PRIORSCOPE{} combined.
}
\label{tab:downstream_datasets}

\small
\setlength{\tabcolsep}{3.4pt}
\renewcommand{\arraystretch}{1.15}
\newcommand{\sectionrow}[2]{%
  \noalign{\vskip 2pt}%
  \multicolumn{9}{@{}l}{\footnotesize\textbf{#1}\ \textcolor{TMuted}{#2}} \\
  \noalign{\vskip 1pt}}
\begin{tabular}{@{} l c c r r r c c c @{}}
\toprule
\hdr{Dataset} & \hdr{Year} & \hdr{Sensor} & \chdr{Points} & \chdr{Density} & \chdr{Surface} & \hdr{Attributes} & \hdr{Tasks} & \hdr{Focus} \\
[-1.1mm]\cmidrule(lr){2-2}\cmidrule(lr){3-3}\cmidrule(lr){4-4}\cmidrule(lr){5-5}\cmidrule(lr){6-6}\cmidrule(lr){7-7}\cmidrule(lr){8-8} \cmidrule(lr){9-9} \noalign{\vskip-1.3mm} & & & \cuhdr{$\times 10^6$} & \cuhdr{pts/m$^2$} & \cuhdr{km$^2$} & \attrHdr & \tasksHdr & \focusHdr \\
\midrule
\rowcolor{\OURSBG} \textbf{\DATASETNAME \!\malibu{3.5}} & 2026 & \sensLi & \bfseries 59\,500\hphantom{\cmp}\hphantom{.0} & \bfseries \DENSITY\hphantom{\cmp}\hphantom{.0} & \bfseries \AREARAW\hphantom{\cmp}\hphantom{.0} & \attr{1}{1} & \tasks{12}{15+2}{}{v}{r} & \focus{1}{1}{1}{1} \\
\ZEBRAROW Fractal \cite{gaydon2024fractalultralargescaleaeriallidar} & 2024 & \sensLi & 9\,261\hphantom{\cmp}\hphantom{.0} & 37\hphantom{\cmp}\hphantom{.0} & 250\hphantom{\cmp}\hphantom{.0} & \attr{1}{1} & \tasks{}{7}{}{}{} & \focus{1}{1}{0}{0} \\
SensatUrban \cite{hu2020towards} & 2021 & \sensPh & 2\,847\hphantom{\cmp}\hphantom{.0} & 647\cmp\hphantom{.0} & 4.4\hphantom{\cmp} & \attr{1}{0} & \tasks{}{13}{}{}{} & \focus{0}{1}{0}{0} \\
\ZEBRAROW UrbanBis \cite{Yang_2023urbanbis} & 2023 & \sensPh & 2\,524\hphantom{\cmp}\hphantom{.0} & 234\cmp\hphantom{.0} & 10.8\hphantom{\cmp} & \attr{1}{0} & \tasks{}{7}{1}{}{} & \focus{0}{1}{0}{0} \\
Campus3D \cite{Li_2020campus3d} & 2020 & \sensPh & 937\hphantom{\cmp}\hphantom{.0} & 593\cmp\hphantom{.0} & 1.6\hphantom{\cmp} & \attr{1}{0} & \tasks{}{14}{4}{}{} & \focus{0}{1}{0}{0} \\
\ZEBRAROW ECLAIR \cite{eclair2024} & 2024 & \sensLi & 582\hphantom{\cmp}\hphantom{.0} & 57\cmp\hphantom{.0} & 10.3\hphantom{\cmp} & \attr{1}{1} & \tasks{}{11}{}{}{} & \focus{0}{1}{1}{0} \\
CENAGIS-ALS \cite{Zachar2023CENAGIS} & 2023 & \sensLi & 550\cmp\hphantom{.0} & 275\hphantom{\cmp}\hphantom{.0} & 2\hphantom{\cmp}\hphantom{.0} & \attr{0}{1} & \tasks{}{48}{}{}{} & \focus{0}{1}{0}{0} \\
\ZEBRAROW OpenGF \cite{qin2021opengf} & 2021 & \sensLi & 542\hphantom{\cmp}\hphantom{.0} & 11\cmp\hphantom{.0} & 47.7\hphantom{\cmp} & \attr{0}{0} & \tasks{}{2}{}{}{} & \focus{1}{1}{0}{0} \\
DALES \cite{varney2020dales,varney2021dalesobjects} & 2020 & \sensLi & 492\hphantom{\cmp}\hphantom{.0} & 49\cmp\hphantom{.0} & 10\hphantom{\cmp}\hphantom{.0} & \attr{0}{1} & \tasks{}{8}{6}{}{} & \focus{0}{1}{1}{0} \\
\ZEBRAROW HRHD-HK \cite{Li2023hrhdhk} & 2023 & \sensPh & 273\hphantom{\cmp}\hphantom{.0} & 29\cmp\hphantom{.0} & 9.8\hphantom{\cmp} & \attr{1}{0} & \tasks{}{7}{}{}{} & \focus{0}{1}{0}{0} \\
DublinCity \cite{zolanvari2019dublincity} & 2019 & \sensLi & 260\hphantom{\cmp}\hphantom{.0} & 348\hphantom{\cmp}\hphantom{.0} & 0.8\cmp & \attr{0}{0} & \tasks{}{12}{}{}{} & \focus{0}{1}{0}{0} \\
\ZEBRAROW Swiss3DCities \cite{can2020swiss3dcities} & 2021 & \sensPh & 226\cmp\hphantom{.0} & 84\cmp\hphantom{.0} & 2.6\hphantom{\cmp} & \attr{1}{0} & \tasks{}{5}{}{}{} & \focus{0}{1}{0}{0} \\
WHU-Urban3D-ALS \cite{HAN2024whuurban3d} & 2024 & \sensLi & 213\hphantom{\cmp}\hphantom{.0} & 67\cmp\hphantom{.0} & 3.2\hphantom{\cmp} & \attr{0}{1} & \tasks{}{9}{3}{}{} & \focus{0}{1}{0}{0} \\
\ZEBRAROW FOR-instance \cite{puliti2023forinstance} & 2023 & \sensLi & 150\cmp\hphantom{.0} & $>$500\hphantom{\cmp}\hphantom{.0} & $<$0.1\hphantom{\cmp} & \attr{0}{1} & \tasks{}{5}{1}{}{r} & \focus{1}{0}{0}{0} \\
Earth Parser \cite{loiseau2024learnable} & 2024 & \sensLi & 90\cmp\hphantom{.0} & 12\cmp\hphantom{.0} & 7.7\hphantom{\cmp} & \attr{1}{1} & \tasks{}{7}{}{}{} & \focus{1}{1}{1}{0} \\
\ZEBRAROW H3D \cite{kolle2021hessigheim} & 2021 & \sensLi & 74\hphantom{\cmp}\hphantom{.0} & 800\hphantom{\cmp}\hphantom{.0} & 0.1\cmp & \attr{1}{1} & \tasks{}{11}{}{}{} & \focus{0}{1}{0}{0} \\
STPLS3D-Real \cite{chen2022stpls3d} & 2022 & \sensPh & 15\cmp\hphantom{.0} & 11\cmp\hphantom{.0} & 1.3\hphantom{\cmp} & \attr{1}{0} & \tasks{}{6}{}{}{} & \focus{0}{1}{0}{0} \\
\ZEBRAROW LASDU \cite{xu2020lasdu} & 2020 & \sensLi & 3\hphantom{\cmp}\hphantom{.0} & 3\cmp\hphantom{.0} & 1\hphantom{\cmp}\hphantom{.0} & \attr{0}{1} & \tasks{}{5}{}{}{} & \focus{0}{1}{0}{0} \\
WildForest3D \cite{kalinicheva2022wildforest} & 2022 & \sensLi & 2\hphantom{\cmp}\hphantom{.0} & 45\cmp\hphantom{.0} & 0.1\hphantom{\cmp} & \attr{0}{1} & \tasks{}{6}{}{}{r} & \focus{1}{0}{0}{0} \\
\ZEBRAROW Vaihingen \cite{rottensteiner2012isprsbenchmark} & 2012 & \sensLi & 1\cmp\hphantom{.0} & 4\cmp\hphantom{.0} & 0.3\cmp & \attr{0}{1} & \tasks{}{9}{}{}{} & \focus{0}{1}{0}{0} \\
\bottomrule
\end{tabular}

\footnotesize
\begin{tabular}{
l@{\;:\;} r@{\;}l r@{\;}l 
l@{\;:\;} r@{\;}l r@{\;}l r@{\;}l r@{\;}l r@{\;}l}
\bf Sensor & \icLidarSens & LiDAR &
\icPhoto & photogrammetry &
\bf Tasks & \icCls & classification &
\icSs & segmentation &
\icIs & instance &
\icVec & network &
\icReg & regression 
\\
\multicolumn{16}{c}{
\begin{tabular}{
l@{\;:\;} 
r@{\;}l r@{\;}l
l@{\;:\;} 
r@{\;}l r@{\;}l r@{\;}l r@{\;}l}
\bf Attributes & \icRGB & RGB & 
\icLid & LiDAR intensity &
\bf Focus &
\icEnv & environment &
\icUrb & urban &
\icElec & electrical infrastructure &
\icRoad & roads
\end{tabular}
}
\end{tabular}

\end{table*}

\section{Dataset Details}
\label{sec:supp:dataset_details}

\newcommand{\cosia}{\textcolor{blue}{\text{cosia}}}
\newcommand{\lidarhd}{\textcolor{red}{\text{lidarhd}}}
\newcommand{\ycosia}{y_{\cosia}}
\newcommand{\ylidarhd}{y_{\lidarhd}}
\newcommand{\lidarhdoverride}{Y_{\lidarhd}^{\text{trust}}}
\newcommand{\cosiaoverride}{Y_{\cosia}^{\text{trust}}}
\newcommand{\SOILUNDERVEGETATION}{\textit{Soil under vegetation}}

We complement the dataset description provided in the main paper with additional details on point attributes (\cref{sec:point_attributes}), point density (\cref{sec:point_density}), label definition (\cref{sec:label_definition}), and dataset splits (\cref{sec:data_splits}).

\subsection{Point Attributes}
\label{sec:point_attributes}

Each point in \DATASETNAME{} is associated with its 3D coordinates, LiDAR intensity, and RGB values. LiDAR intensity measures the strength of the returned laser signal; it is relative rather than radiometrically calibrated and may therefore vary across flights and sensors.

\begin{figure}[t]
    \centering
    \includegraphics[width=\columnwidth]{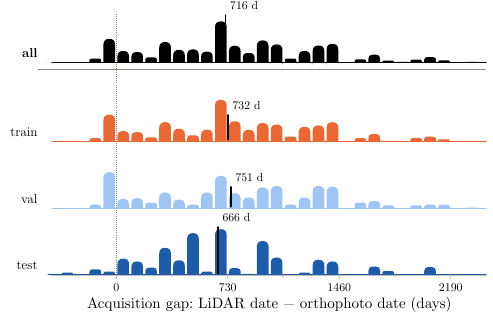}
    \caption{\textbf{Acquisition gap}.   Distribution of delays between orthophoto and LiDAR acquisition flights across dataset zones and splits.
    Histograms use a \GAPBINMONTHS{}-month bin size, and the median delay is reported for each split.
    Negative values indicate that the LiDAR acquisition preceded the orthophoto.}
    \label{fig:acquisition_gap_hist}
\end{figure}

RGB values are sampled from the corresponding FLAIR-Hub aerial imagery. The LiDAR and orthophoto acquisitions are not necessarily contemporaneous. The median acquisition gap is \MEDIANGAP{} days, approximately two years.
\Cref{fig:acquisition_gap_hist} shows the distribution of acquisition delays across dataset zones and splits. 
Precise acquisition date for all point clouds will be shared as metadata in the dataset release.

\begin{figure}[t]
    \centering
    \includegraphics[width=\columnwidth]{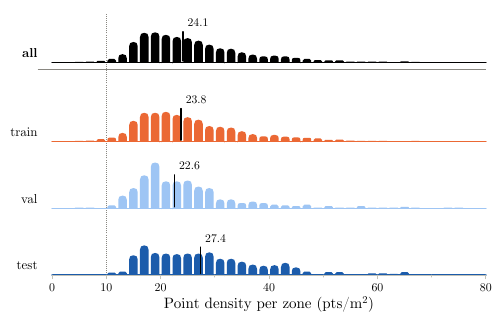}
    \caption{
    \textbf{Point density}. 
    Distribution of LiDAR point density across dataset zones and splits.
    Histograms use a \DENSITYBIN{}~pts/m$^2$ bin size, and the median density is reported for each split.
    The dotted line marks the \DENSITYFLOOR{}~pts/m$^2$ density guaranteed by the LiDAR HD program; the few zones falling below this threshold belong to the training and validation splits.
    }
    \label{fig:zone_density}
\end{figure}

\subsection{Point Density}
\label{sec:point_density}

LiDAR HD guarantees a minimum acquisition density of \DENSITYFLOOR{}~pulses/m$^2$, reduced to $5$~pulses/m$^2$ above $3{,}200$\,m elevation.
In practice, \DATASETNAME{} is significantly denser, with a pooled average of \DENSITY{}~pts/m$^2$.
As shown in \cref{fig:zone_density}, however, point density varies considerably across zones, spanning roughly two orders of magnitude, with a small number of zones even falling below the nominal program threshold. 
The latter likely reflects the presence of coastal zones in the dataset, which tend to contain large water surfaces, a land cover that typically yields very few points in ALS.
While \cref{tab:downstream_datasets} highlights density variation \emph{across} existing aerial 3D datasets, \cref{fig:zone_density} shows that considerable variability also occurs \emph{within} a single national-scale acquisition program.

\subsection{Label Definition}
\label{sec:label_definition}

We detail how the annotations for each task are derived from authoritative geospatial products and, when necessary, combined or post-processed to obtain reliable targets.

\subsubsection{Land-Cover Segmentation}
\label{sec:supp:landcover}

\paragraph{Label sources.}
Land-cover annotations combine two complementary sources:
\begin{itemize}
    \item \textbf{COSIA} labels $\ycosia$, corresponding to the $20$\,cm land-cover raster annotations distributed with FLAIR-HUB~\cite{ign2025flairhub} and projected onto the LiDAR points.
    These labels provide a fine semantic taxonomy and have undergone extensive manual production and quality control, but describe only the top surface visible in the aerial imagery.

    \item \textbf{LiDAR HD} labels $\ylidarhd$, corresponding to the native 3D annotations provided with LiDAR HD~\cite{lidarhd}.
    These labels are produced semi-automatically and follow a coarser taxonomy, but directly account for the vertical structure of the point cloud.
\end{itemize}

The two sources are therefore complementary: COSIA provides finer and generally more reliable semantics, while LiDAR HD resolves ambiguities introduced by projecting 2D land-cover annotations onto a 3D scene.
Their combination yields more reliable point-level labels than either source alone.

\paragraph{Coarse agreement.}
We first use the LiDAR HD labels to validate the geometric consistency of the COSIA annotations.
Both taxonomies are mapped to a common coarse set of four classes,
\emph{Building}, \emph{Soil}, \emph{Vegetation}, and \emph{Water} yielding
$\ylidarhd^{\text{coarse}}$ and $\ycosia^{\text{coarse}}$.
The corresponding mappings are given in \cref{tab:coarse_lidarhd,tab:coarse_cosia}.
Points for which the two coarse labels disagree are considered ambiguous and initially mapped to void.

\begin{table}[t]
\centering
\caption{\textbf{COSIA mapping to coarse and fine labels.}
Mappings $\ycosia \mapsto \ycosia^{\text{coarse}}$ and
$\ycosia \mapsto \ycosia^{\text{fine}}$.}
\label{tab:coarse_cosia}
\newcommand{\cosiacc}[1]{\cellcolor{#1}}
\small
\setlength{\tabcolsep}{4pt}
\renewcommand{\arraystretch}{0.85}
\srcgroupreset
\begin{tabular}{lcc}
    \toprule
     $\ycosia$  & $\ycosia^{\text{coarse}}$ & $\ycosia^{\text{fine}}$\\
     \midrule
     \srcgc Building & \srcgc & \cosiacc{BuildingFineColor!\oppacity} Building\\
     \srcjoin
     \srcgc Greenhouse & \srcgc\multirow{-2}{*}{Building} & \cosiacc{GreenhouseFineColor!\oppacity} Greenhouse\\
     \srcgroupsep
     \srcgc Impervious surface & \srcgc & \cosiacc{ImperviousFineColor!\oppacity} Impervious surface\\
     \srcjoin
     \srcgc Pervious surface & \srcgc & \cosiacc{OtherSoilFineColor!\oppacity}\\
     \srcjoin
     \srcgc Bare soil & \srcgc & \cosiacc{OtherSoilFineColor!\oppacity}\multirow{-2}{*}{\cosiacc{OtherSoilFineColor!\oppacity} Other soil}\\
     \srcjoin
     \srcgc Herbaceous vegetation & \srcgc & \cosiacc{HerbaceousFineColor!\oppacity} Herbaceous\\
     \srcjoin
     \srcgc Agricultural land & \srcgc & \cosiacc{AgriSoilFineColor!\oppacity}\\
     \srcjoin
     \srcgc Plowed land & \srcgc\multirow{-6}{*}{Soil} & \cosiacc{AgriSoilFineColor!\oppacity}\multirow{-2}{*}{\cosiacc{AgriSoilFineColor!\oppacity} Agricultural soil}\\
     \srcgroupsep
     \srcgc Vineyard & \srcgc & \cosiacc{VineyardFineColor!\oppacity} Vineyard\\
     \srcjoin
     \srcgc Deciduous & \srcgc & \cosiacc{DeciduousFineColor!\oppacity} Deciduous\\
     \srcjoin
     \srcgc Coniferous & \srcgc & \cosiacc{ConiferousFineColor!\oppacity} Coniferous\\
     \srcjoin
     \srcgc Brushwood & \srcgc\multirow{-4}{*}{Vegetation} & \cosiacc{OtherVegetationFineColor!\oppacity} Brushwood\\
     \srcgroupsep
     \srcgc Swimming pool & \srcgc N/A (as in $\cosiaoverride$) & \cosiacc{SwimmingPoolFineColor!\oppacity} Swimming pool\\
     \srcgroupsep
     \srcgc Water & \srcgc Water & \cosiacc{WaterFineColor!\oppacity} Water\\
     \srcgroupsep
     \srcgc Snow & \srcgc & \cosiacc{VoidFineColor!\oppacity}\\
     \srcjoin
     \srcgc Clear cut & \srcgc & \cosiacc{VoidFineColor!\oppacity}\\
     \srcjoin
     \srcgc Ligneous & \srcgc & \cosiacc{VoidFineColor!\oppacity}\\
     \srcjoin
     \srcgc Mixed & \srcgc & \cosiacc{VoidFineColor!\oppacity}\\
     \srcjoin
     \srcgc Undefined & \srcgc\multirow{-5}{*}{Void} & \cosiacc{VoidFineColor!\oppacity}\multirow{-5}{*}{\cosiacc{VoidFineColor!\oppacity} Void}\\
     \midrule
     \srcgroupstep
     \srcgc Soil under veg. & \srcgc Post-processing & \cosiacc{SoilUnderVeg!\oppacity}Soil under veg\\
     \midrule
     \srcgroupstep
     \srcgc Infrastructure & \srcgc & \cosiacc{OtherInfraFineColor!\oppacity} Infrastructure\\
     \srcjoin
     \srcgc Bridge & \srcgc\multirow{-2}{*}{N/A (as in $\lidarhdoverride$)} & \cosiacc{BridgeFineColor!\oppacity} Bridge\\
     \bottomrule
\end{tabular}

\end{table}

\begin{table}[t]
\centering
\caption{\textbf{LiDAR HD mapping to coarse labels.}
Mapping $\ylidarhd \mapsto \ylidarhd^{\text{coarse}}$.}
\label{tab:coarse_lidarhd}
\setlength{\tabcolsep}{4pt}
\renewcommand{\arraystretch}{0.85}
\srcgroupreset
\begin{tabular}{lc}
    \toprule
     $\ylidarhd$  & $\ylidarhd^{\text{coarse}}$ \\
     \midrule
     \srcgc Bâtiment & \srcgc Building \\
     \srcgroupsep
     \srcgc Pont & \srcgc \\
     \srcjoin
     \srcgc Sursol pérenne & \srcgc\multirow{-2}{*}{N/A (as in $\lidarhdoverride$)} \\
     \srcgroupsep
     \srcgc Sol & \srcgc \\
     \srcjoin
     \srcgc Végétation basse & \srcgc\multirow{-2}{*}{Soil} \\
     \srcgroupsep
     \srcgc Végétation moyenne & \srcgc \\
     \srcjoin
     \srcgc Végétation haute & \srcgc\multirow{-2}{*}{Vegetation} \\
     \srcgroupsep
     \srcgc Eau & \srcgc Water \\
     \srcgroupsep
     \srcgc Artefact & \srcgc \\
     \srcjoin
     \srcgc Points virtuels & \srcgc \\
     \srcjoin
     \srcgc (non défini) & \srcgc\multirow{-3}{*}{Void} \\
     \bottomrule
\end{tabular}

\end{table}

For points passing this consistency check, we retain the finer COSIA taxonomy after remapping it to the classes relevant for 3D semantic segmentation, denoted $\ycosia^{\text{fine}}$.
Some overly specific surface classes are merged when they cannot be reliably inferred from a static 3D acquisition.
For instance, seasonal agricultural classes such as plowed land are merged into the broader \emph{Agricultural soil} category.

Ignoring the exceptions introduced below, the resulting label is therefore
\begin{align}
y_p
=
\begin{cases}
\ycosia^{\text{fine}}(p),
& \text{if } \ylidarhd^{\text{coarse}}(p)
= \ycosia^{\text{coarse}}(p),\\
\text{void},
& \text{otherwise.}
\end{cases}
\end{align}

\paragraph{Trusted overrides.}
A small number of classes are better captured by only one of the two sources and therefore bypass the coarse-consistency check.

The LiDAR HD class \emph{Sursol pérenne}, which we denote \emph{infrastructure}, includes structures such as power-transmission towers, high-voltage lines, and aviation warning lights.
These annotations are reliable over most of the dataset, but occasionally include trees in urban areas.
We therefore retain \emph{infrastructure} as a trusted LiDAR HD label outside urban areas and map it to void within urban areas.
LiDAR HD \emph{Bridge} annotations are also retained directly, as bridges are intrinsically 3D structures that are not reliably inferred from surface land-cover maps.

Conversely, COSIA \emph{Swimming pool} annotations are retained directly because this class is primarily identified from its appearance in aerial imagery and is accurately represented by COSIA.
We denote these trusted sets by
$\lidarhdoverride$ and $\cosiaoverride$, respectively.

\paragraph{Soil under vegetation.}
A systematic disagreement occurs for LiDAR returns from the ground beneath vegetation.
LiDAR HD correctly labels such returns as soil, whereas COSIA assigns the land-cover class visible from above, typically vegetation.
These points would therefore be rejected by the coarse-consistency check.
We recover a subset of them as a dedicated \SOILUNDERVEGETATION{} class using the following spatial procedure:
\begin{enumerate}
    \item We partition each scene into vertical pillars of size $2 \times 2$\,m in the horizontal plane.
    \item We retain pillars containing at least one point more than $\tau=2$\,m above the DTM, providing evidence of overlying vegetation.
    \item We retain pillars in which points with $\ycosia^{\text{coarse}}=\text{Vegetation}$ form a strict majority over all points in the pillar.
    \item We construct the $4$-connected adjacency graph of the retained pillars and compute its connected components.
    \item We retain components whose area exceeds $\sigma=300\,\mathrm{m}^2$.
    \item Points satisfying $\ylidarhd^{\text{coarse}}=\text{Soil}$, $\ycosia^{\text{coarse}}=\text{Vegetation}$, and lying in a pillar from a retained component are assigned the \SOILUNDERVEGETATION{} label.
\end{enumerate}

The minimum-area criterion avoids interpreting isolated trees surrounded by herbaceous vegetation as evidence for a distinct ground-cover class, since the actual land cover beneath an individual canopy cannot be reliably inferred.

Let $\mathcal{S}_{\mathrm{uv}}$ denote the set of points recovered by this procedure.

\paragraph{Final label assignment.}
The complete land-cover labeling procedure can be summarized as
\begin{align}
y_p
=
\begin{cases}
\SOILUNDERVEGETATION,
& \text{if } p \in \mathcal{S}_{\mathrm{uv}},\\
\ylidarhd(p),
& \text{if } \ylidarhd(p) \in \lidarhdoverride,\\
\ycosia(p),
& \text{if } \ycosia(p) \in \cosiaoverride,\\
\ycosia^{\text{fine}}(p),
& \text{if } \ylidarhd^{\text{coarse}}(p)
= \ycosia^{\text{coarse}}(p),\\
\text{void},
& \text{otherwise,}
\end{cases}
\end{align}
where
$\lidarhdoverride
=
\{\textit{Infrastructure outside urban areas}, \textit{Bridge}\}$
and
$\cosiaoverride
=
\{\textit{Swimming pool}\}$.

Overall, this procedure assigns a valid land-cover label to approximately $50$ billion of the \NPOINTSTXT{} points, with the remaining points treated as void.

\subsubsection{Natural Habitat}
\label{sec:nathab_labels}

The natural habitat annotations are derived from CarHab product~\cite{CarHab} which is vector (polygons). For further information on CarHab, we refer the reader to its corresponding technical report~\cite{aussel:hal-05456928} (available in French only). In particular, the report indicates that CarHab, with its minimal mapping unit of 5,000 m², is intended as an indicator of potential habitat presence rather than a precise, fine-grained land cover map. This uncertainty justifies our design choice of representing tile-level labels as probability distributions over a tile, rather than at the point level.

CarHab operates by independently modeling two complementary layers: biotopes and vegetation physiognomies. Our four ecological axes are derived from these parameters as follows. \emph{Habitat type} maps to the vegetation physiognomy layer, distinguishing open (grasslands, shrublands), forest, mineral (unvegetated or sparsely vegetated surfaces), and aquatic physiognomies. \emph{Bioclimatic zone}, \emph{Moisture regime} and \emph{Soil chemistry} are derived from the biotope parameters, namely macrobioclimatic domain (alpine, temperate, Mediterranean), soil moisture (humid, mesic, dry) and soil acidity (acidic, alkaline) respectively. About 33\% of the tiles have no corresponding natural habitat labels, as CarHab project has yet to cover the full country.

\subsubsection{Road Network}
\label{sec:suppmat_networks}

The road infrastructure data is sourced from the IGN BD TOPO~\cite{bdtopo}, the French national topographic database. Objects of type ``Tronçon de route'' are extracted as line geometries, resulting in 25,101 km of extracted roads. Information on the road data can be found on the BDTOPO Explorer webpage\footnote{\url{https://bdtopoexplorer.ign.fr/troncon_de_route}} (available in French only).

\paragraph{Collecting roads.}
In order to minimize temporal inconsistencies between the FLAIR-HUB aerial data and the road labels, the latter is sourced from the BDTOPO version that corresponds to one year after the acquisition year of the aerial data. For instance, if the aerial data was collected in 2020, the linear infrastructure data will be derived from BDTOPO 2021.

We filtered out road segments that were not suitable for our aerial 3D benchmarking and retained only in-service carriageways. More precisely, were filtered out:
\begin{itemize}
    \item segments under the ground (\texttt{POS\_SOL<0}),
    \item segments with low altimetric precision (\texttt{PREC\_ALTI=9999}).
    \item segments not accessible by light vehicles --- this removes pedestrian paths, such as paths in parks (\texttt{ACCES\_VL=Physiquement impossible}),
    \item soft, non-carriageway paths (\texttt{NATURE=Chemin} or \texttt{Sentier}),
    \item unpaved/gravel roads (\texttt{NATURE=Route empierrée}),
    \item ferry or maritime links, which are not a physical road (\texttt{NATURE=Bac ou liaison maritime}),
    \item purely topological, fictitious segments with no physical trace on the ground (\texttt{FICTIF=Oui}),
    \item segments that are not actually built and open (\texttt{ETAT}$\,\neq\,$\texttt{En service}).
\end{itemize}

After this filtering step, the data contains 12,021 km of roads.

\paragraph{Conversion to a network graph.}
The filtered BDTOPO centerlines are converted into road graphs as follows:
\begin{enumerate}
    \item \textbf{Rasterization.}
    We construct a $1\,\mathrm{m}$ grid over the segment bounding box.
    Centerlines are densified in the horizontal plane with a $0.5\,\mathrm{m}$ sampling step and rasterized into a binary centerline mask.

    \item \textbf{Pixel graph.}
    Each foreground pixel becomes a node connected to its $4$-neighbors.
    To recover diagonal connectivity, degree-$1$ endpoints are additionally connected to eligible diagonal neighbors opposite their incident edge, while isolated nodes are tested against all four diagonals.

    \item \textbf{Polyline simplification.}
    We decompose the graph into polylines delimited by endpoints and junctions, and simplify each independently using the Ramer--Douglas--Peucker algorithm~\cite{ramer1972iterative,douglas1973algorithms} with $\varepsilon=2\,\mathrm{m}$.

    \item \textbf{Node cluster merging.}
    We merge nodes separated by at most two pixels.
\end{enumerate}

\subsubsection{Forest Cover}
The binary forest/non-forest annotations are derived from the IGN Masque Forêt product~\cite{masqueforet}. This database is built via a semi-automated process based on IGN orthophotographies acquired between 2021 and 2023, while FLAIR-HUB aerial images were acquired between 2017 and 2022, and \DATASETNAME{} point clouds between 2021 and 2025. Further information regarding the Masque Forêt can be found in~\cite{masqueforet}.

\subsubsection{Elevation}
The elevation label of each point is the difference between its $z$ coordinate and the value of the FLAIR-HUB digital terrain model (DTM) at the corresponding location. FLAIR-HUB DTMs have a spatial resolution of 1m/px. We refer the reader to FLAIR-HUB dataset paper~\cite{ign2025flairhub} for further information regarding these DTMs. 
IGN also provides DTMs derived from LiDAR HD at a finer resolution (0.5m/px). However, their computation relies on the LiDAR HD point classification, which is mostly automatic and is only partially checked or corrected manually. It therefore contains errors, which propagate to the derived models and can degrade their geometric quality locally~\cite{lidarhdDC}. We thus rely on the FLAIR-HUB DTMs, which are independent of the LiDAR HD classification, to compute point-wise elevations. This comes at the cost of a temporal mismatch between the acquisitions. Since the terrain changes little over such periods, we expect this mismatch to have a limited impact.

\subsection{Train/Val/Test Split}
\label{sec:data_splits}

We use the official FLAIR-Hub train/validation/test split~\cite{ign2025flairhub}, denoted \textit{split\_1}.
During training, we discard tiles containing fewer than $1{,}000$ points; these tiles remain included in the released dataset.
No tiles are discarded from the test split.

\section{Metrics}
\label{sec:supp:metrics}

We provide additional details on the metrics used for natural habitat distribution estimation, road-network prediction, and forest-cover segmentation.

\paragraph{Natural habitat distribution estimation.}
For each ecological axis $a \in \mathcal{A}$, the task consists in predicting the empirical class distribution $q_t^a$ of tile $t$.
We evaluate predictions using the Total Variation (TV) distance, weighted by the number of valid annotations in each tile:
\begin{align}
    m(q,\hat{\pi})
    =
    \frac{1}{|\mathcal{A}|}
    \sum_{a \in \mathcal{A}}
    \frac{1}{N_T^a}
    \sum_{t \in T}
    N_t^a\,
    \mathrm{TV}\left(q_t^a,\hat{\pi}_t^a\right)~,
    \label{eq:nathab_metric}
\end{align}
where $T$ denotes the test tiles, $N_t^a$ the number of points with a non-void annotation for axis $a$ in tile $t$, and $N_T^a=\sum_{t\in T}N_t^a$ the corresponding number over the full test set.

For two discrete distributions $P$ and $Q$ over classes $C$, the Total Variation distance is
\begin{align}
    \mathrm{TV}\left(P,Q\right)
    &=
    \frac{1}{2}\left\|P-Q\right\|_1
    =
    \frac{1}{2}
    \sum_{c\in C}
    \left|P_c-Q_c\right|~.
\end{align}

The weighting by $N_t^a$ accounts for variations in annotation coverage across tiles and ecological axes, since not every point carries a valid annotation for every axis.

\paragraph{Average Path Length Similarity (APLS).}
The road-network task consists in predicting a road graph.
We use the Average Path Length Similarity metric introduced by~\cite{vanetten2019spacenet}, which measures the topological similarity between a ground-truth graph $G$ and a predicted graph $G'$.

Following the standard implementation, we first densify both graphs by inserting intermediate nodes on edges longer than $d_{\mathrm{dens}}$.
This prevents long edges from being underrepresented relative to densely sampled shorter segments.

Let $U_G$ denote the set of unordered pairs of distinct nodes in $G$ that are connected by a shortest path of length greater than $\ell_{\mathrm{min}}$.
For each $(u,v)\in U_G$, we compare its shortest-path length $L_{u,v}$ in $G$ with the corresponding length $L'_{u',v'}$ in $G'$ where $u'$ and $v'$ are nodes of G' that are matched to $u$ and $v$, respextively.

We match the nodes of $G$ to the nearest node of $G'$ within a radius $r_{\mathrm{snap}}$.
Following~\cite{cosmiq2018apls}, if no such node exists, we instead snap it to the orthogonal projection onto the nearest edge within that radius.
If either endpoint cannot be matched, or if no path exists between $u'$ and $v'$, the pair receives zero similarity.

The directional APLS from $G$ to $G'$ is
\begin{align}
\!\!\!\!\!\mathrm{APLS}_{\rightarrow}\!\left(G,G'\right)
&\!=\!
\frac{1}{\left|U_G\right|}
\!\sum_{(u,v)\in U_G}\!\!\!
\left(
\!\!1\!\!-\!
\frac{\left|L_{u,v}-L'_{u',v'}\right|}{L_{u,v}}
\!\right)_{\!\!+}\!\!,
\label{eq:apls}
\end{align}
where $(\cdot)_+$ denotes the positive part.
Missing correspondences or paths are assigned a relative error of $1$, and therefore a similarity of zero to \cref{eq:apls}.

This directional score primarily measures whether paths present in the ground-truth network are recovered by the prediction.
To penalize spurious predicted connectivity as well, we also compute
$\mathrm{APLS}_{\rightarrow}\left(G',G\right)$ and combine both directions using their harmonic mean:
\begin{align}
\mathrm{APLS}\left(G,G'\right)
&=
\frac{
2\,
\mathrm{APLS}_{\rightarrow}\left(G,G'\right)
\mathrm{APLS}_{\rightarrow}\left(G',G\right)
}{
\mathrm{APLS}_{\rightarrow}\left(G,G'\right)
+
\mathrm{APLS}_{\rightarrow}\left(G',G\right)
}~.
\end{align}

For a collection of graphs $\mathcal{G}$ and predictions $\mathcal{G}'$, we report the pair-count-weighted average
\begin{align}
\mathrm{APLS}\left(\mathcal{G},\mathcal{G}'\right)
&=
\frac{
\sum_{G\in\mathcal{G}}
\left|U_G\right|\,
\mathrm{APLS}\left(G,G'\right)
}{
\sum_{G\in\mathcal{G}}
\left|U_G\right|
}~.
\end{align}

The parameters used to compute APLS are reported in \cref{tab:param_apls}.

\begin{table}[!h]
\centering
\caption{\textbf{Parameters of the APLS metric.}}
\label{tab:param_apls}
\small
\begin{tabular}{llc}
    \toprule
    Parameter & Unit & Value \\
    \midrule
    Densification spacing $d_{\mathrm{dens}}$ & m & 50 \\
    \rowcolor{gray!10}
    Snap radius $r_{\mathrm{snap}}$ & m & 4 \\
    Min.\ path length $\ell_{\mathrm{min}}$ & m & 5 \\
    \rowcolor{gray!10}
    Bidirectional $\operatorname{APLS}$ & -- & $(G,G')$ and $(G',G)$ \\
    Aggregation & -- & harmonic mean \\
    \bottomrule
\end{tabular}

\end{table}

\paragraph{Forest cover.}
Forest-cover predictions are rasterized at $1$\,m resolution and evaluated using intersection-over-union (IoU).
Raster cells containing no LiDAR points are ignored when computing the metric.

\section{Implementation Details}
\label{sec:supp:implementation}

\subsection{Task-Specific Losses}
We provide additional implementation details for the task-specific heads, losses, and post-processing procedures.

\paragraph{Height regression.}
We supervise point-wise height predictions using a Huber loss with parameter $\beta=1$\,m.

\paragraph{Natural habitat distribution estimation.}
For each point $p$ and ecological axis $a$, the model outputs logits
$f_\theta^a(p)\in\mathbb{R}^{C_a}$ over the $C_a$ classes of that axis.
These logits are converted into a categorical distribution:
\begin{align}
    \pi_p^a
    &=
    \operatorname{softmax}\left(f_\theta^a(p)\right)~,
    &
    \sum_{c=1}^{C_a}\pi_p^a(c)
    &=
    1~.
\end{align}

Let $t^a$ denote the points of tile $t$ with a non-void annotation for axis $a$, and $N_t^a=\left|t^a\right|$.
The tile-level prediction is obtained by averaging the corresponding point-level distributions:
\begin{align}
    \hat{\pi}_t^a
    &=
    \frac{1}{N_t^a}
    \sum_{p\in t^a}
    \pi_p^a~.
\end{align}

We supervise the resulting tile-level distributions by minimizing the average KL divergence over the four ecological axes, weighting each tile by its number of annotated points,
\begin{align}
    \mathcal{L}_{\mathrm{hab}}
    &=
    \frac{1}{|\mathcal{A}|}
    \sum_{a \in \mathcal{A}}
    \mathrm{KL}\bigl(q_t^a \,\|\, \hat{\pi}_t^a\bigr)~.
\end{align}

\paragraph{Road-network prediction.}
Rather than predicting the graph directly, we formulate road extraction as binary centerline segmentation on a $1$\,m-resolution raster and reconstruct the planar graph at inference time.
Point features from the 3D backbone are max-pooled onto the raster grid and mapped to binary logits by a linear layer.

Ground-truth centerlines are densified with samples every $0.25$\,m and rasterized with a line thickness of $0.20$\,m.
We supervise the raster prediction using cross-entropy with class weights $1$ and $5$ for background and centerline pixels respectively.

At inference time, the predicted raster is converted into a graph through the following pipeline:
\begin{enumerate}
    \item \textbf{Binarization.}
    We convert logits to probabilities and threshold them at $\tau$ to obtain a binary centerline mask.

    \item \textbf{Pixel graph.}
    Each foreground pixel becomes a node connected to its $4$-neighbors.

    \item \textbf{Endpoint repair.}
    To recover diagonal connectivity, degree-$1$ endpoints whose incident edge is axis-aligned are connected to eligible diagonal pixels on the opposite side.
    Isolated nodes are tested against all four diagonal neighbors.

    \item \textbf{Morphological cleaning.}
    We apply a morphological closing with $n_{\mathrm{close}}$ dilation steps followed by $n_{\mathrm{close}}$ erosion steps to fill small gaps.

    \item \textbf{Thinning.}
    We skeletonize the binary mask using the Zhang--Suen thinning algorithm~\cite{zhang1984thinning}, yielding a one-pixel-wide centerline with $8$-neighbor connectivity.

    \item \textbf{Polyline simplification.}
    We decompose the graph into polylines delimited by endpoints and junctions, and simplify each independently using the Ramer--Douglas--Peucker algorithm~\cite{ramer1972iterative,douglas1973algorithms} with $\varepsilon=2$\,m.

    \item \textbf{Node cluster merging.}
    We merge nodes separated by at most $r_{\mathrm{merge}}$ pixels.

    \item \textbf{Node linking.}
    We connect endpoint or isolated nodes lying within $r_{\mathrm{link}}$ of one another to repair small missing segments.

    \item \textbf{Artifact removal.}
    We remove connected components containing fewer than $\tau_{\mathrm{min\_size}}$ nodes.
\end{enumerate}

The parameters used for graph reconstruction are reported in \cref{tab:param_graph}.

\begin{table}[ht]
\centering
\caption{\textbf{Parameters for graph prediction.}}
\label{tab:param_graph}
\begin{tabular}{lllc}
    \toprule
    Step & Parameter & Unit & Roads \\
    \midrule
    1 & Binary threshold $\tau$ & -- & 0.2 \\
    \ZEBRAROW
    2 & Closing $n_{close}$ & iter. & 5 \\

    4 & RDP simplification $\varepsilon$ & m & 2 \\
    \ZEBRAROW
    5 & Node merging $r_{\mathrm{merge}}$ & pixels & 2 \\

    6 & Node linking $r_{\mathrm{link}}$ & m & 5 \\

    \ZEBRAROW
    7 & Min. component size $\tau_{\text{min\_size}}$ & nodes & 5 \\
    \bottomrule
\end{tabular}

\end{table}

\subsection{Adapting Models to Aerial 3D Scenes}
\label{sec:supp:aerial_adapt}

\paragraph{Augmentations.}
For SparseUNet, KPConvX, PTv3, LitePT, and Volt, we follow the augmentation recipe from PTv3 (\cref{tab:augmentations}), to which we add \textit{vertical registration} and \textit{modality masking}.
The former are added because \DATASETNAME{} scenes span a wide range of absolute altitudes, from coastal plains to high-mountain environments. We translate each scene to place its lowest point at $z=0$, then apply a small random vertical offset.
The latter have been discussed in Section 3.3.
The 3D coordinates used as input features are horizontally centered on each crop and multiplied by $0.01$, so that a $100\,\mathrm{m}$ tile spans about one unit.
On OpenGF, we disable Mix3D, as it strongly degrades performance. Mixing two scenes can make two ground surfaces cross, which makes the ground filtering task ambiguous.

Myria3D and EZ-SP do not follow this pipeline and keep their original data augmentations.
Myria3D is released as a complete ALS processing toolkit, so we leave its augmentations unchanged.
EZ-SP is superpoint-based, so not all of these point-level augmentations transfer to its framework. To simplify the pipeline, we dropped most of their original geometric augmentations, only keeping random superpoint dropping, added \textit{vertical registration} and \textit{modality masking}.

\begin{table}[t]
\centering
\caption{\textbf{Training-time data augmentation pipeline.} Applied in this order to SparseUNet, KPConvX, PTv3, LitePT, and Volt. \textit{Probability} is the percentage of training scenes to which each transform is applied. No augmentation is applied at validation or test time. Masked channels are replaced by fill-in values learned jointly with the network. $^\dagger$\,For KPConvX, spherical crop is capped at 40{,}000 points instead of 102{,}400.
}
\label{tab:augmentations}
\resizebox{\linewidth}{!}{
\small
\begin{tabular}{rlllc}
\toprule
\# & Type & Operation & Parameters & Probability \\
\midrule
\hphantom{1}1 & Vertical registration & Vertical translation & $\min_p z_p \rightarrow 0$ & 100\% \\
\hphantom{1}2 & Vertical registration & Vertical jitter (whole scene) & $\mathcal{N}(0,\,\sigma{=}0.1\,\mathrm{m})$ & 100\% \\
\ZEBRAROW \hphantom{1}3 & Sampling & Random point dropout & drop 20\% of points & \hphantom{1}20\% \\
\hphantom{1}4 & Geometric & Random rotation & around vertical axis & \hphantom{1}50\% \\
\hphantom{1}5 & Geometric & Random scaling & isotropic $s \in [0.9, 1.1]$ & 100\% \\
\hphantom{1}6 & Geometric & Random flip & along horizontal axes & \hphantom{1}50\% \\
\hphantom{1}7 & Geometric & Coordinate jitter & $\mathcal{N}(0,\sigma{=}0.005\,\mathrm{m})$, clipped to $\pm0.02\,\mathrm{m}$ & 100\% \\
\ZEBRAROW \hphantom{1}8 & Radiometric & Chromatic auto-contrast & random blend factor & \hphantom{1}20\% \\
\ZEBRAROW \hphantom{1}9 & Radiometric & Chromatic translation & $\pm 5\%$ of color range & \hphantom{1}95\% \\
\ZEBRAROW 10 & Radiometric & Chromatic jitter & $\mathcal{N}(0,\sigma{=}0.05)$ per channel & \hphantom{1}95\% \\
11 & Sampling & Voxelization & $0.1\,\mathrm{m}$ & 100\% \\
12 & Sampling & Spherical crop & random anchor, $\leq$102{,}400 points$^\dagger$  & 100\% \\
\ZEBRAROW 13 & Modality masking & Color dropout, scene-level & -- & \hphantom{1}20\% \\
\ZEBRAROW 14 & Modality masking & Color dropout, point-level & 10\% of points & \hphantom{1}50\% \\
\ZEBRAROW 15 & Modality masking & Intensity dropout, scene-level & -- & \hphantom{1}20\% \\
\ZEBRAROW 16 & Modality masking & Intensity dropout, point-level & 10\% of points & \hphantom{1}50\% \\
17 & Geometric & Mix3D \cite{nekrasov2021mix3d} & -- & \hphantom{1}80\% \\
\bottomrule
\end{tabular}%
}

\vspace{2pt}

\end{table}

\paragraph{Batch size and iterations.}
Unless specified otherwise, we train all models with a batch size of $12$ for 200{,}000 iterations on a single 80\,GB NVIDIA A100.
At probing time, we train with a batch size of $24$ for 400 epochs on DALES, 2{,}000 on H3D, and 200 on ECLAIR, on a single A100 GPU.

\paragraph{PureForest probing.}
\label{sec:supp:pureforest_probe}
For PureForest, we extract mean- and max-pooled multi-scale encoder embeddings for each tile.
A multinomial logistic regression head is then trained with L-BFGS under $\ell_2$ regularization.
We grid-search over seven inverse regularization strengths $C\in\{10^{-3},\ldots,10^{3}\}$ and four aggregations of the embeddings (mean pooling, max pooling, their sum as in PureForest~\cite{gaydon2024pureforest}, and their concatenation), select the best configuration by validation mIoU, and report test metrics once.

While the point-level probes on DALES, H3D, and ECLAIR must rely on stochastic AdamW because the number of points precludes full-batch optimization, the tile-level setting of PureForest is small enough for L-BFGS to converge to the unique $\ell_2$-regularized optimum; we therefore report a standard deviation of $0.0$.

\paragraph{Voxel and pooling sizes.} Unless specified otherwise, we use a voxel size of $0.1\,\mathrm{m}$ for all models, to capture the smallest objects of interest, whose characteristic size is on the order of $0.1$--$1\,\mathrm{m}$ (\eg, hedges, transmission lines).

The models we benchmark in this work are generally tuned for indoor or terrestrial scenes where, compared to our aerial scenes, 3D points are typically denser and objects of interest have different characteristic scales.
As a result, the hyperparameters ruling the multi-scale reasoning of these models (\eg, pooling kernels, pooling stride, grouping sizes) need to be adjusted to better fit aerial resolutions and object sizes. We specify below how each model was modified.

\paragraph{LitePT.}
Throughout our experiments, we use LitePT-B, the \emph{base} variant of LitePT, with 45.1M parameters.

We increased the pooling stride from $2$ to $3$, to increase the multi-scale receptive fields for aerial scenes. With 4 pooling layers and $0.1\,\mathrm{m}$ input voxels, the resolution of the coarsest voxels becomes $8.1\,\mathrm{m}$.

\paragraph{PTv3.}
We only modified the stride from $2$ to $3$, following the same adjustment used for LitePT.

\paragraph{SparseUNet.}
In SparseUNet, pooling is implemented as a sparse convolution whose kernel size equals the stride. Increasing the stride from 2 to 3 therefore also enlarges the pooling kernel, raising the parameter count from 39M to 42M.

\paragraph{KPConvX.}
We build on the official implementation and configuration of KPConvX~\cite{thomas2024kpconvx}.

Since the implementation does not provide any configuration for aerial 3D data processing, we draw inspiration from the KPConv implementation on DALES~\cite{varney2020dales,arjun2020kpconvdales}, where the subsample size is raised from $0.04\,\mathrm{m}$ for indoor scenes to $0.25\,\mathrm{m}$ for aerial scenes.
Likewise, we choose to scale the subsample size of KPConvX by the same factor on \DATASETNAME{}: from $0.02\,\mathrm{m}$ (indoor) to $0.1\,\mathrm{m}$, matching the voxel size of the other models.

Similarly to the larger pooling stride in other models, we increase the grid scaling ratio between layers from $2.2$ to $3.0$. For consistency, we also enlarge the convolution radius from $r=2.1$ to $r=3.2$ and keep the influence distance $\sigma=r$.

Following \cite{thomas2024kpconvx}, we train with a batch size of 24 across 6 A100s and cap the spherical crop at 40{,}000 points, rather than the 102{,}400-point limit used for the other backbones (\cref{tab:augmentations}).
At probing time, we limit KPConvX inputs to $100{,}000$ points on all external datasets except OpenGF, where we use $60{,}000$ points to avoid out-of-memory errors.

\paragraph{EZ-SP.}
We start from the official EZ-SP ALS configuration, defined on DALES, and adapt it to \DATASETNAME{}.
To account for the smaller density of \DATASETNAME{}, we increase the voxel size from $0.1\,\mathrm{m}$ to $0.2\,\mathrm{m}$.

\paragraph{Volt.}
We use Volt-S, the small variant of Volt, with 23.7M parameters.
Its official outdoor configurations group $5{\times}5{\times}5$ voxels of $5\,\mathrm{cm}$ into each token, \ie $25\,\mathrm{cm}$ patches.
Aerial scenes are much sparser: even with our $0.1\,\mathrm{m}$ voxels, a patch contains only $2.6$ occupied voxels on average, which yields about $39{,}000$ tokens per crop and does not scale to our scenes.
We therefore use $0.3\,\mathrm{m}$ voxels, so that patches span $1.5\,\mathrm{m}$ and a crop holds about $5{,}700$ tokens.
The distillation teacher is our SparseUNet trained on \DATASETNAME{}.
At probing time, we concatenate the voxel-wise decoder output and the token-wise transformer output into a $512$-dimensional feature per voxel.

\paragraph{Sonata.}
Following the same adjustment used for LitePT and PTv3, we modified the stride from $2$ to $3$.

Sonata \cite{wu2025sonata} matches student and teacher features at the second encoder stage, \ie after two pooling operations.
The matching radius should therefore scale with the voxel size $\operatorname{voxel\_size}$ and the first two pooling strides $s_0$ and $s_1$:
\begin{equation}
    \operatorname{match\_max\_r} = k \cdot \operatorname{voxel\_size} \cdot s_0 \cdot s_1~,
\end{equation}
where $k=4$ is a dimensionless factor that we recovered from the official indoor configuration.
With $\operatorname{voxel\_size}=0.1\,\mathrm{m}$ and $s_0=s_1=3$, this yields $\operatorname{match\_max\_r}=3.6\,\mathrm{m}$.

We likewise rescale the masking hyperparameters to preserve their extent in voxel units (\cref{tab:param_sonata}).

Following the original implementation~\cite{wu2025sonata}, we train for 150{,}000 iterations with a batch size of 96 on 24 A100s GPUs, but halve the base learning rate to $2 \times 10^{-3}$, as the default value diverged on \DATASETNAME{}.

\begin{table}[h]
\centering
\caption{\textbf{Rescaled Sonata spatial parameters.}}
\label{tab:param_sonata}
\begin{tabular}{llcc}
    \toprule
    Parameter & Unit & Indoor & Ours \\
    \midrule
    $\operatorname{match\_max\_r}$ & m & 0.32 & 3.6 \\
    \rowcolor{gray!10}
    $\operatorname{mask\_size\_start}$ & m & 0.1 & 0.5 \\
    $\operatorname{mask\_size\_base}$ & m & 0.4 & 2.0 \\
    \rowcolor{gray!10}
    $\operatorname{mask\_jitter}$ & m & 0.01 & 0.05 \\
    \bottomrule
\end{tabular}

\end{table}

\section{Downstream Datasets}
\label{sec:supp:external_datasets}

\begin{figure*}[t]
\centering
\centering
\setlength{\tabcolsep}{1.2pt}
\newlength{\qextW}\setlength{\qextW}{0.240\textwidth}
\newlength{\qextH}\setlength{\qextH}{0.13600\textwidth}
\newlength{\pfW}\setlength{\pfW}{0.247\textwidth}
\newcommand{\qextlab}[1]{\raisebox{\dimexpr 0.5\qextH-6pt\relax}[0pt][0pt]{\rotatebox[origin=c]{90}{#1}}}
\newcommand{\qextcell}[1]{\includegraphics[width=\qextW]{figure/data/qualitative_external/#1.jpg}}
\newcommand{\pfcell}[3]{%
  \begin{tabular}{@{}c@{}}
    \includegraphics[width=\pfW,trim=16 16 16 16,clip]{figure/data/qualitative_external/#2.jpg}\\[1pt]
    \scriptsize
    \begin{tabular}{@{}r@{:\ }l@{}}
      Ground truth & #1 \\
      Prediction & #3
    \end{tabular}
  \end{tabular}%
}
\newcommand{\qsw}[2]{\classswatch{#1}\,#2}
\newcommand{\qextlegend}[1]{%
  \begingroup
  \fontsize{6}{7.2}\selectfont
  \setlength{\tabcolsep}{0pt}%
  \renewcommand{\arraystretch}{0.92}%
  \makebox[\qextW][l]{%
    \begin{tabular}[t]{@{}l@{\hspace{0.35em}}l@{}}
      #1
    \end{tabular}}%
  \endgroup
}
\begin{tabular}{@{}c cccc@{}}
 & DALES
 & H3D
 & ECLAIR
 & OpenGF \\

 \qextlab{Input}
 & \qextcell{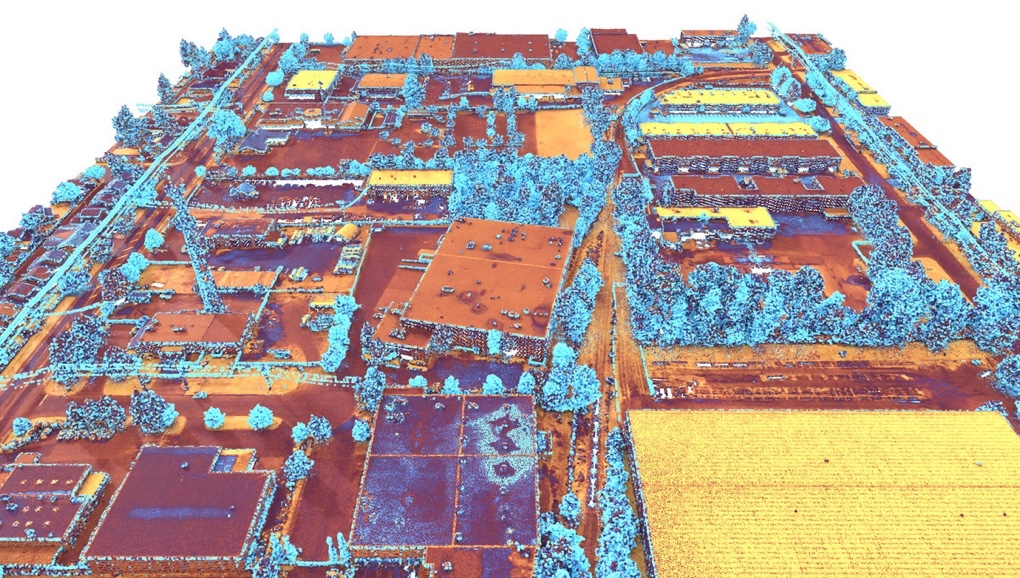}
 & \qextcell{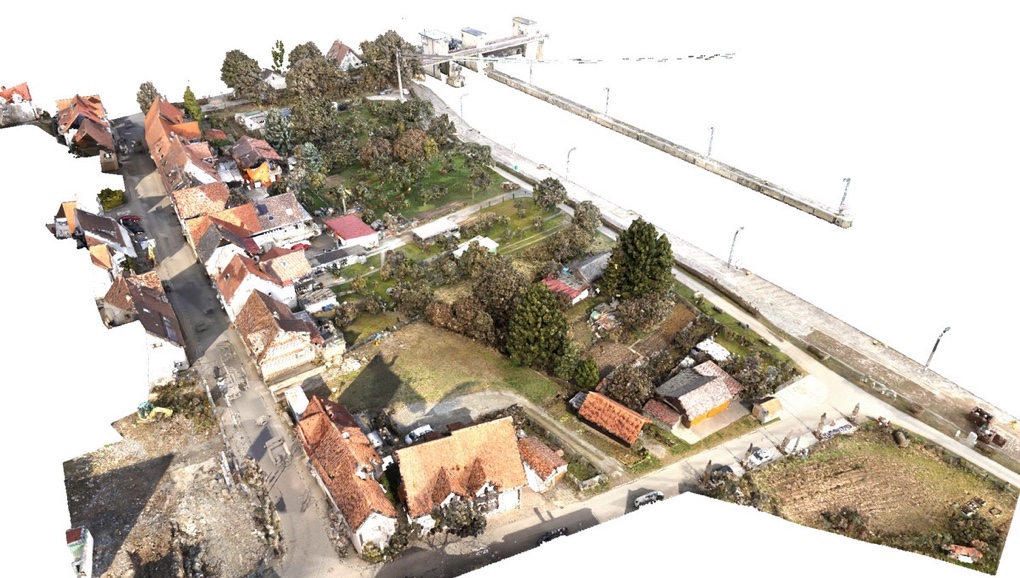}
 & \qextcell{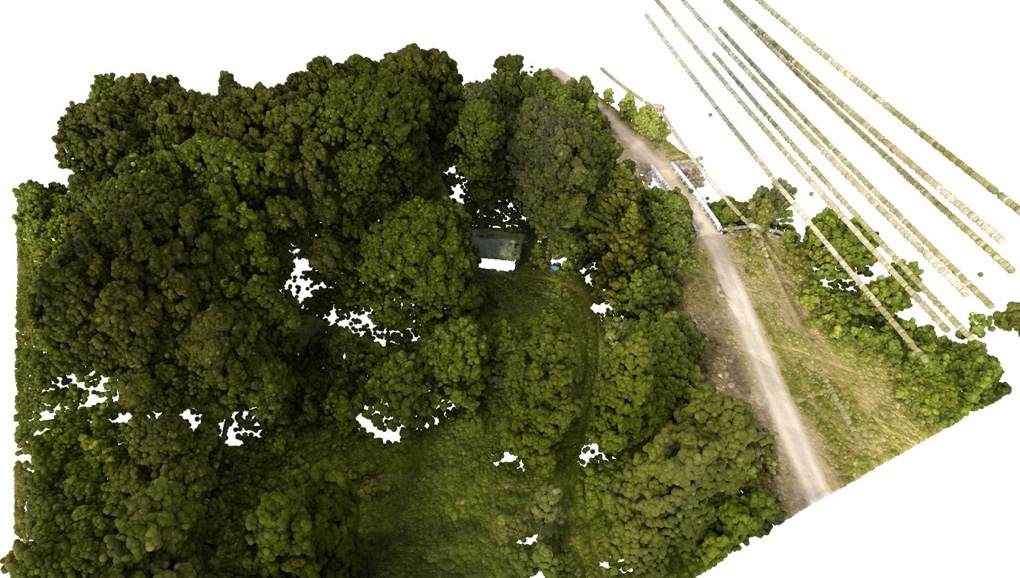}
 & \qextcell{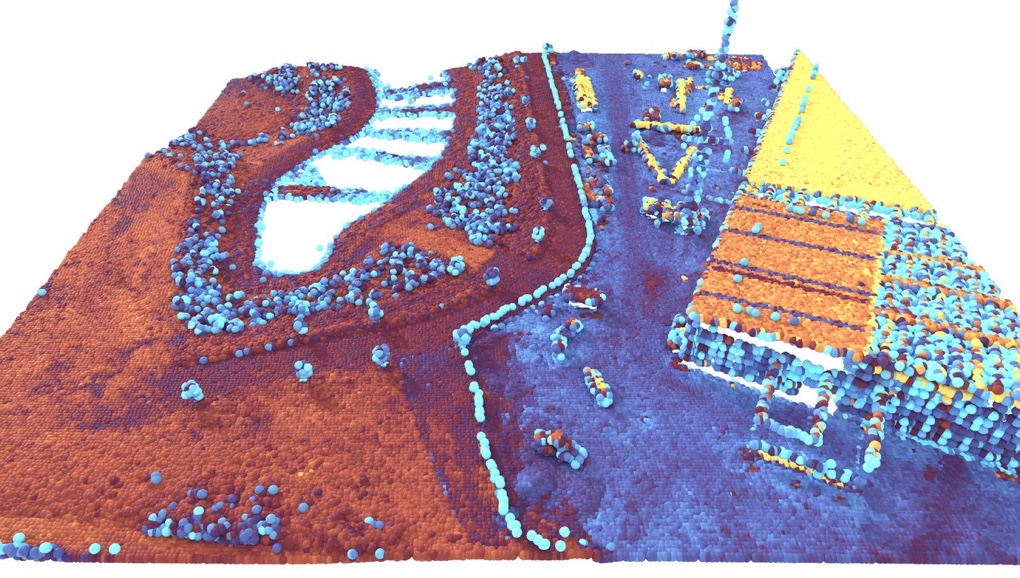} \\

 \qextlab{Ground truth}
 & \qextcell{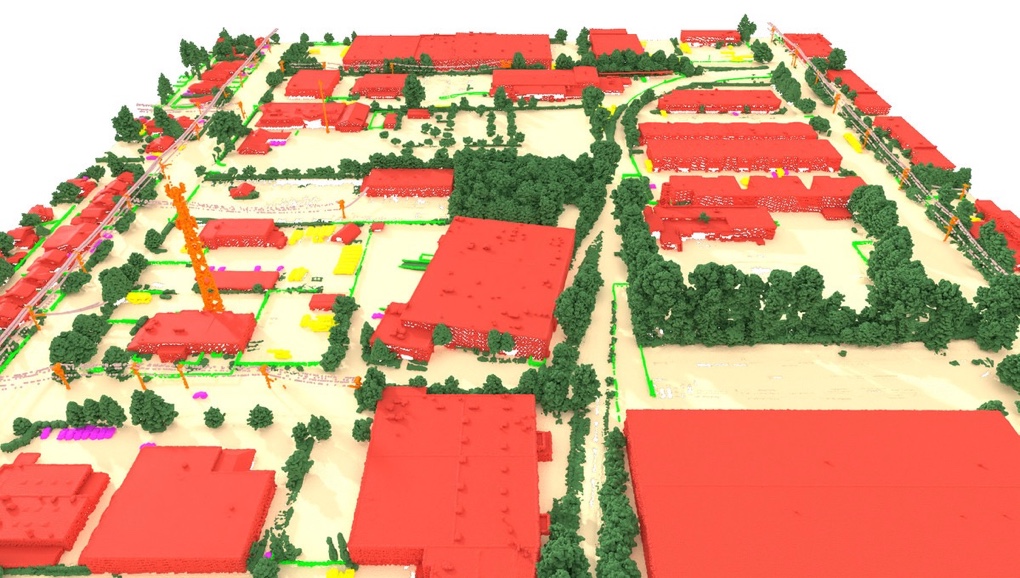}
 & \qextcell{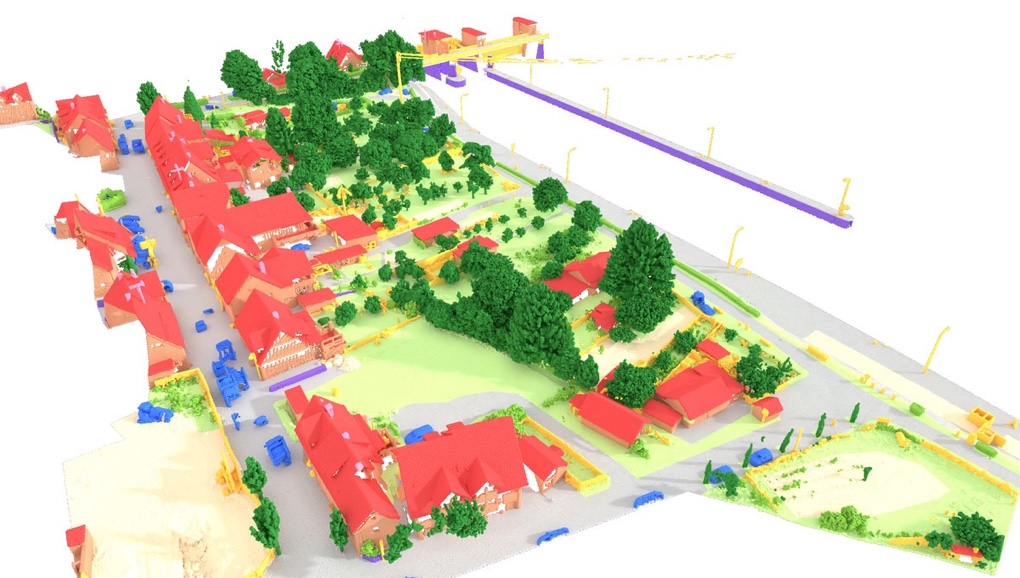}
 & \qextcell{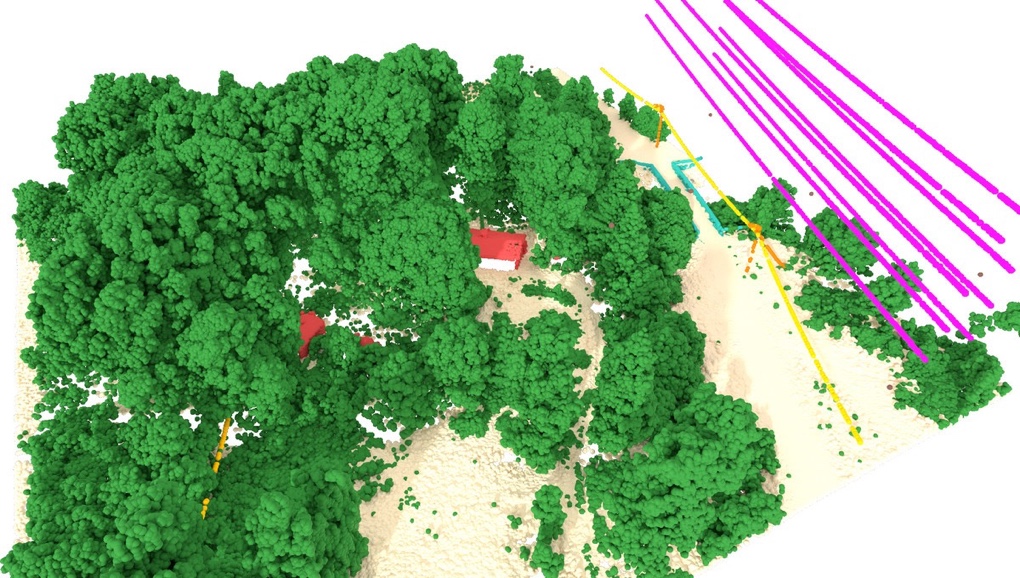}
 & \qextcell{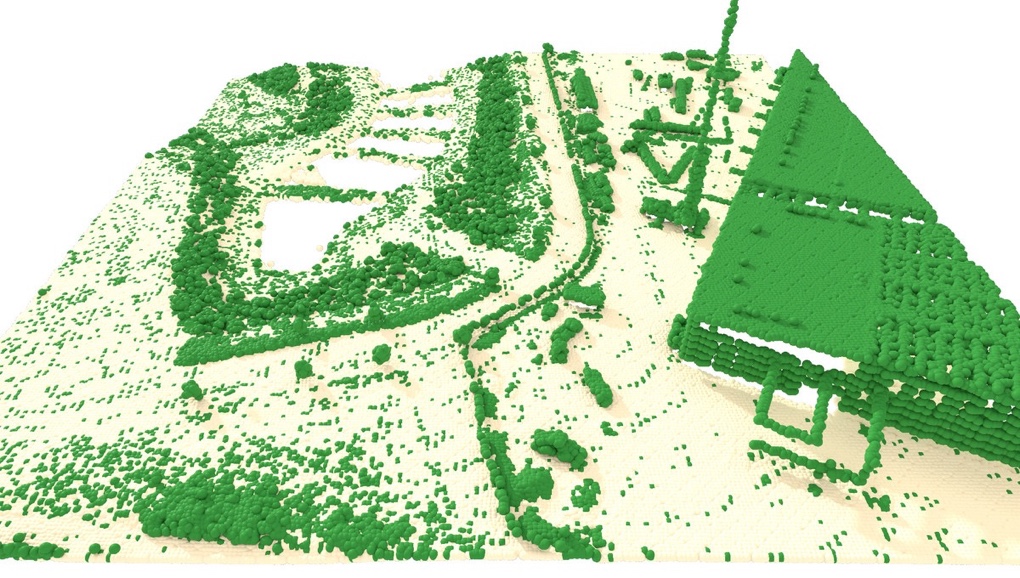} \\

 \qextlab{Predictions}
 & \qextcell{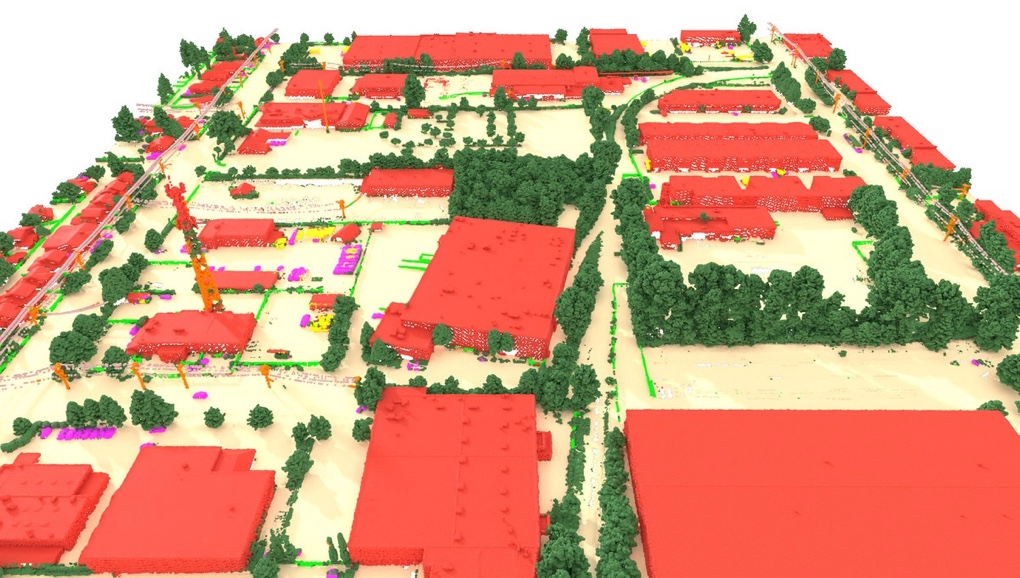}
 & \qextcell{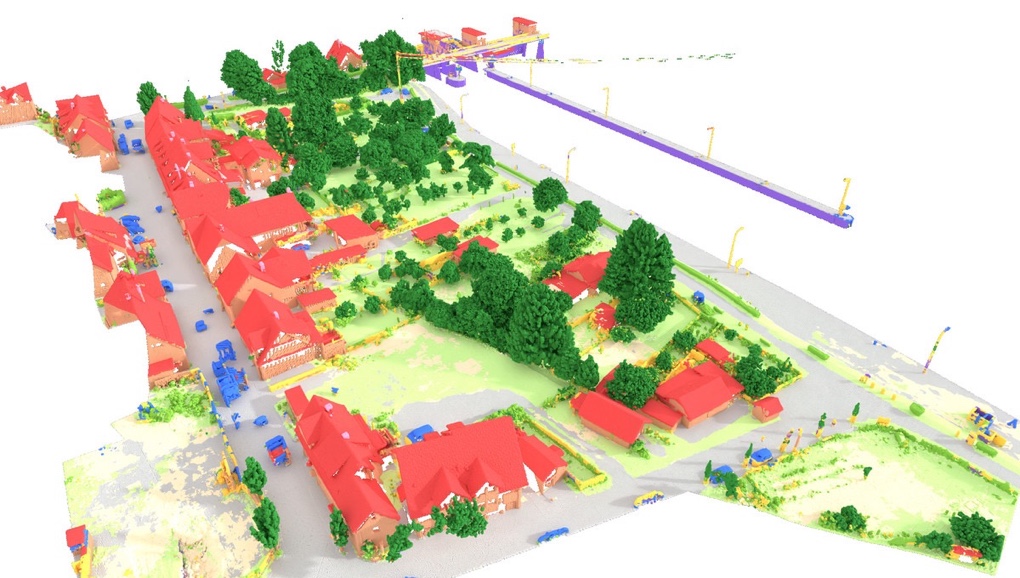}
 & \qextcell{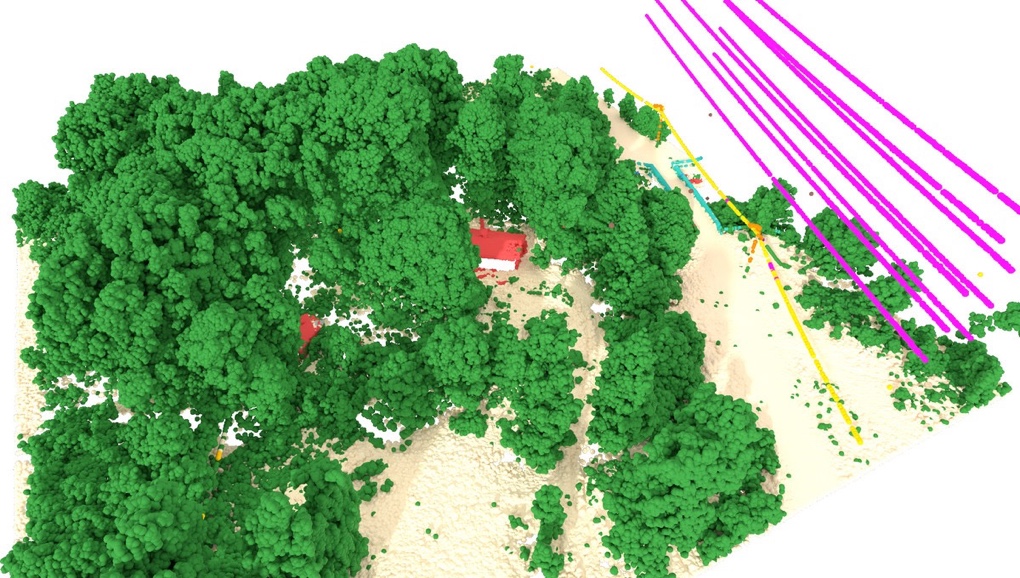}
 & \qextcell{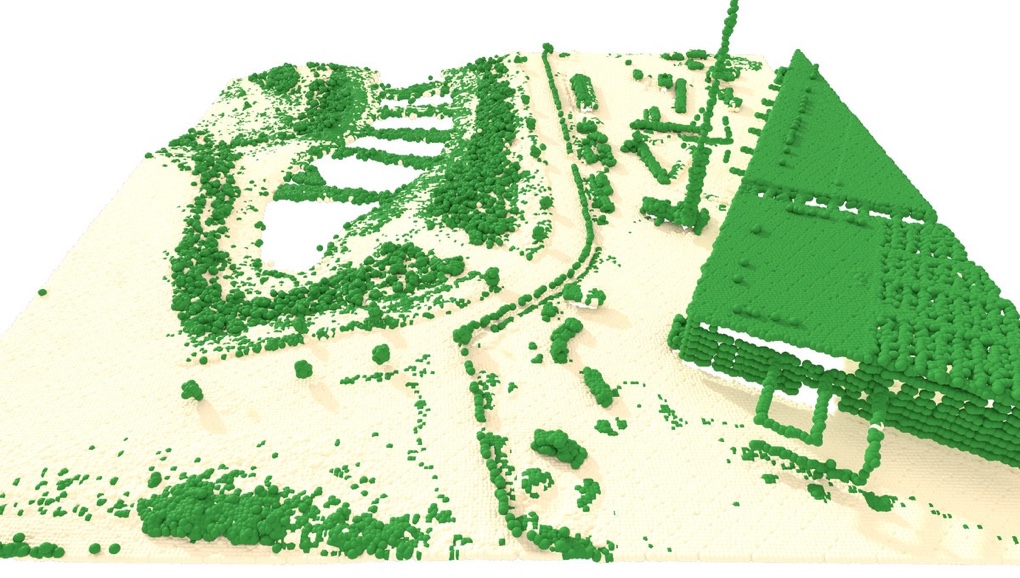} \\[2pt]

 & \qextlegend{%
     \qsw{DalesGround}{Ground} & \qsw{DalesVegetation}{Vegetation} \\
     \qsw{DalesCars}{Cars} & \qsw{DalesTrucks}{Trucks} \\
     \qsw{DalesPowerLines}{Power lines} & \qsw{DalesFences}{Fences} \\
     \qsw{DalesPoles}{Poles} & \qsw{DalesBuildings}{Buildings}
   }
 & \qextlegend{%
     \qsw{H3dLowVegetation}{Low vegetation} & \qsw{H3dImpervious}{Impervious surface} \\
     \qsw{H3dVehicle}{Vehicle} & \qsw{H3dUrbanFurniture}{Urban furniture} \\
     \qsw{H3dRoof}{Roof} & \qsw{H3dFacade}{Facade} \\
     \qsw{H3dShrub}{Shrub} & \qsw{H3dTree}{Tree} \\
     \qsw{H3dSoilGravel}{Soil or gravel} & \qsw{H3dVertical}{Vertical surface} \\
     \qsw{H3dChimney}{Chimney} &
   }
 & \qextlegend{%
     \qsw{EclairGround}{Ground} & \qsw{EclairVegetation}{Vegetation} \\
     \qsw{EclairBuildings}{Buildings} & \qsw{EclairTransWires}{Transmission wires} \\
     \qsw{EclairDistWires}{Distribution wires} & \qsw{EclairPoles}{Poles} \\
     \qsw{EclairFence}{Fence} &
   }
 & \qextlegend{%
     \qsw{OpenGfGround}{Ground} & \qsw{OpenGfNonGround}{Non-ground}
   }
 \\
\end{tabular}

\vspace{1.6ex}
\begin{tabular}{@{}c@{}}
  {\small PureForest}\\[3pt]
  \setlength{\tabcolsep}{0.8pt}%
  \begin{tabular}{@{}cccc@{}}
    \pfcell{Deciduous oak}{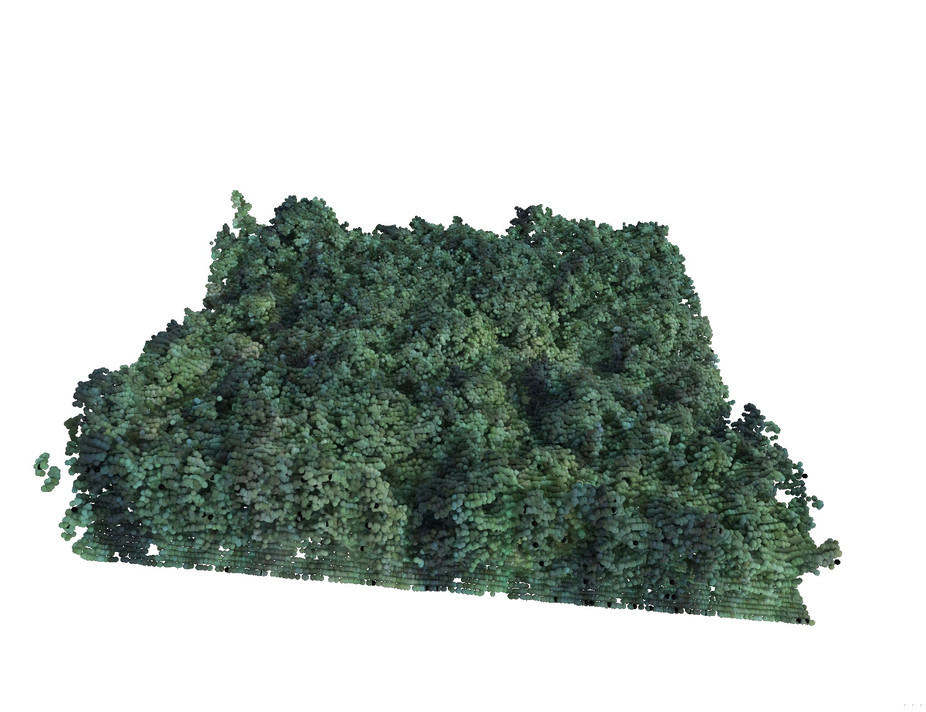}{Deciduous oak} &
    \pfcell{Douglas}{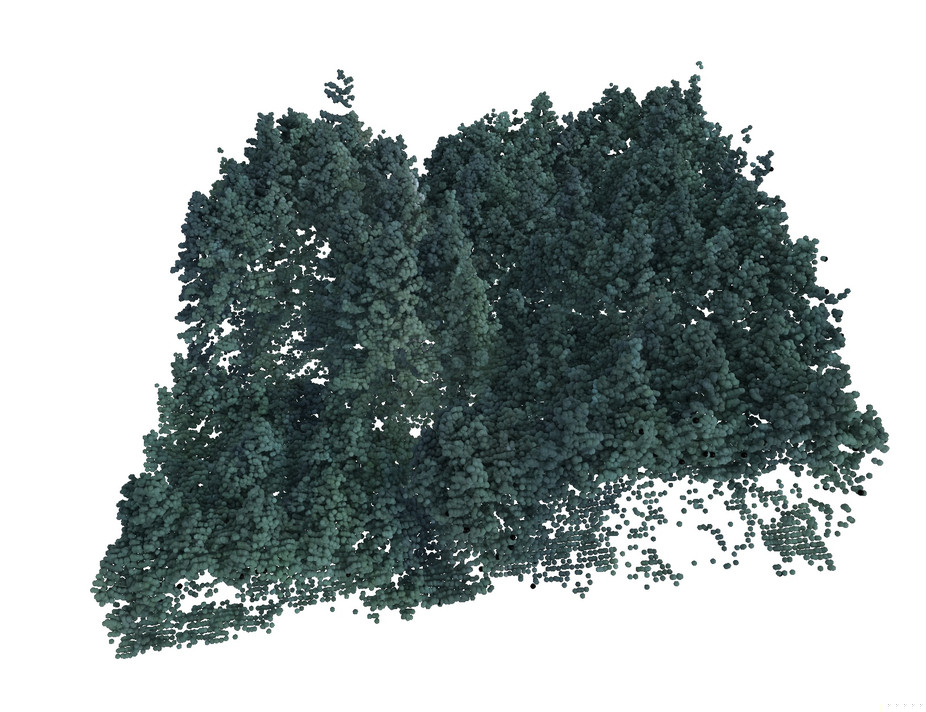}{Douglas} &
    \pfcell{Spruce}{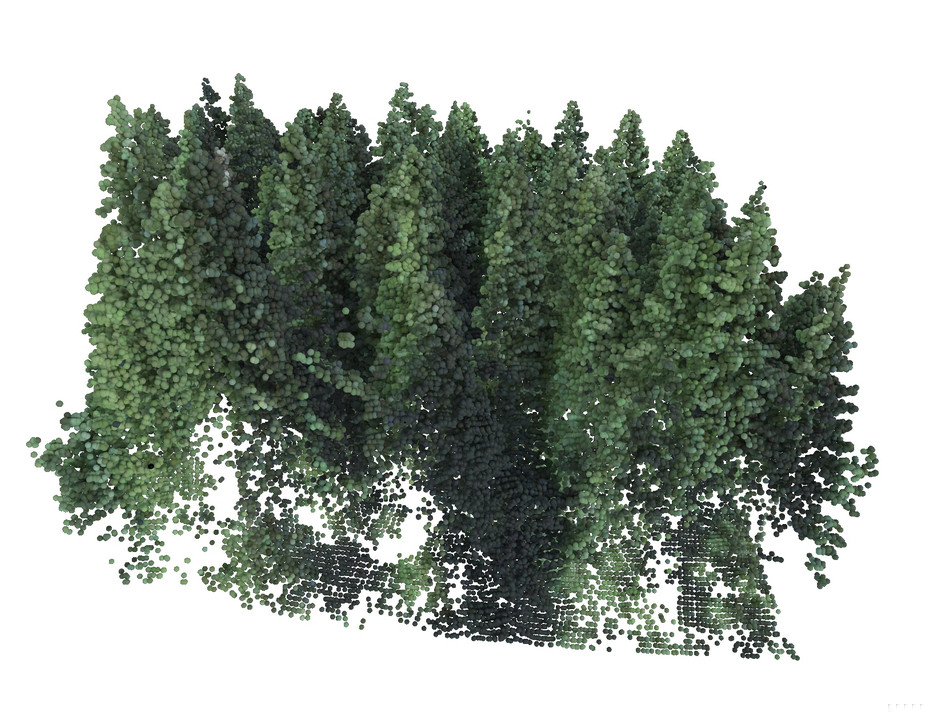}{Spruce} &
    \pfcell{Fir}{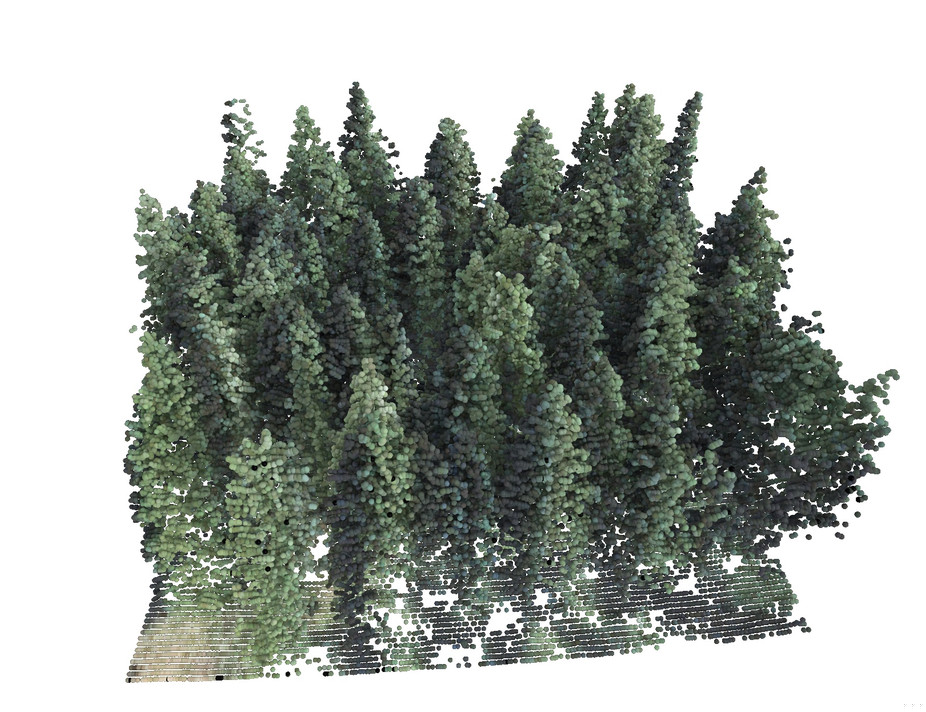}{Spruce}
  \end{tabular}
\end{tabular}

\caption{\textbf{Qualitative transfer on external datasets.}
Predictions come from linear probes on LitePT pretrained on \DATASETNAME{} with multitask supervision.
The input row shows points colored by RGB for H3D, ECLAIR, and PureForest, and by LiDAR intensity for DALES and OpenGF.}
\label{fig:quali_external}
\end{figure*}

We provide additional details on downstream datasets used for linear probing in the main paper (\cref{sec:external}).
Unless stated otherwise, we follow the official evaluation protocol and splits of each dataset.
\cref{fig:quali_external} shows qualitative LitePT predictions on each of them.

\subsection{DALES}
\label{sec:supp:dales_split}
DALES~\cite{varney2020dales} provides 29 training tiles and 11 test tiles, but no validation split.
Following \cite{robert2023efficient}, we use the official test split both to select the probe and to report metrics.

\subsection{PureForest}
\paragraph{Test filtering.}
\label{sec:supp:pureforest_split}
\DATASETNAME{} and PureForest geographically overlapp. To prevent PureForest test samples from leaking into our pretraining set, we remove PureForest test polygons that intersect \DATASETNAME{} training tiles.
This excludes $2$ of the $61$ forests in the official PureForest test split ($4.10\%$ of the tiles).
Note that all removed tiles belong to the majority class, Deciduous Oak ($53\%$ of the official test set; $51\%$ after filtering).

\paragraph{\textit{SOTA fully-superv.} upper bound on the reduced test set.}
The PureForest LiDAR baseline checkpoint is not publicly available, so we cannot evaluate it directly on our reduced test set.
Instead, we derive an upper bound on its performance after excluding the $2{,}170$ Deciduous Oak tiles by considering the most favorable scenario in which all removed tiles were misclassified.
Each such tile removes one Deciduous Oak false negative and one false positive from the class that received the misprediction.
This decomposes the resulting mIoU gain into two additive terms:
\begin{itemize}
    \item \emph{Deciduous oak IoU}: gain from the $2{,}170$ false negatives removed, yielding $\Delta\mathrm{IoU}_{\mathrm{deciduous}}= 6.2\%$.
    \item \emph{Other class IoU}: the gain is maximized by allocating removed false positives to the classes with largest marginal effect, until saturation, yielding $\sum_{c\neq\mathrm{deciduous}}\Delta\mathrm{IoU}_c = 36.8\%$.
\end{itemize}
Together, this gives an upper bound on the mIoU of $3.3\%$.
That is, under the most favorable assumption for the baseline, its mIoU cannot exceed $58.4\%$ on our reduced set.

\paragraph{Comparison to the published baseline.}
\label{sec:supp:pureforest_protocol}
Our probes and fully-supervised LitePT baseline substantially exceed the published PureForest SOTA of $55.1$\,mIoU~\cite{gaydon2024pureforest}.

Part of this gap stems from our finer resolution. Indeed, we voxelize at $0.1\,\mathrm{m}$, whereas the official PureForest pipeline uses a coarser $0.25\,\mathrm{m}$ grid.
Moreover, at inference we retain all voxels, whereas PureForest randomly subsampled each tile to at most $40{,}000$ voxels (discarding roughly $40\%$ on average).

\subsection{OpenGF}
\label{sec:supp:opengf_split}
We evaluate on the official \emph{Test~I} split of OpenGF~\cite{qin2021opengf}.

\subsection{Fully-Supervised Baselines}
The fully-supervised LitePT numbers in
Table 3
are obtained by training LitePT-B from scratch on each target dataset, using the same augmentations as \cref{tab:augmentations}.
We train for $1{,}000$ epochs on DALES, $4{,}000$ on H3D, $800$ on ECLAIR, and $200$ on OpenGF, with a learning rate of $10^{-3}$ on DALES, ECLAIR, and OpenGF and $5 \times 10^{-4}$ on H3D, and a batch size of $12$.
On PureForest classification, we train for $30$ epochs and a batch size of $48$.

\section{Learned Representations}
\label{sec:supp:umap}

The feature visualizations in \cref{fig:umap} suggest that the two pretraining strategies encode complementary information.
Sonata struggles to separate classes that are geometrically similar but semantically distinct in the supervised land-cover taxonomy, such as deciduous versus coniferous vegetation (circle A) or different soil types (B).
Conversely, its representations appear less constrained by the source taxonomy and better suited to unseen label spaces, as illustrated by its better separation of power lines (C) and poles (D).
Supervised multitask pretraining therefore induces more semantically structured but also more task-biased representations, whereas self-supervised pretraining yields more generic features but is less sensitive to subtle geometric or colorimetric cues carrying fine-grained semantic information.
Overall, both approaches yield strong and transferable representations.

\noindent\begin{minipage}{\columnwidth}
    \centering
    \centering

\ifdefined\umappanelw\else
  \newlength{\umappanelw}\newlength{\umapgap}
  \newlength{\umaprowlbl}\newlength{\umapheadsep}\newlength{\umapdotr}
\fi
\setlength{\umapgap}{3pt}
\setlength{\umaprowlbl}{10.15pt}
\setlength{\umapheadsep}{2.45pt}
\setlength{\umapdotr}{3.00pt}
\setlength{\umappanelw}{\dimexpr(\columnwidth-\umaprowlbl-\umapgap)/2\relax}

\providecommand{\umaplblsize}{}\renewcommand{\umaplblsize}{\fontsize{7}{8.40}\selectfont}
\providecommand{\umaplegsize}{}\renewcommand{\umaplegsize}{\fontsize{6}{7.80}\selectfont}

\providecommand{\umappanelTL}{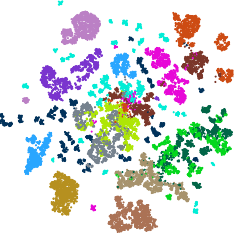}
\providecommand{\umappanelTR}{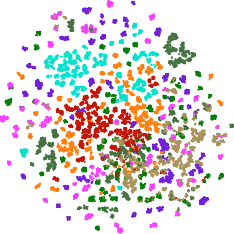}
\providecommand{\umappanelBL}{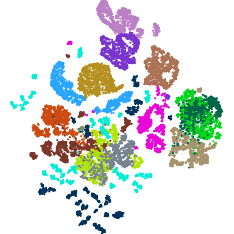}
\providecommand{\umappanelBR}{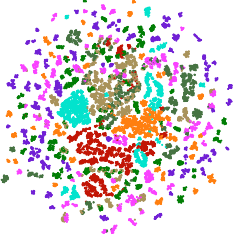}

\providecommand{\umapdot}[1]{%
  \tikz[baseline=-0.55ex]{\fill[#1] (0,0) circle (\umapdotr);}%
}

\definecolor{UmapBuilding}{HTML}{CD4B13}  %
\definecolor{UmapGreenhouse}{HTML}{BB80C5}  %
\definecolor{UmapImpervious}{HTML}{76828E}  %
\definecolor{UmapOtherSoil}{HTML}{AB7255}  %
\definecolor{UmapHerbaceous}{HTML}{AEE605}  %
\definecolor{UmapVineyard}{HTML}{7A34CE}  %
\definecolor{UmapBrushwood}{HTML}{7A3629}  %
\definecolor{UmapOtherInfra}{HTML}{E708D7}  %
\definecolor{UmapPool}{HTML}{02EDD6}  %
\definecolor{UmapWater}{HTML}{29A6FF}  %
\definecolor{UmapDeciduous}{HTML}{04D71D}  %
\definecolor{UmapConiferous}{HTML}{016547}  %
\definecolor{UmapBridge}{HTML}{01325B}  %
\definecolor{UmapAgriSoil}{HTML}{B6901F}  %
\definecolor{UmapSoilUnderVeg}{HTML}{A7936D}  %

\definecolor{UmapGround}{HTML}{A9935B}  %
\definecolor{UmapVegetation}{HTML}{467342}  %
\definecolor{UmapCars}{HTML}{F942FF}  %
\definecolor{UmapTrucks}{HTML}{7120D5}  %
\definecolor{UmapPowerLines}{HTML}{02E3CD}  %
\definecolor{UmapFences}{HTML}{017E05}  %
\definecolor{UmapPoles}{HTML}{FF7F0F}  %
\definecolor{UmapBuildings}{HTML}{C21505}  %

\definecolor{UmapCallout}{HTML}{1A1A1A}
\tikzset{umapring/.style={draw=UmapCallout, line width=0.95pt}}
\newcommand{\umapcalloutfont}{\fontsize{5.75}{6.61}\selectfont}

\providecommand{\umapcalloutsTL}{}
\renewcommand{\umapcalloutsTL}{%
}

\providecommand{\umapcalloutsTR}{}
\renewcommand{\umapcalloutsTR}{%
}

\providecommand{\umapcalloutsBL}{}
\renewcommand{\umapcalloutsBL}{%
  \draw[umapring, ] (95.20pt,56.00pt) ellipse [x radius=14.17pt, y radius=14.17pt];
  \fill[UmapCallout, draw=white, line width=0.66pt] (105.73pt,65.48pt) circle (4.10pt);
  \node[white, inner sep=0, font=\umapcalloutfont] at (105.73pt,65.48pt) {A};
  \draw[umapring, ] (50.40pt,39.20pt) ellipse [x radius=14.17pt, y radius=14.17pt];
  \fill[UmapCallout, draw=white, line width=0.66pt] (60.93pt,48.68pt) circle (4.10pt);
  \node[white, inner sep=0, font=\umapcalloutfont] at (60.93pt,48.68pt) {B};
}

\providecommand{\umapcalloutsBR}{}
\renewcommand{\umapcalloutsBR}{%
  \draw[umapring, rotate around={178.1:(37.18pt,61.19pt)}, ] (37.18pt,61.19pt) ellipse [x radius=12.46pt, y radius=12.46pt];
  \fill[UmapCallout, draw=white, line width=0.66pt] (27.64pt,53.17pt) circle (4.10pt);
  \node[white, inner sep=0, font=\umapcalloutfont] at (27.64pt,53.17pt) {C};
  \draw[umapring, ] (67.67pt,53.69pt) ellipse [x radius=14.00pt, y radius=14.00pt];
  \fill[UmapCallout, draw=white, line width=0.66pt] (78.08pt,63.06pt) circle (4.10pt);
  \node[white, inner sep=0, font=\umapcalloutfont] at (78.08pt,63.06pt) {D};
}

{\umaplblsize
\noindent\mbox{%
  \makebox[\umaprowlbl]{}%
  \makebox[\umappanelw][c]{\DATASETNAME{}}%
  \hspace{\umapgap}%
  \makebox[\umappanelw][c]{DALES}%
}\par
\vspace{\umapheadsep}

\newcommand{\umappanelbox}[2]{%
  \begin{tikzpicture}[inner sep=0, outer sep=0, baseline=0pt]%
    \node[anchor=south west, inner sep=0] (umapimg) at (0,0)
      {\includegraphics[width=\umappanelw]{#1}};%
    \begin{scope}[shift={(umapimg.south west)}, x=1pt, y=1pt]%
      #2%
    \end{scope}%
  \end{tikzpicture}%
}

\noindent\mbox{%
  \makebox[\umaprowlbl][c]{\rotatebox{90}{\makebox[\umappanelw][c]{Multitask supervised}}}%
  \umappanelbox{\umappanelTL}{\umapcalloutsTL}%
  \hspace{\umapgap}%
  \umappanelbox{\umappanelTR}{\umapcalloutsTR}%
}\par
\vspace{\umapgap}

\noindent\mbox{%
  \makebox[\umaprowlbl][c]{\rotatebox{90}{\makebox[\umappanelw][c]{Self-supervised}}}%
  \umappanelbox{\umappanelBL}{\umapcalloutsBL}%
  \hspace{\umapgap}%
  \umappanelbox{\umappanelBR}{\umapcalloutsBR}%
}\par
}

\vspace{3pt}
\umaplegsize
\setlength{\tabcolsep}{2pt}
\begin{tabular}{
@{}
r@{\;}l@{\hspace{0.7em}}
r@{\;}l@{\hspace{0.7em}}
r@{\;}l
@{\hspace{0.7em}}|@{\hspace{0.7em}}
r@{\;}l@{\hspace{0.7em}}
r@{\;}l
@{}
}
\umapdot{UmapBuilding}     & Building &
\umapdot{UmapGreenhouse}   & Greenhouse &
\umapdot{UmapImpervious}   & Impervious &
\umapdot{UmapGround}       & Ground &
\umapdot{UmapVegetation}   & Vegetation \\

\umapdot{UmapOtherSoil}    & Other soil &
\umapdot{UmapHerbaceous}   & Herbaceous &
\umapdot{UmapVineyard}     & Vineyard &
\umapdot{UmapCars}         & Cars &
\umapdot{UmapTrucks}       & Trucks \\

\umapdot{UmapBrushwood}    & Brushwood &
\umapdot{UmapOtherInfra}   & Infrastructure &
\umapdot{UmapPool}         & Pool &
\umapdot{UmapPowerLines}   & Power lines &
\umapdot{UmapFences}       & Fences \\

\umapdot{UmapWater}        & Water &
\umapdot{UmapDeciduous}    & Deciduous &
\umapdot{UmapConiferous}   & Coniferous &
\umapdot{UmapPoles}        & Poles &
\umapdot{UmapBuildings}    & Buildings \\

\umapdot{UmapBridge}       & Bridge &
\umapdot{UmapAgriSoil}     & Agri.\ soil &
\umapdot{UmapSoilUnderVeg} & Soil under veg. &
                           & &
                           &
\end{tabular}

    
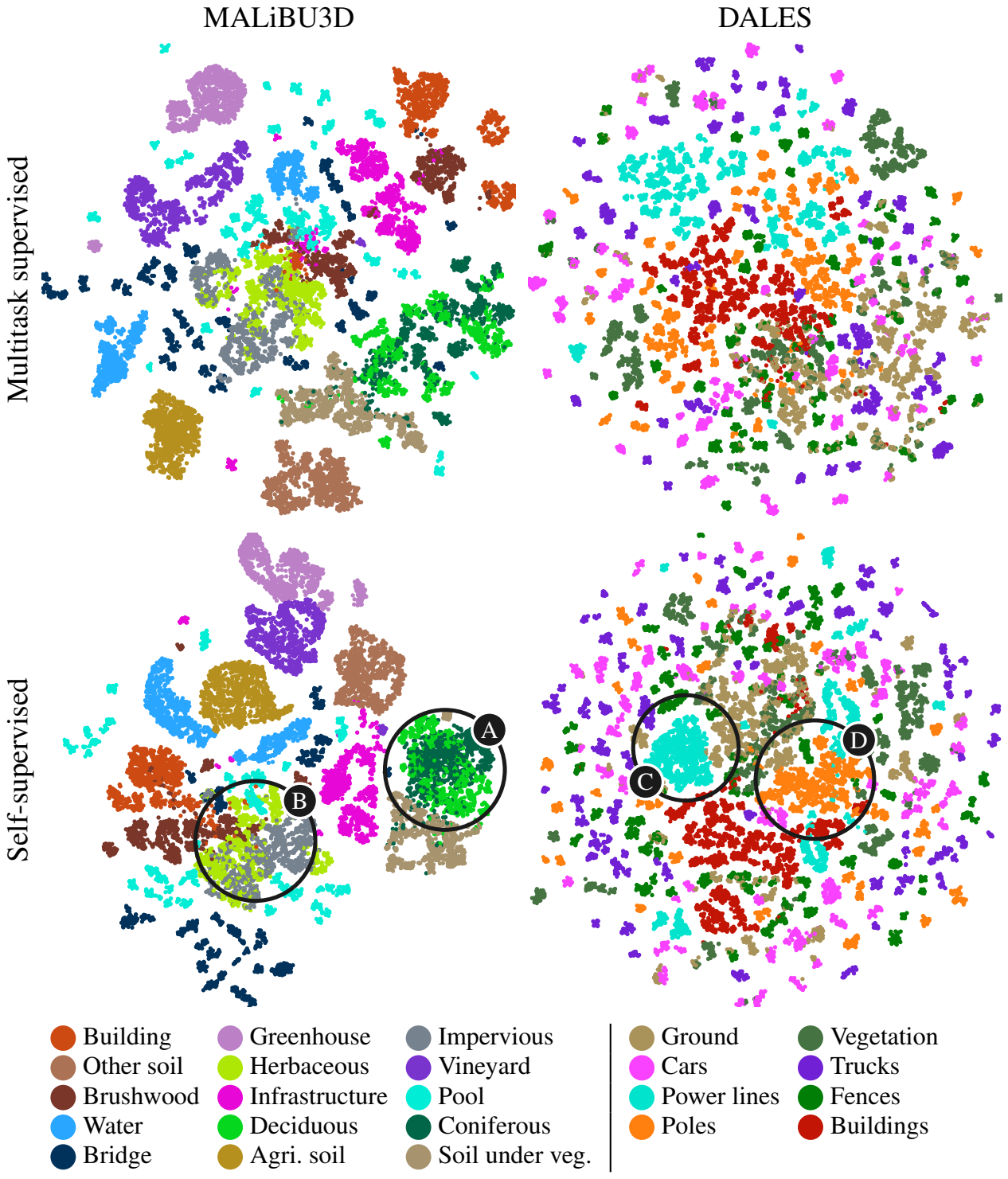
\captionof{figure}{\textbf{Learned representations.}
    We visualize UMAP~\cite{umap} projections of PTv3 features pretrained on \DATASETNAME{} using multitask supervision or self-supervised learning.
    We uniformly sample $1{,}000$ points per class from \DATASETNAME{} and $2{,}000$ points per class from DALES~\cite{varney2020dales}.}
    \label{fig:umap}
\end{minipage}

\section{Probing 3D Backbones}
\label{sec:supp:probing}

Given a pretrained backbone which features to use for which task, and how to probe them is an interesting research topic~\cite{gwilliam2022beyond,marks2025closer,psomas2026attention,mordacq2026idest}.
While we do not claim to directly address this question in this work, we believe \DATASETNAME{} can serve as a useful testbed for exploring representation learning and probing.

In the main paper, we adopt encoder-only multi-scale probing inspired from Sonata~\cite{wu2025sonata}: a point-wise linear head on the concatenation of features from all encoder stages, with coarser maps upsampled to the finest encoder resolution, and without using decoder features.
The choice of removing the decoder for representation learning is motivated by the observation that decoders of UNet-like architectures are prone to representation collapse when self-supervised with reconstruction objectives~\cite{wu2025sonata}.

In \cref{tab:probing_features}, we report alternative probing strategies for backbones pretrained with fully-supervised learning on our dataset.
We compare using the features from the last stage of the decoder (Dec single), against the concatenation of multi-scale features pooled from the pretrained encoder (Enc multi) or from the decoder (Dec multi).
Results indicate that multi-stage probing (multi) is consistently better than relying solely on the last stage of the decoder (single), across all architectures and datasets.
However, it is unclear which of multi-scale encoder (Enc multi) or decoder features (Dec multi) should be considered more expressive for generalization.
It is worth noting that the downstream benchmarks have similar domains (semantic segmentation of urban environments) which may benefit decoder features already specialized on our landcover segmentation pretraining.

\begin{figure}[t]
    \centering
    \input{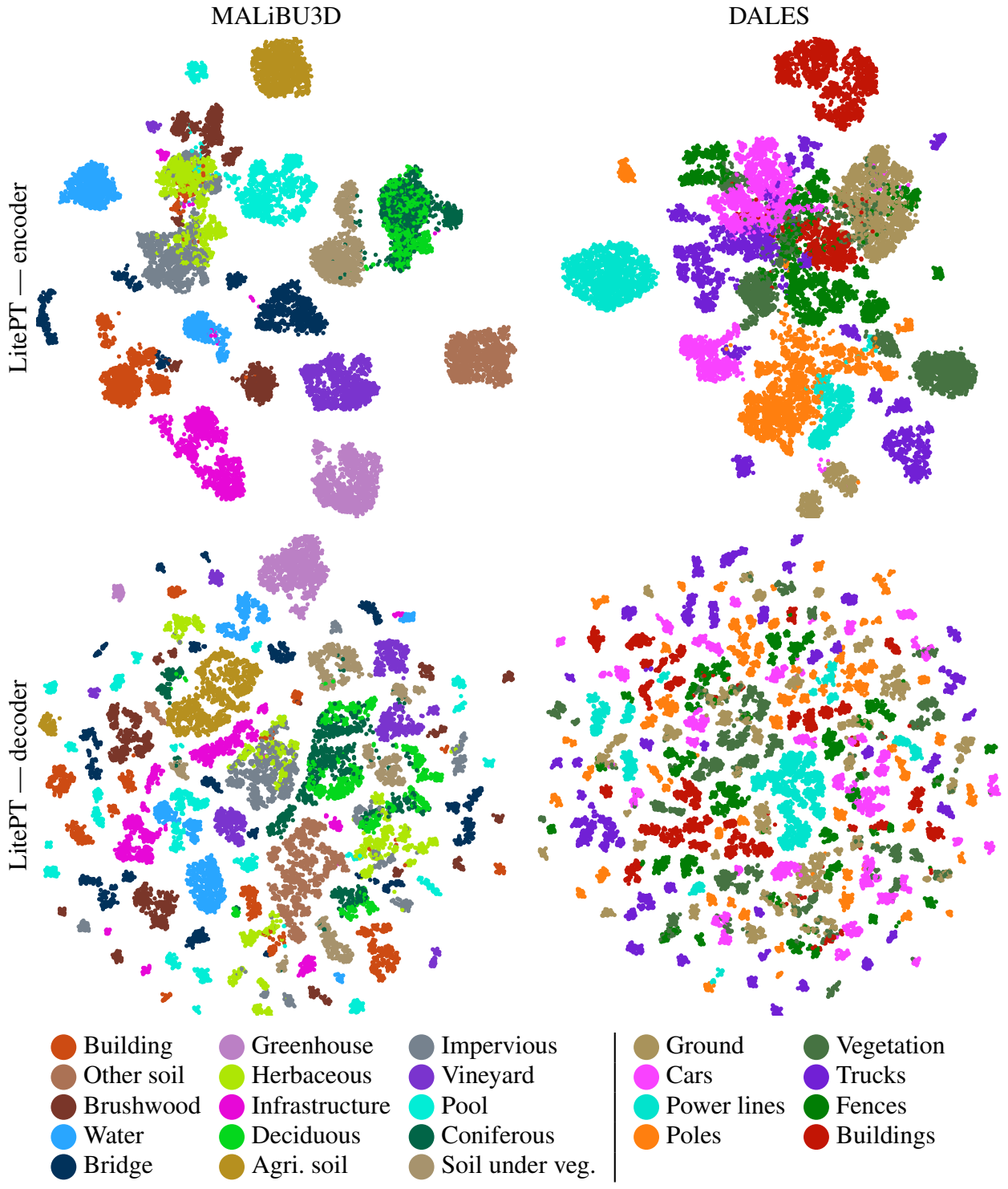}
    \caption{
        \textbf{Encoder vs decoder probing.}
        UMAP~\cite{umap} projections of LitePT multi-stage encoder and decoder features, on \DATASETNAME{} (left) and DALES
        (right).
        We uniformly sample $1{,}000$ points per class from \DATASETNAME{} and $2{,}000$ points per class from DALES~\cite{varney2020dales}.
    }
    \label{fig:umap_encoder_decoder}
\end{figure}

We visualize in \cref{fig:umap_encoder_decoder} the projected representations of LitePT encoder and decoder features, which shows a greater fragmentation of semantic concepts in the decoder embedding space.
While this phenomenon may be beneficial to downstream semantic segmentation for some backbones, one may ask how it affects other downstream tasks and domains.

\begin{figure}[t]
    \centering
    \input{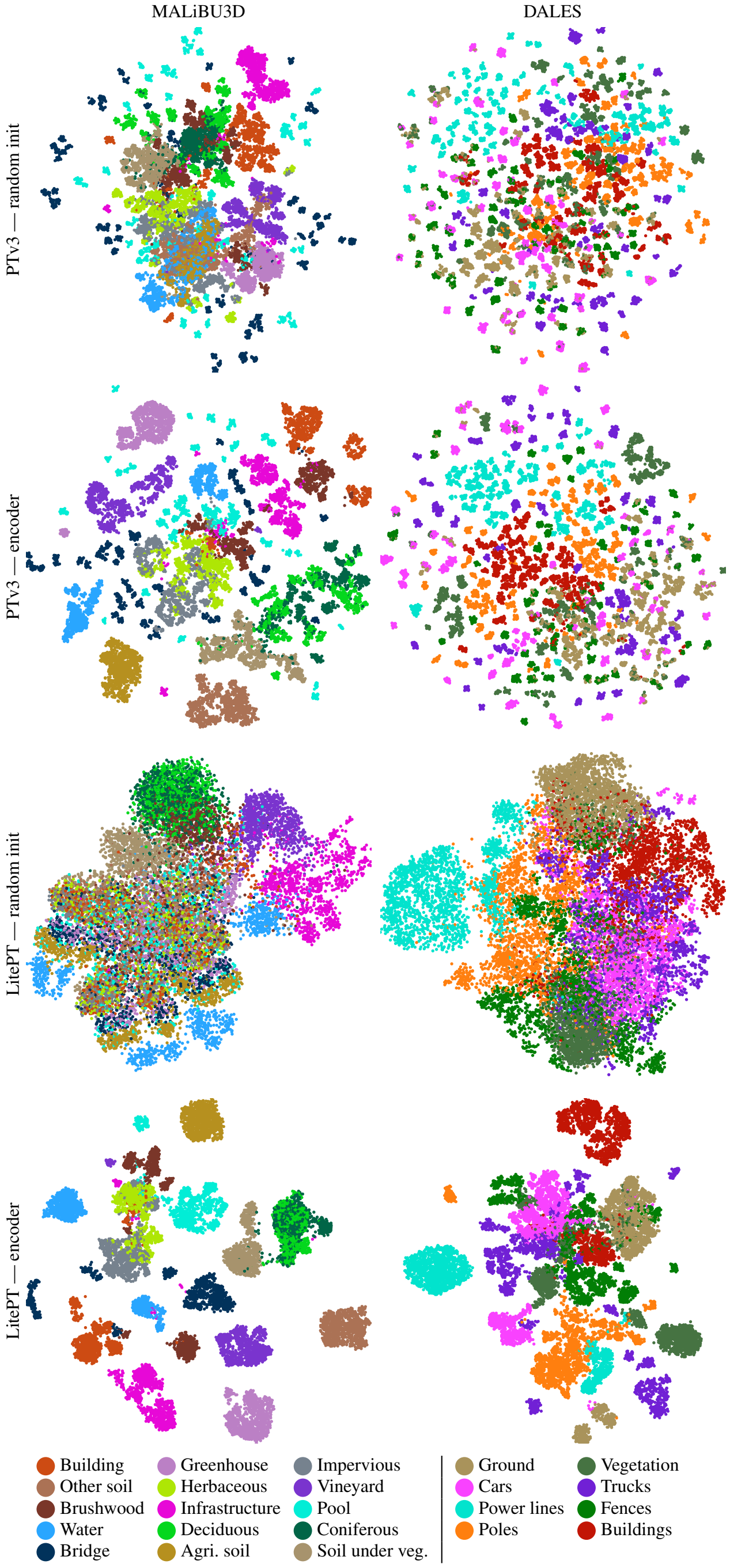}
    \caption{
        \textbf{Backbone inductive bias.}
        UMAP~\cite{umap} projections for PTv3 and LitePT multi-stage encoder features, randomly initialize and pretrained on \DATASETNAME{}.
        We uniformly sample $1{,}000$ points per class from \DATASETNAME{} and $2{,}000$ points per class from DALES~\cite{varney2020dales}.
    }
    \label{fig:umap_inductive_bias}
\end{figure}

We compare in \cref{fig:umap_inductive_bias} the representations of PTv3 and LitePT, randomly initialized or pretrained on \DATASETNAME{}.
Despite their similar implementations, LitePT embeddings appear more clustered than those of PTv3.
We hypothesize the difference in structures may be attributed to the way each model encodes positional encoding: PTv3 relies on sparse convolutions, while LitePT uses Point-ROPE~\cite{yue2025litept}. As a result, PTv3 embeddings may partially carry explicit position within the scene.
Interestingly, the representations of the same randomly-initialized backbones already show structure imputable to the inductive bias of each model.
The clustered representations of LitePT appear in both datasets and struggle to separate most ground classes in \DATASETNAME{}, while the randomly-initialized PTv3 already seems to isolate some geometric concepts.
Interestingly, when linear-probed on our downstream datasets, these random-PTv3 embeddings yield surprisingly high performance ($43.4$\,mIoU on DALES, $49.1$\,mF1 on H3D, and $43.1$\,mIoU on ECLAIR), highlighting the inductive bias of randomly-initialized neural networks~\cite{he2019rethinking}.

While these observations remain qualitative, we believe the scale and diversity of \DATASETNAME{} will make it a useful dataset for further exploration of 3D representation learning.

\begin{table*}[t]
\centering
\caption{\textbf{Probing strategies for external transfer.}
All models are pretrained on \DATASETNAME{} and evaluated with a frozen backbone and a point-wise linear probe.
\emph{Feat.}: encoder (Enc), decoder (Dec), or both; \emph{Scale}: single output stage (single) or multi-scale concatenation (multi).
Probe hyperparameters are grid-searched independently for each model--dataset pair; we report mean~$\pm$~standard deviation over $10$ random initializations.}
\label{tab:probing_features}
\begin{tabular}{lccrccc}
    \toprule
    \multicolumn{4}{c}{Probing setup} &
    \multicolumn{3}{c}{Probing perf.} \\
    \cmidrule(lr){1-4}
    \cmidrule(lr){5-7}
    Backbone & Feat. & Scale & \# ch. & DALES & H3D & ECLAIR \\
    & & & & mIoU $\uparrow$ & mF1 $\uparrow$ & mIoU $\uparrow$ \\
    \cmidrule(lr){1-1}
    \cmidrule(lr){2-2}
    \cmidrule(lr){3-3}
    \cmidrule(lr){4-4}
    \cmidrule(lr){5-7}
    LitePT & Dec & single & 72 &
    66.6$\pm$\footnotesize{0.0} & 66.1$\pm$\footnotesize{0.1} & 56.8$\pm$\footnotesize{0.4} \\
    \ZEBRAROW
    LitePT & Dec & multi & 1{,}404 &
    75.3$\pm$\footnotesize{0.1} & 70.7$\pm$\footnotesize{0.8} & 74.6$\pm$\footnotesize{0.2} \\
    LitePT & Enc & multi & 1{,}386 &
    75.7$\pm$\footnotesize{0.0} & 75.2$\pm$\footnotesize{0.2} & 76.1$\pm$\footnotesize{0.6} \\  %
    \addlinespace[-2pt]\greyrule\addlinespace[-0.5pt]
    \ZEBRAROW
    SpUNet & Dec & single & 96 &
    60.5$\pm$\footnotesize{0.0} & 52.9$\pm$\footnotesize{0.0} & 46.3$\pm$\footnotesize{0.4} \\
    SpUNet & Dec & multi & 832 &
    72.9$\pm$\footnotesize{0.0} & 69.6$\pm$\footnotesize{0.1} & 71.5$\pm$\footnotesize{1.0} \\
    \ZEBRAROW
    SpUNet & Enc & multi & 512 &
    67.6$\pm$\footnotesize{0.0} & 63.3$\pm$\footnotesize{0.0} & 65.1$\pm$\footnotesize{0.3} \\  %
    SpUNet & Both & multi & 1{,}088 &
    74.3$\pm$\footnotesize{0.0} & 70.5$\pm$\footnotesize{0.1} & 72.4$\pm$\footnotesize{0.1} \\
    \addlinespace[-2pt]\greyrule\addlinespace[-0.5pt]
    \ZEBRAROW
    PTv3 & Dec & multi & 1{,}024 &
    72.7$\pm$\footnotesize{0.0} & 72.1$\pm$\footnotesize{0.3} & 71.0$\pm$\footnotesize{0.0} \\
    PTv3 & Enc & multi & 992 &
    70.6$\pm$\footnotesize{0.0} & 69.4$\pm$\footnotesize{0.2} & 68.3$\pm$\footnotesize{0.1} \\  %
    \bottomrule
\end{tabular}
\end{table*}

\section{Detailed Results}
\label{sec:supp:detailed_results}

We provide detailed results for three of the five \DATASETNAME{} tasks.
For land-cover segmentation, we report per-class performance in \cref{tab:per_class_land_cover}.
For natural habitat distribution estimation, we report performance both per ecological axis in \cref{tab:per_axis_nathab_tv} and per class in \cref{tab:per_class_nathab}.
Finally, for road-network prediction, we provide additional graph metrics in \cref{tab:per_class_networks}.
\begin{table*}[t]
\centering
\caption{\textbf{Per-class land-cover results.}
We report the mIoU (\%) of \cref{tab:flair3d} and the IoU (\%) of each fine-grained class, excluding void, together with class prevalence normalized over non-void points.}
\label{tab:per_class_land_cover}
\setlength{\tabcolsep}{2pt}
\newcommand{\rot}[1]{\rotatebox[origin=l]{90}{\strut #1}}
\newcommand{\clabel}[2]{\rot{%
  \setlength{\fboxsep}{0pt}\setlength{\fboxrule}{0.3pt}%
  \fcolorbox{black}{#1}{\rule{0pt}{0.55em}\hspace{0.55em}}\,#2}}
\newcommand{\prevlbl}{\aggr{\footnotesize Prevalence (\%)}}
\newcommand{\prev}[1]{\aggr{\footnotesize #1}}
\begin{tabular}{lc@{\hspace{8pt}}*{15}{c}}
  \toprule
  & & \multicolumn{15}{c}{IoU (\%)} \\
  \cmidrule(lr){3-17}
  & \rot{mIoU (\%)} &
  \clabel{BuildingFineColor}{Building} &
  \clabel{GreenhouseFineColor}{Greenhouse} &
  \clabel{BridgeFineColor}{Bridge} &
  \clabel{OtherInfraFineColor}{Infrastructure} &
  \clabel{ImperviousFineColor}{Impervious surface} &
  \clabel{AgriSoilFineColor}{Agricultural soil} &
  \clabel{SoilUnderVeg}{Soil under veg.} &
  \clabel{OtherSoilFineColor}{Other soil} &
  \clabel{HerbaceousFineColor}{Herbaceous} &
  \clabel{VineyardFineColor}{Vineyard} &
  \clabel{OtherVegetationFineColor}{Brushwood} &
  \clabel{DeciduousFineColor}{Deciduous} &
  \clabel{ConiferousFineColor}{Coniferous} &
  \clabel{SwimmingPoolFineColor}{Swimming pool} &
  \clabel{WaterFineColor}{Water} \\
  \prevlbl & & \prev{5.0} & \prev{0.1} & \prev{0.1} & \prev{0.01} & \prev{7.5} & \prev{13.4} & \prev{11.9} & \prev{8.9} & \prev{15.4} & \prev{0.3} & \prev{2.8} & \prev{24.7} & \prev{9.1} & \prev{0.02} & \prev{0.7} \\
  \midrule
     Sonata \cite{wu2025sonata} & 71.6 & 98.0 & 84.0 & 67.4 & 71.3 & 79.6 & 69.1 & 82.4 & 65.0 & 60.6 & 89.4 & 35.6 & 81.0 & 69.1 & 43.3 & 77.6 \\  %
     \rowcolor{gray!10}LitePT \cite{yue2025litept} & 71.5 & 97.7 & 89.4 & 66.8 & 76.6 & 78.8 & 67.1 & 80.8 & 63.3 & 59.1 & 88.2 & 33.5 & 80.1 & 68.9 & 42.2 & 79.5 \\  %
     SpUNet & 68.4 & 97.7 & 88.0 & 65.7 & 68.0 & 76.3 & 66.2 & 81.0 & 59.4 & 56.4 & 84.5 & 31.7 & 79.4 & 67.6 & 30.4 & 74.1 \\
     \rowcolor{gray!10}Volt \cite{yilmaz2026voltransformer} & 68.2 & 97.9 & 88.1 & 63.5 & 62.8 & 78.2 & 67.0 & 81.3 & 60.1 & 55.8 & 87.0 & 33.1 & 79.5 & 67.8 & 22.1 & 79.1 \\  %
     PTv3 \cite{wu2024point} & 67.5 & 97.4 & 88.1 & 56.4 & 61.1 & 76.0 & 66.6 & 80.9 & 54.5 & 54.0 & 88.0 & 33.2 & 79.9 & 67.6 & 35.7 & 72.6 \\
     \rowcolor{gray!10}EZ-SP \cite{geist2026ezsp} & 70.8 & 97.7 & 86.0 & 69.5 & 74.5 & 79.6 & 67.6 & 80.3 & 63.7 & 58.8 & 85.4 & 33.7 & 78.6 & 67.1 & 42.1 & 77.7 \\
     KPConvX \cite{thomas2024kpconvx} & 66.7 & 97.2 & 86.6 & 57.9 & 51.0 & 77.4 & 65.3 & 81.3 & 60.4 & 57.4 & 84.6 & 31.2 & 77.7 & 61.4 & 40.0 & 70.9 \\
     \rowcolor{gray!10}Myria3D \cite{gaydon2022myria3d} & 56.0 & 93.9 & 83.1 & 38.8 & 23.7 & 73.4 & 58.0 & 76.4 & 53.8 & 47.5 & 75.7 & 25.2 & 70.6 & 47.9 & 19.3 & 53.1 \\
  \bottomrule
\end{tabular}

\end{table*}

\begin{table*}[t]
\centering
\caption{\textbf{Per-axis natural habitat results.}
For each ecological axis, we report the Total Variation distance (\%) between predicted and ground-truth empirical class distributions; the final column reports the macro-average over the four axes.
We additionally report two tile-independent baselines: a \textit{Uniform distribution} and the empirical \textit{Train distribution}.}
\label{tab:per_axis_nathab_tv}
\begin{tabular}{lccccc}
    \toprule
    \multirow{2}{*}{Models} &
    Habitat Type &
    Moisture Regime &
    Soil Chemistry &
    Bioclimatic Zone &
    Mean \\
    \cmidrule(lr){2-5} \cmidrule(lr){6-6}
    & \multicolumn{4}{c}{TV (\%) $\downarrow$} & \\
    \midrule
    \ZEBRAROW Uniform distribution & 68.9 & 62.1 & 47.5 & 66.5 & 61.2 \\
    Train distribution & 56.7 & 73.3 & 58.2 & 51.9 & 60.0 \\

    \midrule
     Sonata \cite{wu2025sonata} & 18.8 & 36.3 & 31.1 & 16.6 & 25.7 \\  %
     \ZEBRAROW LitePT \cite{yue2025litept} & 18.8 & 36.1 & 29.2 & 18.0 & 25.5 \\  %
     SpUNet & 19.4 & 37.3 & 32.1 & 21.5 & 27.6 \\
     \ZEBRAROW Volt \cite{yilmaz2026voltransformer} & 20.1 & 36.4 & 32.0 & 17.7 & 26.5 \\  %
     PTv3 \cite{wu2024point} & 20.4 & 37.1 & 31.7 & 21.5 & 27.7 \\
     \ZEBRAROW EZ-SP \cite{geist2026ezsp} & 19.4 & 36.9 & 31.7 & 17.6 & 26.4 \\
     KPConvX \cite{thomas2024kpconvx} & 21.7 & 40.2 & 34.2 & 21.4 & 29.4 \\
     \ZEBRAROW Myria3D \cite{gaydon2022myria3d} & 23.6 & 42.3 & 39.8 & 22.3 & 32.0 \\
     \bottomrule
\end{tabular}

\end{table*}

\begin{table*}[t]
\centering
\caption{\textbf{Per-class natural habitat results.}
For each class of the four ecological axes (\cref{sec:nathab_labels}), we report the MAE (\%) between predicted and ground-truth empirical class frequencies, together with class prevalence normalized over non-void annotations within each axis.}
\label{tab:per_class_nathab}
\setlength{\tabcolsep}{2pt}
\newcommand{\rot}[1]{\rotatebox[origin=l]{90}{\strut #1}}
\newcommand{\prevlbl}{\aggr{\footnotesize Prevalence (\%)}}
\newcommand{\prev}[1]{\aggr{\footnotesize #1}}
\begin{tabular}{l*{12}{c}}
    \toprule
    & \multicolumn{12}{c}{MAE per class (\%)} \\
    \cmidrule(lr){2-13}
    &
    \multicolumn{4}{c}{Habitat Type} &
    \multicolumn{3}{c}{Moisture Regime} &
    \multicolumn{2}{c}{Soil Chemistry} &
    \multicolumn{3}{c}{Bioclimatic Zone} \\
    \cmidrule(lr){2-5} \cmidrule(lr){6-8} \cmidrule(lr){9-10} \cmidrule(lr){11-13}
    & \rot{Open} & \rot{Forest} & \rot{Mineral} & \rot{Aquatic}
    & \rot{Humid} & \rot{Mesic} & \rot{Dry}
    & \rot{Acidic} & \rot{Alkaline}
    & \rot{Alpine} & \rot{Temperate} & \rot{Mediterranean} \\
    \prevlbl & \prev{29.6} & \prev{60.0} & \prev{7.0} & \prev{3.4} & \prev{22.8} & \prev{51.4} & \prev{25.8} & \prev{41.8} & \prev{58.2} & \prev{2.3} & \prev{86.0} & \prev{11.7} \\
    \midrule
     Sonata \cite{wu2025sonata} & 14 & 12 & 7 & 4 & 17 & 33 & 23 & 31 & 31 & 2 & 17 & 14 \\  %
     \rowcolor{gray!10}LitePT \cite{yue2025litept} & 15 & 12 & 7 & 4 & 15 & 32 & 24 & 29 & 29 & 3 & 18 & 15 \\  %
     SpUNet & 15 & 12 & 7 & 4 & 17 & 33 & 24 & 32 & 32 & 3 & 21 & 18 \\
     \rowcolor{gray!10}Volt \cite{yilmaz2026voltransformer} & 15 & 12 & 8 & 5 & 17 & 32 & 24 & 32 & 32 & 3 & 18 & 15 \\  %
     PTv3 \cite{wu2024point} & 16 & 12 & 8 & 5 & 17 & 33 & 24 & 32 & 32 & 3 & 21 & 19 \\
     \rowcolor{gray!10}EZ-SP \cite{geist2026ezsp} & 15 & 13 & 7 & 4 & 17 & 33 & 24 & 32 & 32 & 3 & 17 & 14 \\
     KPConvX \cite{thomas2024kpconvx} & 17 & 14 & 8 & 5 & 19 & 35 & 26 & 34 & 34 & 3 & 21 & 19 \\
     \rowcolor{gray!10}Myria3D \cite{gaydon2022myria3d} & 18 & 14 & 9 & 6 & 21 & 39 & 25 & 40 & 40 & 2 & 22 & 20 \\
     \bottomrule
\end{tabular}

\end{table*}

\begin{table*}[t]
\centering
\caption{\textbf{Detailed road-network results.}
We report the APLS of \cref{tab:flair3d} and its two directional terms, together with dilated recall, precision, and F1 (dilation radius of $3$ pixels).
All metrics are reported in percent.}
\label{tab:per_class_networks}
\begin{tabular}{lcccccc}
    \toprule
    Models & APLS $\uparrow$ & $\mathrm{APLS}_{\rightarrow}(G,G')$ $\uparrow$ & $\mathrm{APLS}_{\rightarrow}(G',G)$ $\uparrow$ & d-Rec $\uparrow$ & d-Prec $\uparrow$ & d-F1 $\uparrow$ \\
    \midrule
     Sonata \cite{wu2025sonata} & 45.6 & 53.9 & 38.6 & 86.8 & 87.3 & 87.1 \\  %
     \rowcolor{gray!10}LitePT \cite{yue2025litept} & 41.6 & 51.6 & 34.1 & 85.6 & 86.9 & 86.2 \\  %
     SpUNet & 40.3 & 52.4 & 31.7 & 85.5 & 85.7 & 85.6 \\
     \rowcolor{gray!10}Volt \cite{yilmaz2026voltransformer} & 43.0 & 52.5 & 35.6 & 84.6 & 86.4 & 85.5 \\  %
     PTv3 \cite{wu2024point} & 42.6 & 51.5 & 35.5 & 84.2 & 86.5 & 85.3 \\
     \rowcolor{gray!10}EZ-SP \cite{geist2026ezsp} & 41.8 & 47.0 & 37.8 & 83.6 & 88.2 & 85.8 \\
     KPConvX \cite{thomas2024kpconvx} & 38.5 & 50.6 & 30.1 & 84.9 & 85.9 & 85.4 \\
     \rowcolor{gray!10}Myria3D \cite{gaydon2022myria3d} & 31.2 & 32.5 & 29.7 & 56.7 & 91.8 & 70.1 \\
     \bottomrule
\end{tabular}

\end{table*}

\end{document}